\documentclass{article} 
\usepackage{iclr2027_conference,times}

\usepackage{amsmath,amsfonts,bm}

\def\eqref#1{equation~\ref{#1}}

\def\1{\bm{1}}

\DeclareMathAlphabet{\mathsfit}{\encodingdefault}{\sfdefault}{m}{sl}
\SetMathAlphabet{\mathsfit}{bold}{\encodingdefault}{\sfdefault}{bx}{n}

\usepackage{hyperref}
\usepackage{url}
\usepackage{graphicx}
\usepackage{amsmath,amssymb}
\usepackage{longtable,booktabs,array,calc}
\usepackage{makecell}
\usepackage{enumitem}
\usepackage{booktabs}
\usepackage{xcolor}
\usepackage{wrapfig}
\usepackage{multirow}

\title{Analytical Neural Operator (ANNO): Learning Reusable Analytical Structures for Time Evolution in PDE Families}

\author{
\textbf{Zhixuan Wu}$^{1,4}$ \quad
\textbf{Hongkai (Lance) Zhao}$^{2,3}$\thanks{Corresponding authors.} \quad
\textbf{Haomiao Li}$^{1}$ \quad
\textbf{Xiaoying Zhuang}$^{4}$ \\[4pt]
\textbf{Zicheng Liu}$^{5}$ \quad
\textbf{Anhao Zuo}$^{1}$ \quad
\textbf{Liming Chang}$^{1}$ \quad
\textbf{Zhe Li}$^{1}$\footnotemark[1] \\[8pt]
$^{1}$School of Vehicle and Mobility, State Key Laboratory of Intelligent Green Vehicle and Mobility, \\
Tsinghua University, Beijing 100084, PR China \\[3pt]
$^{2}$R\&D Express Ltd. Co. (Wulizhineng Ltd. Co.), China \\
$^{3}$Electroder Ltd., China \\
$^{4}$Universit\"at Hannover, Germany \\
$^{5}$Beihang University, China
}
\iclrfinalcopy 
\begin{document}

\maketitle

\begin{abstract}
Neural operators have emerged as an efficient framework for learning solution operators of PDE families. For time-dependent PDEs, existing learning-based solvers typically learn temporal responses from transient trajectories, either by predicting full spatiotemporal solution fields or by learning recursive propagators. For systems governed by known PDEs, however, the temporal evolution is already constrained by the governing equations. We propose the Analytical Neural Operator (ANNO), which learns reusable analytical structures from steady-state problems and reuses them for time evolution within PDE families. ANNO explicitly represents the lifting function, spatial eigenmodes, and modal coefficients, and constrains the learned modes through the corresponding spatial eigenproblem. After steady-state training, the Learnable Mode Network and Learnable Coefficient Network are frozen and reused for time-dependent PDEs in the same family, while the dynamic modal coefficients are advanced solely according to the target PDE dynamics. This requires neither transient training trajectories nor network retraining. Across seven experiments, ANNO accurately recovers steady-state solutions and spatial eigenstructure, and reuses the learned analytical structure for 1D diffusion, 2D wave, and 2D and 3D engineering thermal dynamics under nonzero initial conditions, spatiotemporally varying sources, time-varying boundaries, and varying physical parameters. For 1D diffusion, 2D wave, and 2D and 3D thermal dynamics, ANNO achieves mean relative \(L_2\) errors of \(0.1910\%\), \(0.3823\%\), \(0.7849\%\), and \(1.2012\%\), respectively, while substantially outperforming fully supervised transient baselines trained on complete trajectories. Ablation studies validate the proposed analytical structure, while comparisons with classical numerical modal methods highlight ANNO's accuracy advantage. These results demonstrate that analytical structures learned from steady-state problems enable accurate and data-efficient time evolution within PDE families.

\end{abstract}

\section{Introduction}

Neural operators learn mappings between function spaces and provide an efficient framework for solving families of PDEs \cite{kovachkiNeuralOperatorLearning2023}. Representative methods, such as DeepONet \cite{luLearningNonlinearOperators2021a} and the Fourier Neural Operator (FNO) \cite{liFourierNeuralOperator2021b}, have shown strong approximation capability across varying inputs and problem settings. Physics-informed methods, including PINNs \cite{raissiPhysicsinformedNeuralNetworks2019a} and deep energy methods \cite{nguyen-thanhDeepEnergyMethod2020}, further incorporate governing equations, boundary conditions, or variational principles to reduce reliance on labeled solution data. For time-dependent PDEs, existing learning-based solvers usually learn temporal responses from transient trajectories. Some methods directly learn mappings from initial and boundary conditions, forcing, and problem parameters to full spatiotemporal solution fields \cite{liFourierNeuralOperator2021b,diabTemporalNeuralOperator2025a,yuInverseScatteringInspired2026}, while others learn temporal propagators and recursively advance the system state \cite{liuDeepPropNetRecursiveDeep2022,brandstetterMessagePassingNeural2023}. In both cases, time evolution is treated as part of the learned mapping.

For systems governed by known PDEs, however, the temporal dynamics are already specified by the equations. Classical PDE theory provides an explicit \emph{analytical structure} that separates spatial representation from temporal evolution \cite{evansPartialDifferentialEquations2022,straussPartialDifferentialEquations2007}. For a class of linear boundary-value problems, the solution can be written as a lifting function plus a modal expansion, where the lifting function enforces nonhomogeneous boundary conditions and the spatial eigenmodes form the modal basis. PDEs with the same computational domain, spatial operator, and homogeneous boundary-condition space can share this spatial analytical structure, while their modal coefficients follow equation-specific temporal dynamics. This motivates learning reusable analytical structures and evolving them according to the known dynamics of the target PDE.

We define PDEs sharing the same computational domain, spatial operator, and homogeneous boundary-condition space as a \emph{PDE family}. Within a family, steady-state, diffusion, and wave equations can reuse the same spatial modal structure, while different temporal dynamics produce distinct transient responses. The learning target thus shifts from a PDE-specific solver to reusable analytical structures shared within the family. The PDE families considered here include diffusion- and wave-type dynamics, covering heat transfer, mass transfer, wave propagation, and vibration.

\begin{figure}[t]
    \centering
    \includegraphics[width=\linewidth]{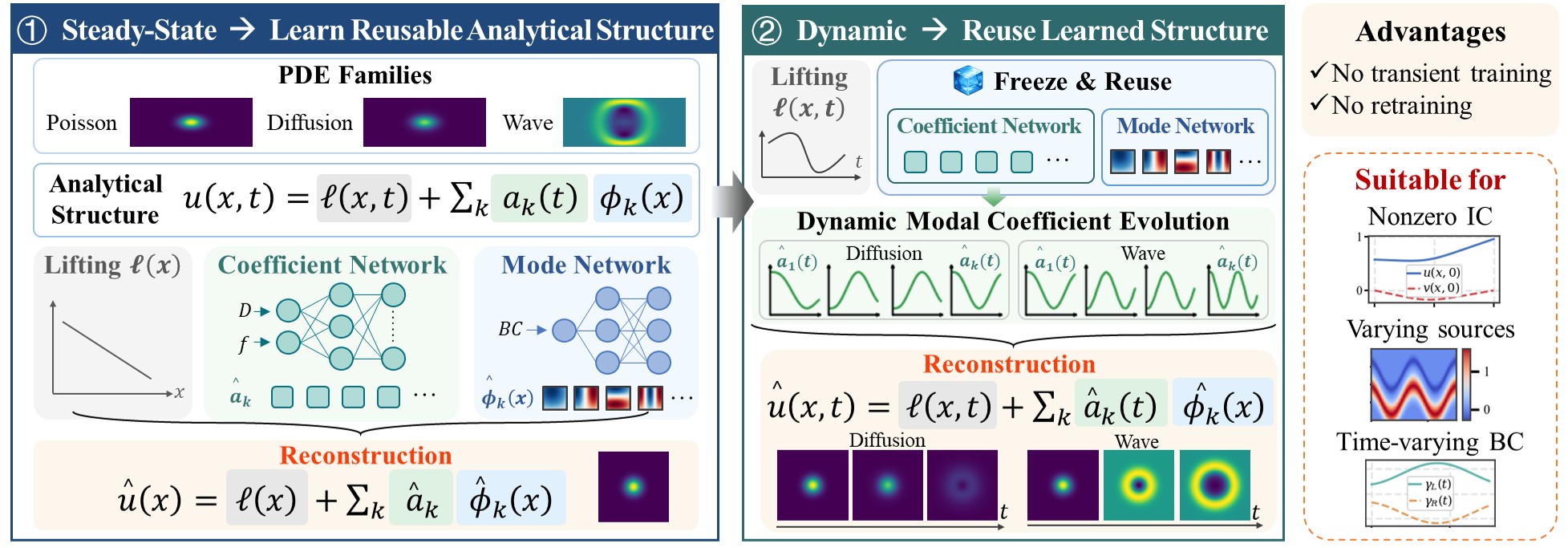}
    \caption{\textbf{Overview of ANNO.} ANNO learns reusable analytical structures from steady-state PDEs, including the lifting function, modal coefficients, and spatial eigenmodes. The learned networks are then frozen and reused for time-dependent PDEs, while the modal coefficients are evolved according to the known target-PDE dynamics. The framework supports nonzero initial conditions, varying sources, and time-varying boundary conditions.}
    \label{fig:anno_framework}
\end{figure}

Based on this, we propose the \textbf{Analytical Neural Operator (ANNO)}, whose overall framework is illustrated in Fig.~\ref{fig:anno_framework}. ANNO represents the solution as \(\hat{u}(x)=\ell(x)+\sum_{k=1}^{K}\hat{a}_{k}\hat{\phi}_{k}(x)\), where \(\ell(x)\) is an analytically derived lifting function, \(\hat{\phi}_{k}(x)\) is produced by the \textbf{Learnable Mode Network} and represents a spatial eigenmode, and \(\hat{a}_{k}\) is predicted by the \textbf{Learnable Coefficient Network}. With eigenstructure constraints, ANNO learns components with explicit mathematical meaning. The learned spatial modes and Learnable Coefficient Network are reused across equations within the same PDE family, while the modal coefficients evolve according to the dynamics of the target PDE.

We evaluate ANNO on 1D Poisson problems, Poisson-to-diffusion transfer, 2D wave problems, 2D and 3D thermal dynamics, ablation studies,  and comparisons with classical numerical modal methods (CNM). Our main contributions are:

\begin{enumerate}[leftmargin=1.4em, itemsep=0pt, topsep=2pt, parsep=0pt, partopsep=0pt]

    \item \textbf{A unified analytical structure for time evolution in PDE families.} We define PDEs sharing the same computational domain, spatial operator, and homogeneous boundary-condition space as a PDE family, and decompose their solution process into reusable analytical structures and equation-specific temporal dynamics. This formulation allows steady-state, diffusion, and wave equations to share spatial modes and steady-state modal representations, while distinct temporal dynamics generate their corresponding transient responses. It therefore shifts the learning target from solving individual PDEs to learning reusable structures at the PDE-family level. The PDE families considered here cover heat transfer, mass transfer, wave propagation, and vibration.

    \item \textbf{Analytical Neural Operator for learning reusable analytical structures.} We propose the Analytical Neural Operator (ANNO), which explicitly embeds the analytical roles of the lifting function, spatial eigenmodes, and modal coefficients into a neural operator. With eigenstructure constraints, ANNO learns representations with explicit mathematical meaning that can be reused across equations in the same PDE family.

    \item \textbf{Reuse of analytical structures for time evolution in PDE families.} ANNO reuses the Learnable Mode Network and Learnable Coefficient Network trained on steady-state problems, and advances the dynamic modal coefficients solely according to the target PDE dynamics to solve transient problems in the same family. This requires neither transient data preparation nor network retraining, thereby reducing the cost of time-dependent PDE solving.

\end{enumerate}

\section{Theoretical Foundation}
\label{sec:theory}

\subsection{PDE Families and Problem Formulation}

We consider PDEs that share a common spatial structure but differ in their temporal dynamics. We define PDEs with the same computational domain $\Omega$, spatial operator, and homogeneous boundary-condition space as a \emph{PDE family}. Within a family, the source term, initial condition, and temporal dynamics may vary, while the spatial analytical structure remains shared. The Poisson, diffusion, and wave equations considered in this work take the representative forms
\begin{align}
-D\Delta u^{\mathrm{P}}(x)
&= f^{\mathrm{P}}(x),
\qquad x\in\Omega,
\label{eq:poisson}
\\[-0.3em]
\frac{\partial u^{\mathrm{D}}(x,t)}{\partial t}
-D\Delta u^{\mathrm{D}}(x,t)
&= f^{\mathrm{D}}(x,t),
\qquad x\in\Omega,
\label{eq:diffusion}
\\[-0.3em]
\rho\frac{\partial^2 u^{\mathrm{W}}(x,t)}{\partial t^2}
+c\frac{\partial u^{\mathrm{W}}(x,t)}{\partial t}
-D\Delta u^{\mathrm{W}}(x,t)
&= f^{\mathrm{W}}(x,t),
\qquad x\in\Omega.
\label{eq:wave}
\end{align}
Although these equations have different temporal forms, they share the same spatial analytical structure when they belong to the same PDE family. We use the Poisson-diffusion pair as the main example below; the wave equation and two-dimensional extension are given in Appendices~\ref{app:b4} and~\ref{app:b5}.

\subsection{Boundary Homogenization and Shared Eigenstructure}
\label{sec:shared_eigenstructure}

For nonhomogeneous boundary conditions, we introduce a lifting function $\ell$ satisfying the original boundary conditions and write
\begin{equation}
u(x,t)=\ell(x,t)+v(x,t),
\label{eq:decomposition}
\end{equation}
where $v$ belongs to the corresponding homogeneous boundary space. Let $B_0$ denote the homogeneous boundary operator, so that $B_0v=0$. The lifting function is obtained analytically from the boundary parameters; the 1D and 2D constructions are given in Appendices~\ref{app:a2} and~\ref{app:a3}.

After homogenization, residual solutions within the same PDE family belong to the same homogeneous boundary space and therefore share the eigenvalue problem
\begin{equation}
-\Delta\phi_k=\lambda_k\phi_k,
\qquad
B_0\phi_k=0,
\label{eq:eigenproblem}
\end{equation}
where $\phi_k$ and $\lambda_k$ are the $k$th spatial eigenmode and eigenvalue, respectively. Since this eigenproblem depends only on the spatial operator, domain, and homogeneous boundary conditions, the same spatial eigenmodes can be reused across equations within the family.

\subsection{Analytical Structure and Temporal Dynamics}

Using the shared spatial eigenmodes, the analytical structure of the Poisson and diffusion residual solutions can be written as

\noindent
\begin{minipage}[t]{0.48\linewidth}
\begin{equation}
v^{\mathrm{P}}(x)
=
\sum_{k=1}^{K}a_k^{\mathrm{P}}\phi_k(x),
\label{eq:poisson_expansion}
\end{equation}
\end{minipage}
\hfill
\begin{minipage}[t]{0.48\linewidth}
\begin{equation}
v^{\mathrm{D}}(x,t)
=
\sum_{k=1}^{K}a_k^{\mathrm{D}}(t)\phi_k(x).
\label{eq:diffusion_expansion}
\end{equation}
\end{minipage}

Substituting these expansions into the governing equations and using Eq.~\ref{eq:eigenproblem} gives

\noindent
\begin{minipage}[t]{0.48\linewidth}
\begin{equation}
D\lambda_k a_k^{\mathrm{P}}
=
q_k^{\mathrm{P}},
\label{eq:poisson_modal}
\end{equation}
\end{minipage}
\hfill
\begin{minipage}[t]{0.48\linewidth}
\begin{equation}
\frac{d a_k^{\mathrm{D}}}{dt}
+
D\lambda_k a_k^{\mathrm{D}}
=
q_k^{\mathrm{D}}(t),
\label{eq:diffusion_modal}
\end{equation}
\end{minipage}

where $q_k$ denotes the projection of the effective residual forcing onto the $k$th eigenmode.

The Poisson coefficient gives the instantaneous steady-state modal response under the current forcing. Over $[t_n,t_{n+1}]$, let $a_{k,n+\frac{1}{2}}^{\mathrm{P}}$ denote the corresponding instantaneous steady-state coefficient. The diffusion coefficient can then be advanced analytically as

\begin{equation}
a_{k,n+1}^{\mathrm{D}}
=
e^{-D\lambda_k\Delta t}a_{k,n}^{\mathrm{D}}
+
\left(1-e^{-D\lambda_k\Delta t}\right)
a_{k,n+\frac{1}{2}}^{\mathrm{P}}.
\label{eq:diffusion_recurrence}
\end{equation}

Thus, the spatial eigenmodes and steady-state modal representation form a reusable analytical structure, while only the modal coefficients are advanced according to the target PDE dynamics. Although explicit basis projection can improve accuracy under time-varying boundary conditions, ANNO adopts approximate modal coefficient carry for computational efficiency, as detailed in Appendix~\ref{app:b3}. For wave equations, the same spatial structure leads to second-order modal dynamics; the analytical update and 2D extension are given in Appendices~\ref{app:b4} and~\ref{app:b5}.

\section{Analytical Neural Operator}
\label{sec:anno}

\noindent\textbf{Overall Architecture.}
As shown in Fig.~\ref{fig:anno_framework}, ANNO embeds the analytical structure established in Section~\ref{sec:theory} into a neural operator:
\begin{equation}
\hat{u}(x)
=
\ell(x)
+
\sum_{k=1}^{K}\hat{a}_k\hat{\phi}_k(x),
\label{eq:anno_reconstruction}
\end{equation}
where $\ell(x)$ is computed by the \textbf{Analytical Lifting Module}, $\hat{\phi}_k(x)$ by the \textbf{Learnable Mode Network}, and $\hat{a}_k$ by the \textbf{Learnable Coefficient Network}. These components correspond to the lifting function, spatial eigenmodes, and modal coefficients in the analytical solution.

\noindent\textbf{Analytical Lifting Module.}
Following Section~\ref{sec:theory}, the Analytical Lifting Module analytically removes the nonhomogeneous boundary contribution and obtains the homogeneous residual solution $v$ through Eq.~\ref{eq:decomposition}. It contains no learnable parameters. The constructions are given in Appendix~\ref{app:lifting}.

\noindent\textbf{Learnable Mode Network.}
The Learnable Mode Network learns spatial eigenmodes from homogeneous boundary information. For 1D problems, the $k$th mode is parameterized as
\begin{equation}
\hat{\phi}_k(x)
=
\hat{A}_k\cos(\hat{\omega}_k\bar{x})
+
\hat{B}_k\sin(\hat{\omega}_k\bar{x}),
\label{eq:learned_mode}
\end{equation}
where $\bar{x}=(x-x_L)/(x_R-x_L)$, and $\hat{A}_k$, $\hat{B}_k$, and $\hat{\omega}_k$ are learned parameters. This form follows the trigonometric structure of the 1D eigenproblem. To avoid mode overlap, ANNO assigns increasing frequency bands to successive modes and normalizes the resulting modes. Details in Appendix~\ref{app:c1}.

\noindent\textbf{Learnable Coefficient Network.}
The Learnable Coefficient Network predicts the steady-state modal coefficients. For each learned mode, the source projection $\hat{q}_k=\langle q,\hat{\phi}_k\rangle$ represents the corresponding modal component of the source term. The network takes diagonally spectrum-normalized source projections, obtained using the boundary-conditioned modal stiffness matrix, together with the diffusion coefficient and outputs $\{\hat{a}_k\}_{k=1}^{K}$. Details in Appendix~\ref{app:c2}.

\noindent\textbf{Reconstruction Module.}
The Reconstruction Module contains no learnable parameters and combines the lifting function, learned modes, and modal coefficients according to Eq.~\ref{eq:anno_reconstruction}.

\noindent\textbf{Structure-Constrained Learning.}
Accurate steady-state prediction alone does not ensure that the learned modes satisfy the eigenstructure in Section~\ref{sec:theory}. ANNO therefore optimizes
\begin{equation}
\mathcal{L}
=
\mathcal{L}_{\mathrm{data}}
+
\lambda_{\mathrm{eig}}\mathcal{L}_{\mathrm{eig}},
\label{eq:anno_loss}
\end{equation}
where $\mathcal{L}_{\mathrm{data}}$ is the relative $L_2$ loss of the residual field and $\mathcal{L}_{\mathrm{eig}}$ constrains $-\Delta\hat{\phi}_k \approx \hat{\lambda}_k\hat{\phi}_k$. Coefficient-based importance weighting is further applied to emphasize modes that contribute more to reconstruction. The full loss and staged training strategy are given in Appendix~\ref{app:c3}.

\noindent\textbf{Reuse of Analytical Structures for Time Evolution.}
After steady-state training, the Learnable Mode Network and Learnable Coefficient Network are frozen and reused for time-dependent PDEs within the same family. At each time step, the instantaneous steady-state modal representation is obtained and evolved according to the known target-PDE dynamics: diffusion follows Eq.~\ref{eq:diffusion_recurrence}, while wave problems update modal displacement and velocity according to the corresponding second-order dynamics (Appendix~\ref{app:b4}). The transient field is reconstructed from the updated coefficients, reused modes, and current lifting function, without retraining on transient trajectories.

\section{Experiments}
\label{sec:experiments}
We evaluate ANNO through 7 experiments covering steady-state learning, reuse for time evolution in 1D, 2D, and 3D, ablation analysis, and comparison with CNM, as summarized in Table~\ref{tab:experiments}. For steady-state problems, we compare ANNO with FNO and DeepONet of comparable parameter counts; for transient problems, we use a fully supervised space-time Fourier Neural Operator (ST-FNO) and POD-DeepPropNet as transient baselines. Details are provided in Appendices~D--K.

\begin{table}[t]
\caption{Overview of the experimental settings and objectives.}
\label{tab:experiments}
\centering
\small
\renewcommand{\arraystretch}{1.10}
\setlength{\tabcolsep}{4.5pt}

\makebox[\linewidth][c]{%
\begin{tabular}{
>{\centering\arraybackslash}m{0.45cm}
>{\raggedright\arraybackslash}m{2.50cm}
>{\centering\arraybackslash}m{3.60cm}
>{\centering\arraybackslash}m{2.20cm}
>{\raggedright\arraybackslash}m{3.60cm}
}
\hline
\textbf{Exp.} &
\textbf{PDE / task} &
\textbf{Grid} &
\textbf{Main variations} &
\textbf{Experimental objective}
\\
\hline

1 &
Poisson &
$(128,-,-)$ &
$D,S,BC$ &
Steady-state prediction and analytical-structure learning
\\[0.3em]

2 &
\begin{tabular}[c]{@{}l@{}}
Poisson
$\rightarrow$ diffusion
\end{tabular} &
\begin{tabular}[c]{@{}c@{}}
$(128,-,-)$
$\rightarrow(128,-,257)$
\end{tabular} &
$D,S^{t},BC^{t},IC$ &
Reuse for 1D diffusion
\\[0.3em]

3 &
\begin{tabular}[c]{@{}l@{}}
Poisson
$\rightarrow$ wave
\end{tabular} &
\begin{tabular}[c]{@{}c@{}}
$(72,48,-)$
$\rightarrow(72,48,129)$
\end{tabular} &
$D,S^{t},BC,IC$ &
Reuse for 2D wave
\\[0.3em]

4 &
\begin{tabular}[c]{@{}l@{}}
Poisson
$\rightarrow$ diffusion
\end{tabular} &
\begin{tabular}[c]{@{}c@{}}
$(72,48,-)$
$\rightarrow(72,48,129)$
\end{tabular} &
$D,S^{t},BC^{t},IC$ &
Reuse for 2D engineering thermal dynamics
\\[0.3em]

5 &
\begin{tabular}[c]{@{}l@{}}
Poisson
$\rightarrow$ diffusion
\end{tabular} &
\begin{tabular}[c]{@{}c@{}}
$(24,54,32,-)$
$\rightarrow $ \\
$(24,54,32,129)$
\end{tabular} &
$S^{t},BC^{t},IC$ &
Reuse for 3D engineering thermal dynamics
\\[0.3em]

6 &
Exp.~4 ablation &
Same as Exp.~4 &
Components &
Component analysis
\\[0.3em]

7 &
ANNO vs. CNM &
$(288,192,129)$ &
$BC^{t},\rho$ &
Comparison with CNM
\\

\hline
\end{tabular}%
}

\vspace{0.2em}

\parbox{0.98\linewidth}{\footnotesize
Grid entries follow $(N_x,N_y,N_t)$ for 1D and 2D problems and $(N_x,N_y,N_z,N_t)$ for the 3D problem, with absent dimensions indicated by ``-''. $D$, $S$, $BC$, and $IC$ denote variations in the spatial-operator coefficient, source or excitation, boundary condition, and initial condition. Superscript $t$ denotes temporal variation, $\rho$ denotes the basis update ratio, and the arrow indicates reuse from steady-state to time-dependent problems.
}

\end{table}

\subsection{Can ANNO Accurately Recover Steady-State Solutions and Their Analytical Structure?}
\label{sec:exp1}

Experiment~1 evaluates ANNO on 1D Poisson problems with varying diffusion coefficients, source terms, and boundary conditions. We assess both solution accuracy and analytical-structure learning. Detailed settings are provided in Appendix~\ref{app:exp1}, with results shown in Fig.~\ref{fig:exp1}. Figures~\ref{fig:exp1}(a-b) show that ANNO maintains low errors across all eight boundary-condition combinations, with median relative \(L_2\) errors between \(0.0273\%\) and \(0.0684\%\), lower than those of FNO and DeepONet. Figure~\ref{fig:exp1}(c) compares the learned modes with numerical eigenmodes. For the hardest RR case, all four modal correlations exceed \(0.9999\), with closely matching energy spectra. These results show that ANNO achieves high steady-state accuracy while recovering the underlying analytical structure, including spatial modes and modal representations, which is reused in the time-dependent experiments.

\begin{figure}[t]
    \centering
    \includegraphics[width=\linewidth]{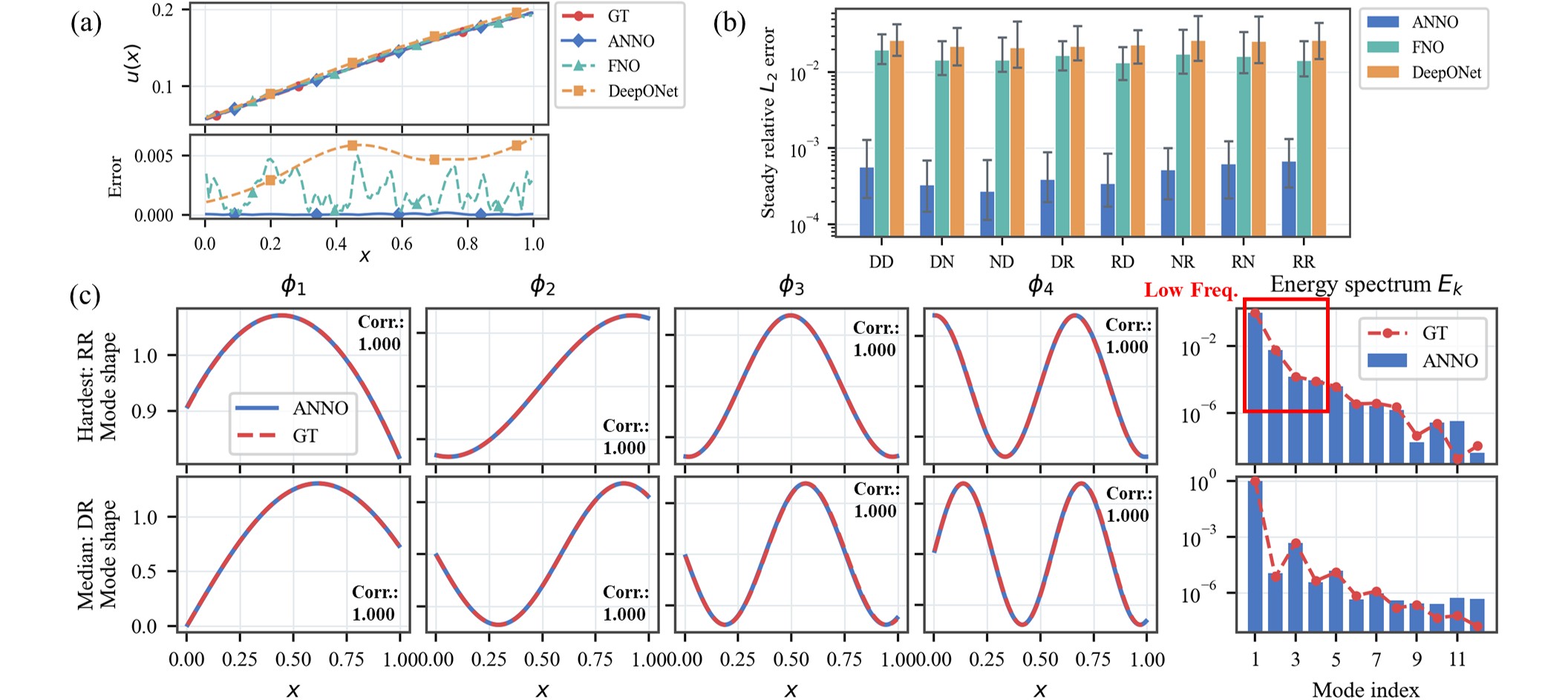}
    \caption{\textbf{Steady-state prediction and analytical-structure learning on 1D Poisson problems.}
    (a) Ground truth and predictions from ANNO, FNO, and DeepONet for a representative test sample.
    (b) Relative \(L_2\) errors across eight boundary-condition combinations.
    (c) First four GT and learned eigenmodes for the hardest RR case and a median DR case, together with their modal energy spectra.}
    \label{fig:exp1}
\end{figure}

\subsection{Can Learned Analytical Structure Be Reused for Diffusion Dynamics?}
\label{sec:exp2}
Experiment~2 evaluates whether the analytical structure learned from steady-state Poisson problems in Experiment~1 can be reused for diffusion dynamics without transient training. We consider six dynamic scenarios: \textbf{Static-0} with zero initial residual and static source and boundary conditions; \textbf{Static-NZ} with a nonzero initial condition; \textbf{Modulated} with time-varying source amplitude; \textbf{Moving} with a spatially moving source; \textbf{Time-BC} with time-varying boundary values; and \textbf{Combined} with nonzero initial conditions, time-varying sources, and boundaries. Combined with eight boundary-condition combinations and varying diffusion coefficients, these scenarios form 48 types of transient problems. We compare ANNO with fully supervised ST-FNO and POD-DeepPropNet; details are provided in Appendix~\ref{app:exp2}.

Figure~\ref{fig:exp2}(a) shows four representative cases (\textbf{Static-NZ}, \textbf{Moving}, \textbf{Time-BC}, and \textbf{Combined}), where ANNO closely matches the GT throughout the spatiotemporal domain with small pointwise errors. Figure~\ref{fig:exp2}(b) shows an overall mean relative \(L_2\) error of \(0.1910\%\) for ANNO, compared with \(22.7527\%\) for ST-FNO and \(45.5992\%\) for POD-DeepPropNet. Figure~\ref{fig:exp2}(c) shows that ANNO's error remains near \(10^{-3}\) throughout the evolution interval. Notably, ANNO requires no transient training trajectories, whereas ST-FNO and POD-DeepPropNet are trained on 1,536 complete trajectories, corresponding to 394,752 stored solution fields.

\begin{figure}[t]
    \centering
    \includegraphics[width=\linewidth]{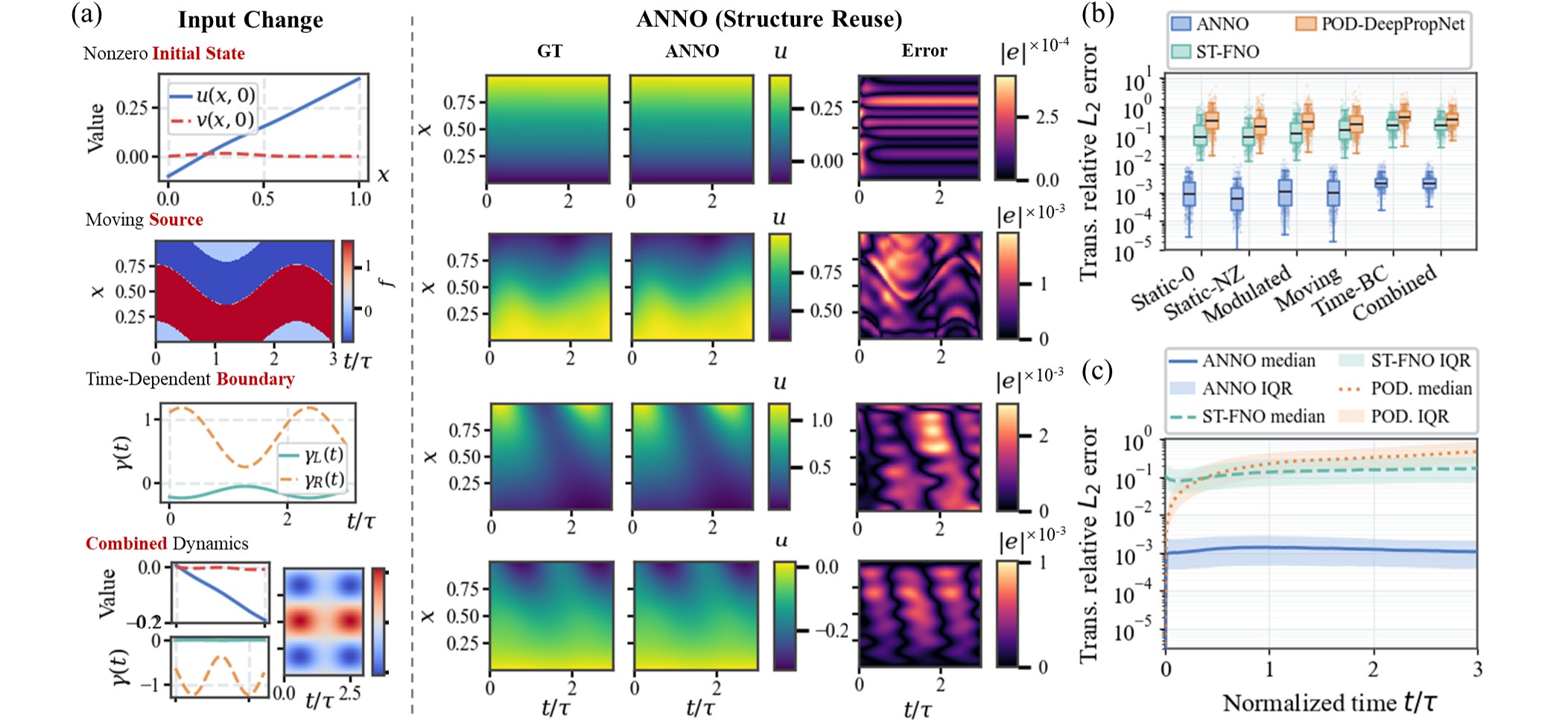}
    \caption{\textbf{Reuse of steady-state analytical structure for 1D diffusion dynamics.} (a) Four representative dynamic cases; changing inputs are shown on the left, followed by GT, ANNO prediction, and pointwise absolute error. (b) Full-trajectory relative \(L_2\) error comparison. (c) Relative \(L_2\) error over normalized time; curves show the median and shaded regions denote the interquartile range.}
    \label{fig:exp2}
\end{figure}

\subsection{Can Learned Analytical Structure Be Reused for 2D Wave Dynamics?}
\label{sec:exp3}

Experiment~3 extends ANNO to 2D space and second-order wave dynamics. We consider a tensioned membrane with elastic supports, governed by the steady-state and transient equations
\begin{equation}
-T\nabla^2 w(x,y)
=
p(x,y),
\label{eq:wave_steady}
\end{equation}
\begin{equation}
\rho\frac{\partial^2 w(x,y,t)}{\partial t^2}
+
c\frac{\partial w(x,y,t)}{\partial t}
-
T\nabla^2 w(x,y,t)
=
p(x,y,t),
\label{eq:wave_dynamic}
\end{equation}
where \(w\) is the membrane displacement, \(T\) is the membrane tension, \(\rho\) and \(c\) are the areal density and damping coefficient, and \(p\) is the external load. The steady-state dataset varies the membrane tension, elastic supports, and spatial load distribution, while the dynamic problems include localized pulses, harmonic excitation, and frequency sweeps. Detailed settings are provided in Appendix~\ref{app:exp3}.

Figure~\ref{fig:exp3}(a) shows that the learned 2D spatial modes closely match the corresponding numerical eigenmodes. Figure~\ref{fig:exp3}(b) shows representative displacement fields at three times, where ANNO closely follows the numerical ground truth with small pointwise errors. The modal coefficients in Fig.~\ref{fig:exp3}(c) and the normalized mechanical energy in Fig.~\ref{fig:exp3}(d) also follow the reference evolution, showing that the reused spatial structure supports the second-order modal dynamics. Figure~\ref{fig:exp3}(e) compares full-trajectory errors across the three excitation cases. The overall mean relative \(L_2\) error is \(0.3823\%\) for ANNO, compared with \(30.0212\%\) for ST-FNO and \(183.1742\%\) for POD-DeepPropNet. ANNO is trained on 5,000 steady-state solution fields and uses no transient trajectories for network training, whereas each baseline is trained on 96 complete wave trajectories with 129 stored fields per trajectory, corresponding to 12,384 transient solution fields. These results show that the analytical structure learned from steady-state problems can be reused for 2D second-order wave evolution.

\begin{figure}[t]
    \centering
    \includegraphics[width=\linewidth]{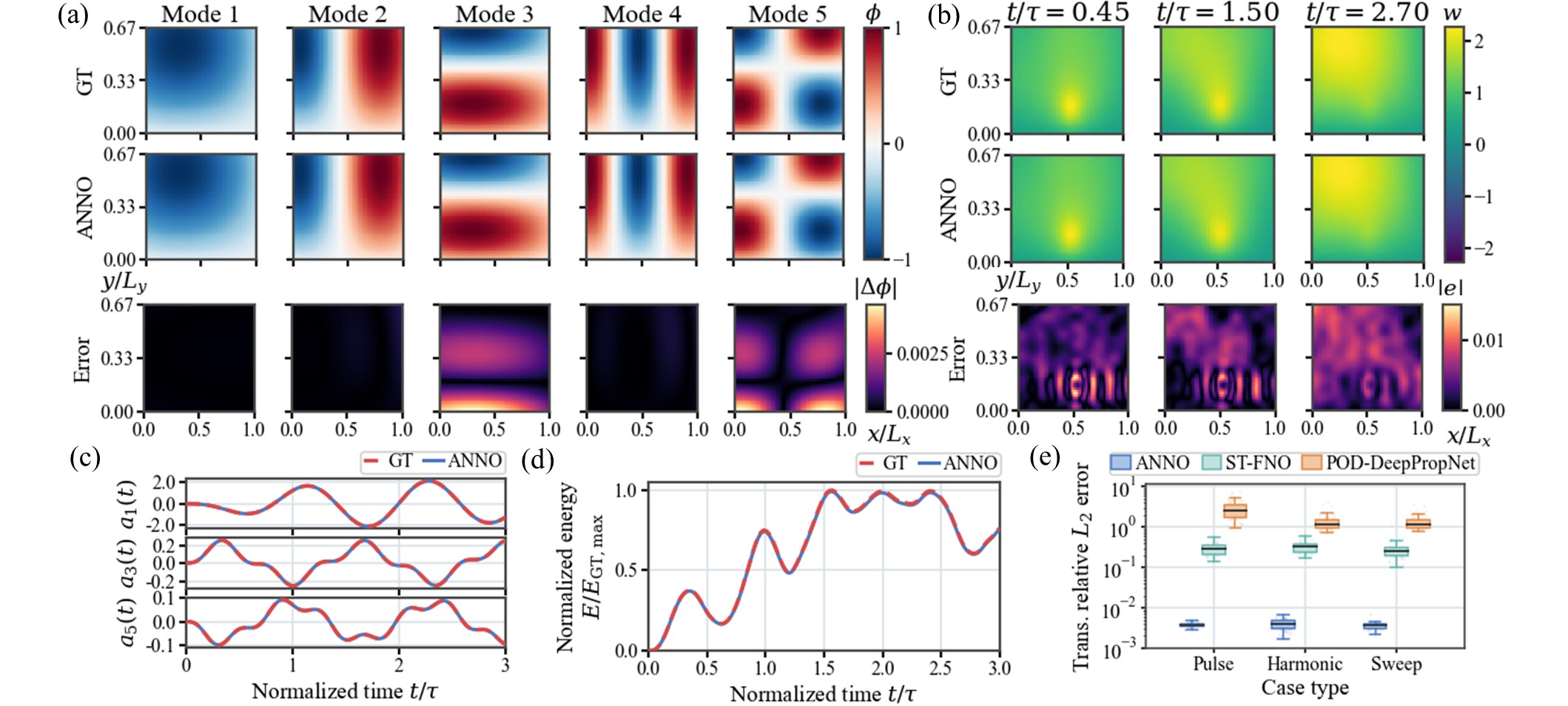}
    \caption{\textbf{2D wave dynamics with reused analytical structure.} (a) First five GT and learned spatial eigenmodes with pointwise absolute differences. (b) GT, ANNO prediction, and pointwise absolute error at three representative times. (c) Evolution of modal coefficients for Modes 1, 3, and 5. (d) Normalized mechanical-energy evolution. (e) Full-trajectory relative \(L_2\) errors of ANNO, ST-FNO, and POD-DeepPropNet for localized-pulse, harmonic-excitation, and frequency-sweep cases.}
    \label{fig:exp3}
\end{figure}

\subsection{Can Learned Analytical Structure Be Reused for Thermal Dynamics?}
\label{sec:exp4}

Experiment~4 evaluates ANNO on a 2D battery bottom cooling plate with nonuniform heat generation and complex cooling boundaries. The steady-state and transient temperature fields satisfy
\begin{equation}
-k\nabla^2 T(x,y)
=
Q(x,y),
\label{eq:thermal_steady}
\end{equation}
\begin{equation}
C_v\frac{\partial T(x,y,t)}{\partial t}
-
k\nabla^2 T(x,y,t)
=
Q(x,y,t),
\label{eq:thermal_dynamic}
\end{equation}
where \(T\) is temperature, \(k\) is thermal conductivity, \(C_v\) is volumetric heat capacity, and \(Q\) is the equivalent volumetric heat source. Water-cooled edges satisfy \(k\frac{\partial T}{\partial n}+h(t)(T-T_c(t))=0\), where \(h\) is the heat-transfer coefficient and \(T_c\) is coolant temperature; the remaining edges are adiabatic.

The steady-state dataset varies the thermal conductivity, cooling topology and orientation, heat-transfer coefficient, coolant temperature, and cell heat-generation pattern. Five transient cases are considered: \textbf{Cold}, \textbf{Pulse}, \textbf{Periodic}, \textbf{Cooling}, and \textbf{Combined}, covering cold start, temporary power increase, periodic power variation, changing cooling conditions, and simultaneous source and cooling variations, respectively. Detailed settings are provided in Appendix~\ref{app:exp4}. All reported thermal relative $L_2$ errors are computed on the reconstructed temperature rise $T-T_{\mathrm{ref}}$, with $T_{\mathrm{ref}}=298.15\,\mathrm{K}$.

\begin{figure}[t]
    \centering
    \includegraphics[width=\linewidth]{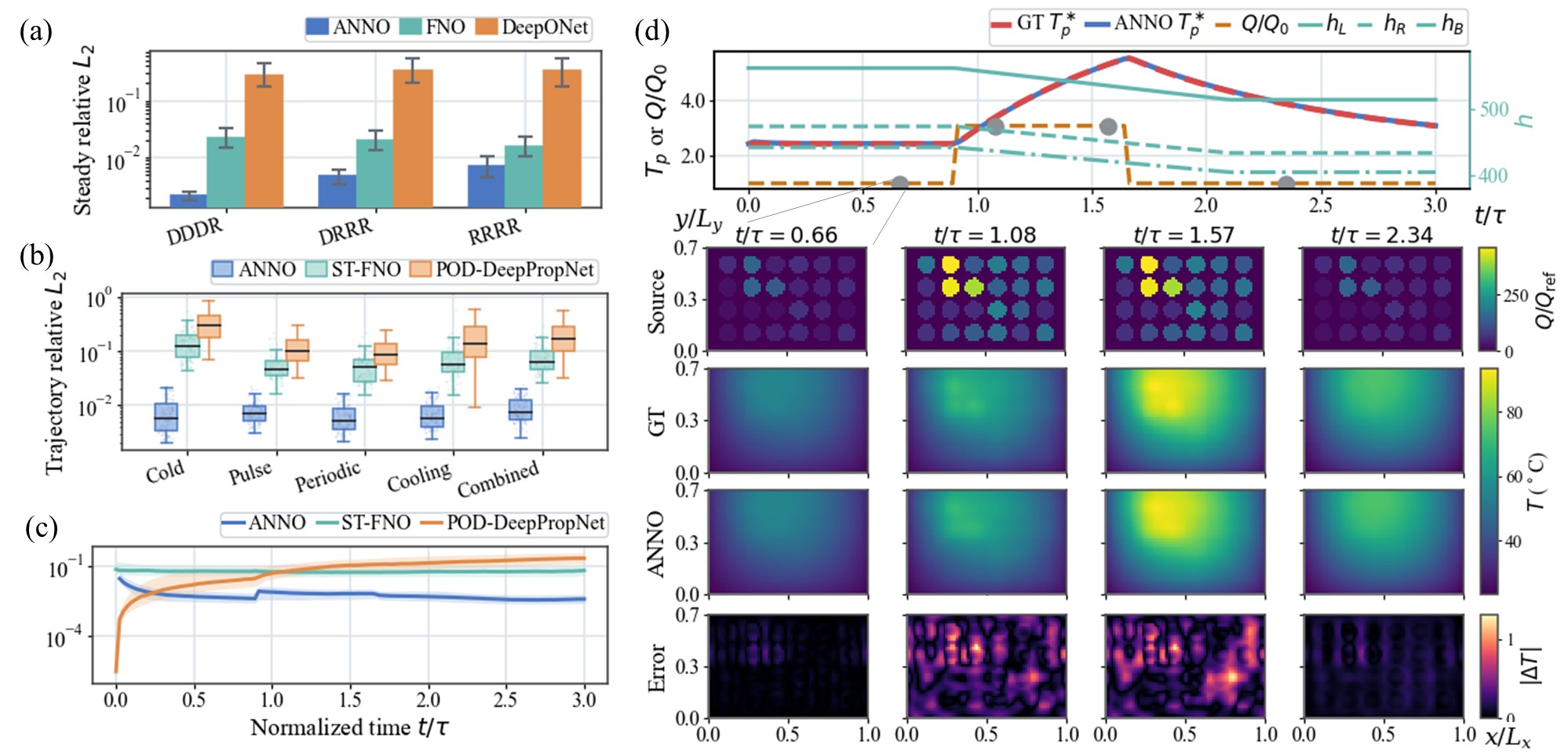}
    \caption{\textbf{ANNO on 2D engineering thermal dynamics.} (a) Steady-state relative \(L_2\) errors under three cooling topologies. (b) Full-trajectory relative \(L_2\) errors for five dynamic cases. (c) Relative \(L_2\) error over normalized time. (d) Representative Combined case showing the time-varying heat source and cooling conditions, together with GT, ANNO, and pointwise absolute error at four times.}
    \label{fig:exp4}
\end{figure}

Figure~\ref{fig:exp4}(a) shows that ANNO achieves low steady-state errors across the three cooling topologies and is more accurate than FNO and DeepONet. Figure~\ref{fig:exp4}(b) compares transient prediction across the five dynamic cases. ANNO maintains low trajectory errors in all cases, including the \textbf{Cooling} and \textbf{Combined} cases with time-varying cooling conditions, while ST-FNO and POD-DeepPropNet exhibit substantially larger errors. Figure~\ref{fig:exp4}(c) further shows that the ANNO error remains low throughout the full evolution interval. Figure~\ref{fig:exp4}(d) visualizes a representative \textbf{Combined} case. The heat source undergoes a temporary increase while the cooling conditions change continuously, producing a strongly time-dependent temperature field. ANNO closely follows the GT at all four representative times, including during the coupled source and boundary transition. These results show that the analytical structure learned from steady-state problems can be reused for 2D engineering thermal dynamics with heterogeneous heat sources and time-varying cooling boundaries.

\subsection{Can Learned Analytical Structure Be Reused for 3D Thermal Dynamics?}
\label{sec:exp5}

Experiment~5 extends ANNO to a 3D engineering thermal problem to examine whether analytical structures learned from steady-state problems can be reused for three-dimensional transient evolution. We consider a battery module consisting of six cells arranged in a $3\times2$ layout. Detailed settings are provided in Appendix~\ref{app:exp5}. The steady-state and transient temperature fields satisfy
\begin{equation}
-\nabla\cdot\left(\mathbf{K}\nabla T(\mathbf{x})\right)
=Q(\mathbf{x}),
\label{eq:thermal3d_steady}
\end{equation}
\begin{equation}
C_v\frac{\partial T(\mathbf{x},t)}{\partial t}
-\nabla\cdot\left(\mathbf{K}\nabla T(\mathbf{x},t)\right)
=Q(\mathbf{x},t),
\label{eq:thermal3d_dynamic}
\end{equation}
where $\mathbf{K}=\operatorname{diag}(k_x,k_y,k_z)$ denotes anisotropic thermal conductivity, $C_v$ volumetric heat capacity, and $Q$ volumetric heat generation. The bottom surface is adiabatic, and the other five are convective.

\begin{figure*}[t]
    \centering
    \includegraphics[width=\textwidth]{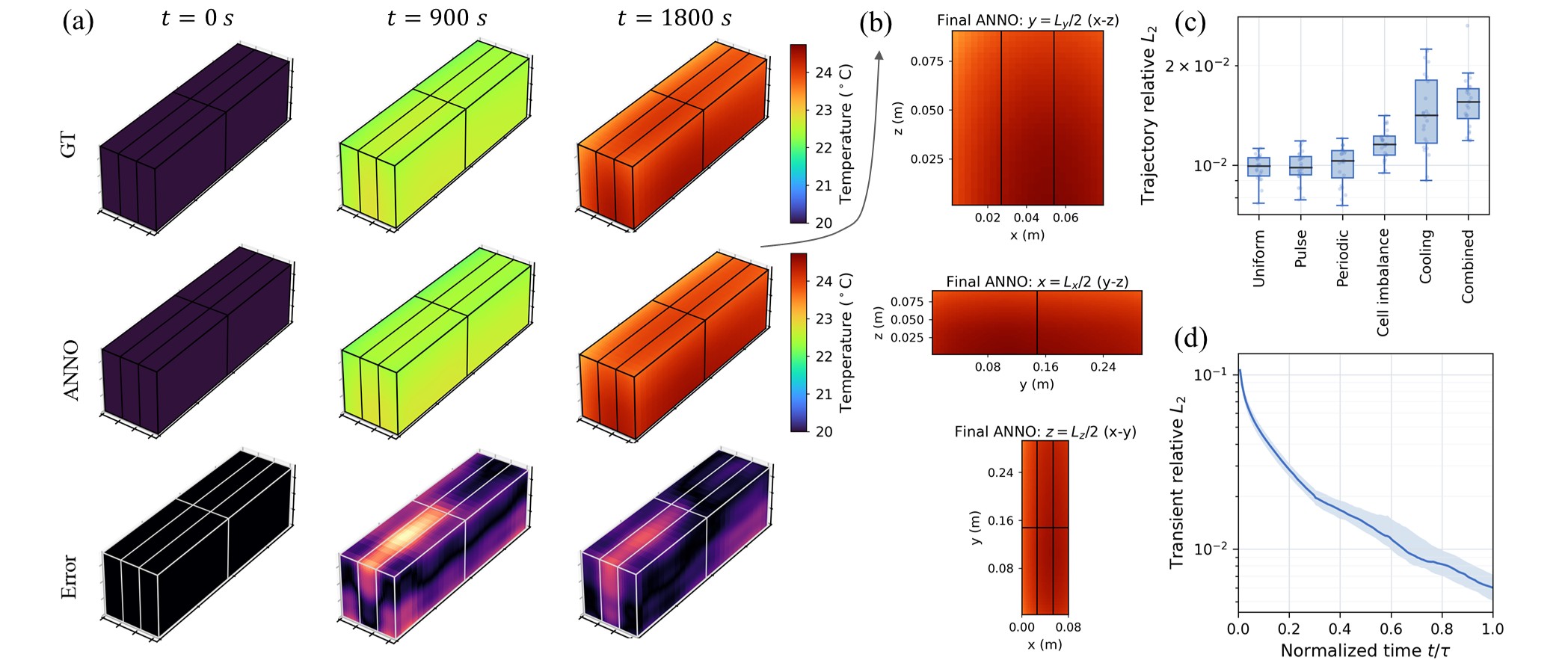}
    \caption{
    ANNO on 3D engineering thermal dynamics.
    (a) Three-dimensional temperature fields at three representative times, showing GT, ANNO prediction, and pointwise absolute error.
    (b) Final-time ANNO temperature distributions on three orthogonal central slices.
    (c) Full-trajectory relative $L_2$ errors across six dynamic cases.
    (d) Instantaneous spatial relative $L_2$ error over normalized time.
    }
    \label{fig:exp5}
\end{figure*}

The steady-state dataset varies the heat-transfer coefficients and cell-wise heat-generation patterns. Six transient cases are considered: \textbf{Uniform}, \textbf{Pulse}, \textbf{Periodic}, \textbf{Cell Imbalance}, \textbf{Cooling}, and \textbf{Combined}, covering constant heating, temporary and periodic power variations, nonuniform cell heating, time-varying cooling conditions, and their combinations. Figure~\ref{fig:exp5}(a--c) shows that ANNO accurately captures 3D temperature evolution and spatial distributions, achieving a mean relative $L_2$ error of 1.2012\% across 144 transient test trajectories. The instantaneous relative error decreases over time, with larger early-time errors mainly due to the small temperature-rise magnitude (Fig.~\ref{fig:exp5}(d)). These results demonstrate accurate reuse of learned analytical structures for 3D thermal dynamics.

\subsection{Ablation Study}
\label{sec:ablation}

Experiment~6 uses the Experiment~4 dataset to evaluate ANNO's main structural components. We consider the full ANNO and four variants: \textbf{No Lift.}, which removes the Analytical Lifting Module; \textbf{MLP Basis}, which replaces the trigonometric modal representation with an MLP; \textbf{No Freq.}, which removes the frequency-band strategy; and \textbf{Data Loss}, which removes the eigenstructure constraint. We also conduct a \(2\times2\) comparison of learned versus numerical spatial modes and learned versus analytical modal coefficients. Details are provided in Appendix~\ref{app:exp6}.

\begin{figure}[t]
    \centering
    \includegraphics[width=\linewidth]{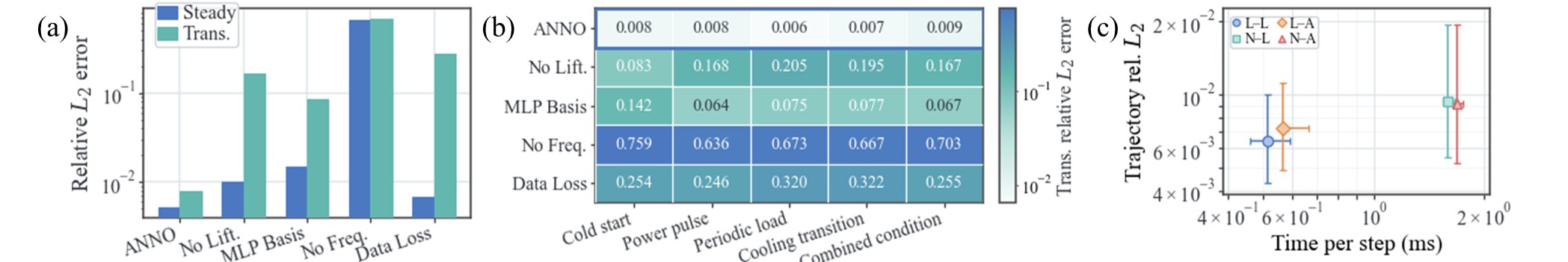}
    \caption{\textbf{ANNO ablation and modal analysis.} (a) Steady-state and full-trajectory relative \(L_2\) errors for ablations. (b) Case-wise full-trajectory relative \(L_2\) errors. (c) Full-trajectory relative \(L_2\) error versus single-step computation time for four mode--coefficient configurations.}
    \label{fig:ablation}
\end{figure}

Figure~\ref{fig:ablation}(a) shows that removing the analytical lifting, trigonometric modal representation, or frequency-band strategy degrades either steady-state or transient accuracy. In particular, \textbf{No Freq.} produces the largest errors, while \textbf{MLP Basis} also substantially increases transient errors, highlighting the importance of structured modal representations for time evolution. \textbf{Data Loss} retains low steady-state error but exhibits substantially higher transient error, showing that accurate steady-state fitting alone does not guarantee reusable spatial structure. These trends persist across all five dynamic conditions in Fig.~\ref{fig:ablation}(b). Figure~\ref{fig:ablation}(c) compares four mode--coefficient configurations. The learned-mode configurations achieve lower trajectory errors and shorter single-step computation times. Their median trajectory errors are \(0.6433\%\) and \(0.7305\%\), compared with \(0.9348\%\) and \(0.9219\%\) for the numerical-mode configurations, while the median computation times are \(0.513\) and \(0.564\) ms per step versus \(1.594\) and \(1.685\) ms per step. Numerical modes require eigensolves for basis updates, whereas learned modes are obtained through forward passes. These results demonstrate the accuracy and computational efficiency of learned spatial modes over numerical modes.

\setlength{\columnsep}{4pt}
\setlength{\intextsep}{2pt}

\subsection{Comparison with Classical Numerical Modal Methods}
\label{sec:exp7}

We compare ANNO with the classical numerical modal method (CNM) under time-varying boundary conditions, evaluating prediction accuracy and online cost across basis update ratios $\rho\in\{0,0.01,0.1,0.25,0.5,0.75,1.0\}$. An independent transient test dataset follows the physical parameter ranges of Experiment~4. CNM uses an efficient tridiagonal eigensolver, and both methods employ the same lazy caching strategy. Details are provided in Appendix~\ref{app:exp7}.

\begin{wraptable}{r}{0.52\columnwidth}
    \centering
    \vspace{-10pt}
    \caption{Accuracy and online computational time.}
    \label{tab:exp7}
    \small
    \setlength{\tabcolsep}{2.5pt}
    \renewcommand{\arraystretch}{1.10}
    \begin{tabular}{cccccc}
        \toprule
        \multirow{2}{*}{Method} &
        \multirow{2}{*}{Transfer} &
        \multirow{2}{*}{Error (\%)} &
        \multicolumn{3}{c}{Online time (s)} \\
        \cmidrule(lr){4-6}
        & & & $\rho=0$ & $\rho=0.5$ & $\rho=1$ \\
        \midrule
        ANNO & MC & \textbf{1.6681} & 0.2695 & 0.4118 & 0.5589 \\
        CNM  & MC & 1.9912 & 0.3056 & 0.4520 & 0.5998 \\
        ANNO & BP & \textbf{0.8493} & 0.4146 & 0.5507 & 0.7041 \\
        CNM  & BP & 1.3479 & 0.4123 & 0.5569 & 0.7031 \\
        \bottomrule
    \end{tabular}
    \vspace{0pt}
\end{wraptable}

ANNO achieves lower prediction errors than CNM under both state-transfer strategies, with mean relative errors of 1.6681\% versus 1.9912\% under MC and 0.8493\% versus 1.3479\% under BP. MC reduces online computation time by avoiding explicit basis projection, at the cost of higher prediction errors. With the same caching strategy, ANNO is faster than CNM under MC, while their BP costs are comparable. Unlike classical modal methods that truncate the eigenmode expansion, ANNO learns to approximate target solutions using a finite number of modes, explaining its accuracy advantage at the same modal budget. ANNO requires approximately 35~s for dataset generation and 3709~s for training. At $\rho=1$, ANNO saves 0.0409~s per trajectory relative to CNM under MC, requiring approximately 91.5k trajectories to offset its offline costs.

\section{Related Work}

Building on DeepONet~\citep{luLearningNonlinearOperators2021a} and FNO~\citep{liFourierNeuralOperator2021b}, neural operators have evolved from function-space mappings to graph-based, multiscale, and geometry-aware approaches. The Multipole Graph Neural Operator~\citep{liMultipoleGraphNeural2020} handles irregular discretizations; Multiwavelet-Based Operator Learning~\citep{guptaMultiwaveletbasedOperatorLearning2021} captures multiscale features; and the Geometry-Informed Neural Operator~\citep{liGeometryinformedNeuralOperator2023} addresses complex geometries. For time-dependent PDEs, methods typically predict full spatiotemporal fields~\citep{liFourierNeuralOperator2021b,diabTemporalNeuralOperator2025a,yuInverseScatteringInspired2026} or learn recursive propagators~\citep{liuDeepPropNetRecursiveDeep2022,brandstetterMessagePassingNeural2023}. Meanwhile, PINNs~\citep{raissiPhysicsinformedNeuralNetworks2019a}, the Deep Ritz Method~\citep{eDeepRitzMethod2018a}, DEM~\citep{nguyen-thanhDeepEnergyMethod2020}, and PINO~\citep{liPhysicsinformedNeuralOperator2024} incorporate governing equations through PDE residuals, variational principles, or energy functionals. Recent studies have incorporated structured spatial representations into operator learning. POD-DeepONet~\citep{luComprehensiveFairComparison2022a} uses data-derived POD modes as a fixed basis; Basis Operator Network~\citep{huaBasisOperatorNetwork2023} learns low-dimensional modes; the Laplacian Eigenfunction-Based Neural Operator~\citep{wangLaplacianEigenfunctionbasedNeural2025} employs Laplacian eigenfunctions for reaction--diffusion dynamics; and the Reduced Basis Neural Operator~\citep{qiuVariationallyCorrectOperator2026} combines reduced spaces with variational formulations. These methods demonstrate the value of structured bases but primarily target operator approximation rather than reusable analytical structures.

ANNO advances this direction but differs from existing approaches. Rather than extracting a fixed empirical basis from solution snapshots or using a preconstructed spatial representation, ANNO learns an eigenstructure constrained by the homogeneous boundary space from steady-state problems and reuses it for time evolution according to the known dynamics of the target PDE.

\section{Conclusion and Future Work}

We propose the Analytical Neural Operator (ANNO), which explicitly embeds the analytical roles of the lifting function, spatial eigenmodes, and modal coefficients into a neural operator. ANNO learns these structures from steady-state problems under eigenstructure constraints and reuses them for time evolution within a PDE family. After steady-state training, the learned networks are frozen, and the modal coefficients are advanced according to the target PDE dynamics without transient training or parameter updates. Experiments on 1D diffusion, 2D wave, and 2D and 3D thermal dynamics show that the learned analytical structure remains effective under nonzero initial conditions, spatiotemporally varying sources, time-varying boundaries, and varying physical parameters. Comparisons with classical numerical methods further demonstrate the accuracy advantage of ANNO.

The current ANNO relies on classical separable solution structures and a well-defined spatial eigenproblem. Strongly heterogeneous coefficients, complex geometries, and strongly nonlinear operators may break this structure or make a compact reusable eigenrepresentation difficult to construct, limiting the direct applicability of the current formulation. Future work will extend ANNO toward reusable approximate spatial structures for nonseparable, heterogeneous, and nonlinear PDE families while retaining the analytical organization of the solution.

\subsection*{Reproducibility statement}

Detailed theoretical derivations, model implementations, and experimental settings are provided in the appendices to support reproducibility. Appendices~A--B provide the derivations of boundary homogenization, analytical solution structures, and analytical time evolution. Appendix~C describes the ANNO architecture, structure-constrained learning, and training strategy. Appendices~D--I and~K provide the dataset construction, baseline configurations, training settings, and evaluation metrics for the experiments, while Appendix~J describes the reference numerical solvers and their verification. The source code and scripts for reproducing the experiments will be released upon publication.

\subsection*{AI use statement}

In this work, we used generative AI tools to assist with English translation, language polishing, literature search, and code debugging. We did not use generative AI tools to generate experimental results or scientific conclusions, and other required disclosure tasks are not applicable to this work. All AI-assisted text was reviewed and revised by the authors, identified references were manually verified by the authors, and AI-assisted code was inspected and tested by the authors. We take responsibility for the final content of this work, including text, code, references, and other artifacts produced or modified with the aid of generative AI.

\subsection*{Acknowledgments}
This work was supported by the National Natural Science Foundation of China (Grant Nos. 52277220 and 52607367), the Independent Research Project of the State Key Laboratory of Intelligent Green Vehicle and Mobility, Tsinghua University (Grant No. ZZ-ZD-20250103), the Grant for Basic Science Research Projects from the Sumitomo Foundation, and the Postdoctoral Fellowship Program of CPSF (Grant No. GZC20260342).

\bibliography{ANNO}

@misc{brandstetterMessagePassingNeural2023,
  title = {Message Passing Neural {{PDE}} Solvers},
  author = {Brandstetter, Johannes and Worrall, Daniel and Welling, Max},
  year = 2023,
  month = mar,
  number = {arXiv:2202.03376},
  eprint = {2202.03376},
  primaryclass = {cs.LG},
  publisher = {arXiv},
  doi = {10.48550/arXiv.2202.03376},
  urldate = {2026-09-23},
  archiveprefix = {arXiv}
}

@article{diabTemporalNeuralOperator2025a,
  title = {Temporal Neural Operator for Modeling Time-Dependent Physical Phenomena},
  author = {Diab, Waleed and Al Kobaisi, Mohammed},
  year = 2025,
  month = sep,
  journal = {Scientific Reports},
  volume = {15},
  number = {1},
  pages = {32791},
  publisher = {Nature Publishing Group},
  issn = {2045-2322},
  doi = {10.1038/s41598-025-16922-5},
  urldate = {2026-09-23},
  copyright = {2025 The Author(s)},
  langid = {english}
}

@article{eDeepRitzMethod2018a,
  title = {The Deep Ritz Method: {{A}} Deep Learning-Based Numerical Algorithm for Solving Variational Problems},
  shorttitle = {The {{Deep Ritz Method}}},
  author = {E, Weinan and Yu, Bing},
  year = 2018,
  month = mar,
  journal = {Communications in Mathematics and Statistics},
  volume = {6},
  number = {1},
  pages = {1--12},
  issn = {2194-671X},
  doi = {10.1007/s40304-018-0127-z},
  urldate = {2026-09-05},
  langid = {english}
}

@book{evansPartialDifferentialEquations2022,
  title = {Partial Differential Equations},
  author = {Evans, Lawrence C.},
  year = 2022,
  month = mar,
  publisher = {American Mathematical Society},
  googlebooks = {Ott1EAAAQBAJ},
  isbn = {978-1-4704-6942-9},
  langid = {english}
}

@inproceedings{guptaMultiwaveletbasedOperatorLearning2021,
  title = {Multiwavelet-Based Operator Learning for Differential Equations},
  booktitle = {Advances in {{Neural Information Processing Systems}}},
  author = {Gupta, Gaurav and Xiao, Xiongye and Bogdan, Paul},
  year = 2021,
  volume = {34},
  pages = {24048--24062},
  publisher = {Curran Associates, Inc.},
  urldate = {2026-09-05}
}

@article{huaBasisOperatorNetwork2023,
  title = {Basis Operator Network: {{A}} Neural Network-Based Model for Learning Nonlinear Operators via Neural Basis},
  shorttitle = {Basis Operator Network},
  author = {Hua, Ning and Lu, Wenlian},
  year = 2023,
  month = jul,
  journal = {Neural Networks},
  volume = {164},
  pages = {21--37},
  issn = {0893-6080},
  doi = {10.1016/j.neunet.2023.04.017},
  urldate = {2026-09-05}
}

@article{kovachkiNeuralOperatorLearning2023,
  title = {Neural Operator: {{Learning}} Maps between Function Spaces with Applications to {{PDEs}}},
  shorttitle = {Neural {{Operator}}},
  author = {Kovachki, Nikola and Li, Zongyi and Liu, Burigede and Azizzadenesheli, Kamyar and Bhattacharya, Kaushik and Stuart, Andrew and Anandkumar, Anima},
  year = 2023,
  journal = {Journal of Machine Learning Research},
  volume = {24},
  number = {89},
  pages = {1--97},
  issn = {1533-7928},
  urldate = {2026-09-05}
}

@misc{liFourierNeuralOperator2021b,
  title = {Fourier Neural Operator for Parametric Partial Differential Equations},
  author = {Li, Zongyi and Kovachki, Nikola and Azizzadenesheli, Kamyar and Liu, Burigede and Bhattacharya, Kaushik and Stuart, Andrew and Anandkumar, Anima},
  year = 2021,
  month = may,
  number = {arXiv:2010.08895},
  eprint = {2010.08895},
  primaryclass = {cs.LG},
  publisher = {arXiv},
  doi = {10.48550/arXiv.2010.08895},
  urldate = {2026-09-05},
  archiveprefix = {arXiv}
}

@inproceedings{liGeometryinformedNeuralOperator2023,
  title = {Geometry-Informed Neural Operator for Large-Scale {{3D PDEs}}},
  booktitle = {Advances in {{Neural Information Processing Systems}}},
  author = {Li, Zongyi and Kovachki, Nikola and Choy, Chris and Li, Boyi and Kossaifi, Jean and Otta, Shourya and Nabian, Mohammad Amin and Stadler, Maximilian and Hundt, Christian and Azizzadenesheli, Kamyar and Anandkumar, Animashree},
  year = 2023,
  volume = {36},
  pages = {35836--35854},
  publisher = {Curran Associates, Inc.},
  doi = {10.52202/075280-1556},
  urldate = {2026-09-05}
}

@inproceedings{liMultipoleGraphNeural2020,
  title = {Multipole Graph Neural Operator for Parametric Partial Differential Equations},
  booktitle = {Advances in {{Neural Information Processing Systems}}},
  author = {Li, Zongyi and Kovachki, Nikola and Azizzadenesheli, Kamyar and Liu, Burigede and Stuart, Andrew and Bhattacharya, Kaushik and Anandkumar, Anima},
  year = 2020,
  volume = {33},
  pages = {6755--6766},
  publisher = {Curran Associates, Inc.},
  urldate = {2026-09-05}
}

@article{liPhysicsinformedNeuralOperator2024,
  title = {Physics-Informed Neural Operator for Learning Partial Differential Equations},
  author = {Li, Zongyi and Zheng, Hongkai and Kovachki, Nikola and Jin, David and Chen, Haoxuan and Liu, Burigede and Azizzadenesheli, Kamyar and Anandkumar, Anima},
  year = 2024,
  month = may,
  journal = {ACM/JMS Journal of Data Science},
  volume = {1},
  number = {3},
  pages = {9:1--9:27},
  doi = {10.1145/3648506},
  urldate = {2026-09-05}
}

@misc{liuDeepPropNetRecursiveDeep2022,
  title = {{{DeepPropNet}} -- a Recursive Deep Propagator Neural Network for Learning Evolution {{PDE}} Operators},
  author = {Liu, Lizuo and Cai, Wei},
  year = 2022,
  month = feb,
  number = {arXiv:2202.13429},
  eprint = {2202.13429},
  primaryclass = {math.NA},
  publisher = {arXiv},
  doi = {10.48550/arXiv.2202.13429},
  urldate = {2026-09-23},
  archiveprefix = {arXiv}
}

@article{luComprehensiveFairComparison2022a,
  title = {A Comprehensive and Fair Comparison of Two Neural Operators (with Practical Extensions) Based on {{FAIR}} Data},
  author = {Lu, Lu and Meng, Xuhui and Cai, Shengze and Mao, Zhiping and Goswami, Somdatta and Zhang, Zhongqiang and Karniadakis, George Em},
  year = 2022,
  month = apr,
  journal = {Computer Methods in Applied Mechanics and Engineering},
  volume = {393},
  pages = {114778},
  issn = {0045-7825},
  doi = {10.1016/j.cma.2022.114778},
  urldate = {2026-09-24}
}

@article{luLearningNonlinearOperators2021a,
  title = {Learning Nonlinear Operators via {{DeepONet}} Based on the Universal Approximation Theorem of Operators},
  author = {Lu, Lu and Jin, Pengzhan and Pang, Guofei and Zhang, Zhongqiang and Karniadakis, George Em},
  year = 2021,
  month = mar,
  journal = {Nature Machine Intelligence},
  volume = {3},
  number = {3},
  pages = {218--229},
  publisher = {Nature Publishing Group},
  issn = {2522-5839},
  doi = {10.1038/s42256-021-00302-5},
  urldate = {2026-09-05},
  copyright = {2021 The Author(s), under exclusive licence to Springer Nature Limited},
  langid = {english}
}

@article{nguyen-thanhDeepEnergyMethod2020,
  title = {A Deep Energy Method for Finite Deformation Hyperelasticity},
  author = {{Nguyen-Thanh}, Vien Minh and Zhuang, Xiaoying and Rabczuk, Timon},
  year = 2020,
  month = mar,
  journal = {European Journal of Mechanics - A/Solids},
  volume = {80},
  pages = {103874},
  issn = {0997-7538},
  doi = {10.1016/j.euromechsol.2019.103874},
  urldate = {2026-09-05}
}

@article{qiuVariationallyCorrectOperator2026,
  title = {Variationally Correct Operator Learning: {{Reduced}} Basis Neural Operator with a Posteriori Error Estimation},
  shorttitle = {Variationally Correct Operator Learning},
  author = {Qiu, Yuan and Dahmen, Wolfgang and Chen, Peng},
  year = 2026,
  month = nov,
  journal = {Computer Methods in Applied Mechanics and Engineering},
  volume = {461},
  pages = {119228},
  issn = {0045-7825},
  doi = {10.1016/j.cma.2026.119228},
  urldate = {2026-09-05}
}

@article{raissiPhysicsinformedNeuralNetworks2019a,
  title = {Physics-Informed Neural Networks: {{A}} Deep Learning Framework for Solving Forward and Inverse Problems Involving Nonlinear Partial Differential Equations},
  shorttitle = {Physics-Informed Neural Networks},
  author = {Raissi, M. and Perdikaris, P. and Karniadakis, G. E.},
  year = 2019,
  month = feb,
  journal = {Journal of Computational Physics},
  volume = {378},
  pages = {686--707},
  issn = {0021-9991},
  doi = {10.1016/j.jcp.2018.10.045},
  urldate = {2026-09-05}
}

@book{straussPartialDifferentialEquations2007,
  title = {Partial Differential Equations: {{An}} Introduction},
  shorttitle = {Partial {{Differential Equations}}},
  author = {Strauss, Walter A.},
  year = 2007,
  month = dec,
  publisher = {John Wiley \& Sons},
  googlebooks = {m2hvDwAAQBAJ},
  isbn = {978-0-470-05456-7},
  langid = {english}
}

@article{wangLaplacianEigenfunctionbasedNeural2025,
  title = {Laplacian Eigenfunction-Based Neural Operator for Learning Nonlinear Reaction-Diffusion Dynamics},
  author = {Wang, Jindong and Hao, Wenrui},
  year = 2025,
  month = dec,
  journal = {Journal of Computational Physics},
  volume = {543},
  pages = {114400},
  issn = {0021-9991},
  doi = {10.1016/j.jcp.2025.114400},
  urldate = {2026-09-05}
}

@article{yuInverseScatteringInspired2026,
  title = {An Inverse Scattering Inspired Fourier Neural Operator for Time-Dependent {{PDE}} Learning},
  author = {Yu, Rixin},
  year = 2026,
  month = oct,
  journal = {Journal of Computational Physics},
  volume = {563},
  pages = {115081},
  issn = {0021-9991},
  doi = {10.1016/j.jcp.2026.115081},
  urldate = {2026-09-23}
}
\bibliographystyle{iclr2027_conference}

\appendix

\section*{Appendix Contents}

\noindent
\textbf{\hyperref[app:lifting]{A \quad Boundary Homogenization and Analytical Lifting}}\hfill\pageref{app:lifting}\\
\hspace*{1.5em}\hyperref[app:a1]{A.1 \quad Unified Representation of Mixed Boundary Conditions}\hfill\pageref{app:a1}\\
\hspace*{1.5em}\hyperref[app:a2]{A.2 \quad Derivation and Validation of the 1D Lifting Function}\hfill\pageref{app:a2}\\
\hspace*{1.5em}\hyperref[app:a3]{A.3 \quad Derivation and Validation of the 2D Lifting Function}\hfill\pageref{app:a3}\\[0.3em]

\noindent
\textbf{\hyperref[app:transfer]{B \quad Analytical Structure and Temporal Dynamics}}\hfill\pageref{app:transfer}\\
\hspace*{1.5em}\hyperref[app:b1]{B.1 \quad Shared Eigenstructure for the Three Equation Classes}\hfill\pageref{app:b1}\\
\hspace*{1.5em}\hyperref[app:b2]{B.2 \quad Analytical Solutions for Poisson, Diffusion, and Wave Equations}\hfill\pageref{app:b2}\\
\hspace*{1.5em}\hyperref[app:b3]{B.3 \quad Analytical Time Evolution for Diffusion}\hfill\pageref{app:b3}\\
\hspace*{1.5em}\hyperref[app:b4]{B.4 \quad Analytical Time Evolution for Wave Dynamics}\hfill\pageref{app:b4}\\
\hspace*{1.5em}\hyperref[app:b5]{B.5 \quad Extension to Two Spatial Dimensions}\hfill\pageref{app:b5}\\[0.3em]

\noindent
\textbf{\hyperref[app:implementation]{C \quad Implementation Details of ANNO}}\hfill\pageref{app:implementation}\\
\hspace*{1.5em}\hyperref[app:c1]{C.1 \quad Learnable Mode Network}\hfill\pageref{app:c1}\\
\hspace*{1.5em}\hyperref[app:c2]{C.2 \quad Learnable Coefficient Network}\hfill\pageref{app:c2}\\
\hspace*{1.5em}\hyperref[app:c3]{C.3 \quad Structure-Constrained Learning}\hfill\pageref{app:c3}\\[0.3em]

\noindent
\textbf{\hyperref[app:exp1]{D \quad Supplementary Details for Experiment 1}}\hfill\pageref{app:exp1}\\
\hspace*{1.5em}\hyperref[app:d1]{D.1 \quad Dataset Construction and Experimental Configuration}\hfill\pageref{app:d1}\\
\hspace*{1.5em}\hyperref[app:d2]{D.2 \quad Model Configuration and Training Settings}\hfill\pageref{app:d2}\\
\hspace*{1.5em}\hyperref[app:d3]{D.3 \quad Evaluation Metrics and Quantitative Results}\hfill\pageref{app:d3}\\[0.3em]

\noindent
\textbf{\hyperref[app:exp2]{E \quad Supplementary Details for Experiment 2}}\hfill\pageref{app:exp2}\\
\hspace*{1.5em}\hyperref[app:e1]{E.1 \quad Dataset Construction and Experimental Configuration}\hfill\pageref{app:e1}\\
\hspace*{1.5em}\hyperref[app:e2]{E.2 \quad Baseline Configuration and Training Settings}\hfill\pageref{app:e2}\\
\hspace*{1.5em}\hyperref[app:e3]{E.3 \quad Evaluation Metrics and Quantitative Results}\hfill\pageref{app:e3}\\
\hspace*{1.5em}\hyperref[app:e4]{E.4 \quad Additional Analysis of Transient Baselines}\hfill\pageref{app:e4}\\[0.3em]

\noindent
\textbf{\hyperref[app:exp3]{F \quad Supplementary Details for Experiment 3}}\hfill\pageref{app:exp3}\\
\hspace*{1.5em}\hyperref[app:f1]{F.1 \quad Problem Setup}\hfill\pageref{app:f1}\\
\hspace*{1.5em}\hyperref[app:f2]{F.2 \quad Steady Dataset Construction}\hfill\pageref{app:f2}\\
\hspace*{1.5em}\hyperref[app:f3]{F.3 \quad Dynamic Dataset}\hfill\pageref{app:f3}\\
\hspace*{1.5em}\hyperref[app:f4]{F.4 \quad Model Configuration}\hfill\pageref{app:f4}\\
\hspace*{1.5em}\hyperref[app:f5]{F.5 \quad Evaluation Metrics and Quantitative Results}\hfill\pageref{app:f5}\\[0.3em]

\noindent
\textbf{\hyperref[app:exp4]{G \quad Supplementary Details for Experiment 4}}\hfill\pageref{app:exp4}\\
\hspace*{1.5em}\hyperref[app:g1]{G.1 \quad Problem Setup}\hfill\pageref{app:g1}\\
\hspace*{1.5em}\hyperref[app:g2]{G.2 \quad Steady Dataset Construction}\hfill\pageref{app:g2}\\
\hspace*{1.5em}\hyperref[app:g3]{G.3 \quad Dynamic Dataset Construction}\hfill\pageref{app:g3}\\
\hspace*{1.5em}\hyperref[app:g4]{G.4 \quad Reuse of the Steady-State Model}\hfill\pageref{app:g4}\\
\hspace*{1.5em}\hyperref[app:g5]{G.5 \quad Baselines and Evaluation}\hfill\pageref{app:g5}\\[0.3em]

\noindent
\textbf{\hyperref[app:exp5]{H \quad Supplementary Details for Experiment 5}}\hfill\pageref{app:exp5}\\
\hspace*{1.5em}\hyperref[app:exp5_setup]{H.1 \quad Problem Setup}\hfill\pageref{app:exp5_setup}\\
\hspace*{1.5em}\hyperref[app:exp5_steady]{H.2 \quad Steady Dataset Construction}\hfill\pageref{app:exp5_steady}\\
\hspace*{1.5em}\hyperref[app:exp5_dynamic]{H.3 \quad Dynamic Dataset Construction}\hfill\pageref{app:exp5_dynamic}\\
\hspace*{1.5em}\hyperref[app:exp5_training]{H.4 \quad ANNO Configuration and Training}\hfill\pageref{app:exp5_training}\\
\hspace*{1.5em}\hyperref[app:exp5_reuse]{H.5 \quad Reuse of the Steady-State Model}\hfill\pageref{app:exp5_reuse}\\
\hspace*{1.5em}\hyperref[app:exp5_evaluation]{H.6 \quad Evaluation}\hfill\pageref{app:exp5_evaluation}\\[0.3em]

\noindent
\textbf{\hyperref[app:exp6]{I \quad Supplementary Details for Experiment 6}}\hfill\pageref{app:exp6}\\
\hspace*{1.5em}\hyperref[app:h1]{I.1 \quad Removing Analytical Lifting}\hfill\pageref{app:h1}\\
\hspace*{1.5em}\hyperref[app:h2]{I.2 \quad Replacing Trigonometric Modes with an MLP}\hfill\pageref{app:h2}\\
\hspace*{1.5em}\hyperref[app:h3]{I.3 \quad Removing the Frequency-Band Strategy}\hfill\pageref{app:h3}\\
\hspace*{1.5em}\hyperref[app:h4]{I.4 \quad Removing the Eigenstructure Constraint}\hfill\pageref{app:h4}\\
\hspace*{1.5em}\hyperref[app:h5]{I.5 \quad Learned and Numerical Modal Components}\hfill\pageref{app:h5}\\
\hspace*{1.5em}\hyperref[app:h6]{I.6 \quad Evaluation and Quantitative Results}\hfill\pageref{app:h6}\\[0.3em]

\noindent
\textbf{\hyperref[app:i]{J \quad Reference Numerical Solvers and Numerical Verification}}\hfill\pageref{app:i}\\
\hspace*{1.5em}\hyperref[app:i1]{J.1 \quad Reference Numerical Solver Configurations}\hfill\pageref{app:i1}\\
\hspace*{1.5em}\hyperref[app:i2]{J.2 \quad Solver Accuracy and Convergence Verification}\hfill\pageref{app:i2}\\
\hspace*{1.5em}\hyperref[app:i3]{J.3 \quad Numerical Reliability of Transient Ground-Truth Datasets}\hfill\pageref{app:i3}\\[0.3em]

\noindent
\textbf{\hyperref[app:exp7]{K \quad Supplementary Experiments and Implementation Details for Experiment 7}}\hfill\pageref{app:exp7}\\
\hspace*{1.5em}\hyperref[app:exp7_dataset]{K.1 \quad Dataset and Numerical Settings}\hfill\pageref{app:exp7_dataset}\\
\hspace*{1.5em}\hyperref[app:exp7_transfer]{K.2 \quad Basis Update Ratios and State-Transfer Strategies}\hfill\pageref{app:exp7_transfer}\\
\hspace*{1.5em}\hyperref[app:exp7_cache]{K.3 \quad Caching Strategies and Online Computational Efficiency}\hfill\pageref{app:exp7_cache}\\
\hspace*{1.5em}\hyperref[app:exp7_results]{K.4 \quad Complete Experimental Results}\hfill\pageref{app:exp7_results}\\
\hspace*{1.5em}\hyperref[app:exp7_timing]{K.5 \quad Repeated Trials and Timing Protocol}\hfill\pageref{app:exp7_timing}\\[0.5em]

\section{Boundary Homogenization and Analytical Lifting}\label{app:lifting}

\subsection{Unified Representation of Mixed Boundary Conditions}\label{app:a1}

Let the computational domain be \(\Omega \subset \mathbb{R}^{d}\) with
boundary \(\partial\Omega\). For boundaries aligned with the coordinate
axes, we express the boundary flux using the partial derivative along
the corresponding coordinate direction and absorb the sign induced by
the boundary orientation directly into the derivative coefficient
\(\beta\). We write the boundary condition in the unified form

\begin{equation}
\alpha{(x)}u{(x,t)} + \beta{(x)}\frac{\partial u}{\partial x_{j}}(x,t) = \gamma{(x,t)},x \in \partial\Omega.
\label{eq:A1}
\end{equation}

Here, \(x_{j}\) denotes the coordinate direction associated with the
current boundary. \(\alpha{(x)}\) and \(\beta{(x)}\)
determine the type and form of the boundary operator, while
\(\gamma{(x,t)}\) denotes the nonhomogeneous boundary data,
which may vary in space and time. With different values of
\((\alpha,\beta)\), this unified form represents Dirichlet, Neumann, and
Robin boundary conditions; the correspondence is listed in Table~\ref{tab:boundary_encoding}.

\begin{longtable}[]{@{}
  >{\raggedright\arraybackslash}p{(\columnwidth - 4\tabcolsep) * \real{0.2}}
  >{\raggedright\arraybackslash}p{(\columnwidth - 4\tabcolsep) * \real{0.3}}
  >{\raggedright\arraybackslash}p{(\columnwidth - 4\tabcolsep) * \real{0.4}}@{}}
\caption{Boundary-condition encoding in the unified three-parameter representation.}\label{tab:boundary_encoding}\\
\toprule\noalign{}
\begin{minipage}[b]{\linewidth}\raggedright
\textbf{Boundary type}
\end{minipage} & \begin{minipage}[b]{\linewidth}\raggedright
Common prescribed form
\end{minipage} & \begin{minipage}[b]{\linewidth}\raggedright
Three-parameter encoding \((\alpha,\beta,\gamma)\)
\end{minipage} \\
\midrule\noalign{}
\endhead
\bottomrule\noalign{}
\endlastfoot
Dirichlet & \(u = g\) & \((1,0,g)\) \\
Neumann & \(\frac{\partial u}{\partial n} = g\) & \((0,\pm 1,g)\) \\
Robin & \(au + b\frac{\partial u}{\partial n} = g\) &
\((a, \pm b,g)\) \\
\end{longtable}

Here, \(\frac{\partial u}{\partial n}\) denotes the outward normal.
Because we consistently write the boundary conditions using coordinate
derivatives, the relation between the outward normal and the positive
coordinate direction is encoded by the sign of \(\beta\). For a
rectangular domain, the outward normals on the left and bottom
boundaries are opposite to the positive x- and y-directions,
respectively, so \(\beta\) takes a negative sign. The outward normals on
the right and top boundaries agree with the corresponding positive
coordinate directions, so \(\beta\) takes a positive sign.

In the following experiments, we use letter abbreviations for the
boundary types: D, N, and R denote Dirichlet, Neumann, and Robin
boundary conditions, respectively. For a 1D domain, the two letters are
ordered from smaller to larger spatial coordinate. For example, DN
denotes a Dirichlet condition at the left endpoint and a Neumann
condition at the right endpoint, while RR denotes Robin conditions at
both endpoints. For a 2D rectangular domain, boundaries are ordered
first along x and then along y, and within each coordinate direction
from smaller to larger coordinate value, corresponding to the left,
right, bottom, and top boundaries.

\subsection{Derivation and Validation of the 1D Lifting Function}\label{app:a2}

Consider a 1D domain \(\Omega = \lbrack x_{L},x_{R}\rbrack\) with two
endpoint boundary conditions. When the boundary system is nonsingular, a
linear function is sufficient, so we assume the lifting function has the
linear form \(\ell{(x,t)} = c_{0}{(t)} + c_{1}{(t)}(x - x_{L})\).
Differentiation gives

\begin{equation}
\ell_{x}(x,t) = c_{1}(t),\qquad \ell_{xx}(x,t) = 0
\label{eq:A2}
\end{equation}

Substituting it into the left and right boundary conditions gives

\begin{equation}
\alpha_{L}c_{0}{(t)} + \beta_{L}c_{1}{(t)} = \gamma_{L}{(t)},
\label{eq:A3}
\end{equation}

\begin{equation}
\alpha_{R}c_{0}{(t)} + \left\lbrack \alpha_{R}\left( x_{R} - x_{L} \right) + \beta_{R} \right\rbrack c_{1}(t) = \gamma_{R}(t).
\label{eq:A4}
\end{equation}

In matrix form,

\begin{equation}
\begin{bmatrix}
\alpha_{L} & \beta_{L} \\
\alpha_{R} & \alpha_{R}\left( x_{R} - x_{L} \right) + \beta_{R}
\end{bmatrix}\begin{bmatrix}
c_{0}(t) \\
c_{1}(t)
\end{bmatrix} = \begin{bmatrix}
\gamma_{L}(t) \\
\gamma_{R}(t)
\end{bmatrix}.
\label{eq:A6}
\end{equation}

Define the determinant of the boundary matrix as

\begin{equation}
\Delta_{x} = \alpha_{L}\left\lbrack \alpha_{R}\left( x_{R} - x_{L} \right) + \beta_{R} \right\rbrack - \alpha_{R}\beta_{L},
\label{eq:A7}
\end{equation}

When \(\Delta_{x} \neq 0\), the lifting coefficients have the explicit
solutions

\begin{equation}
c_{0}(t) = \frac{\lbrack\alpha_{R}(x_{R} - x_{L}) + \beta_{R}\rbrack\gamma_{L}{(t)} - \beta_{L}\gamma_{R}{(t)}}{\Delta_{x}},
\label{eq:A8}
\end{equation}

\begin{equation}
c_{1}(t) = \frac{\alpha_{L}\gamma_{R}(t) - \alpha_{R}\gamma_{L}(t)}{\Delta_{x}}.
\label{eq:A9}
\end{equation}

Substituting \(c_{0}(t)\) and \(c_{1}(t)\) back gives the forward
lifting formula without unknown intermediate variables:

\begin{equation}
\ell(x,t) = \frac{\left\lbrack \alpha_{R}\left( x_{R} - x \right) + \beta_{R} \right\rbrack\gamma_{L}(t) + \left\lbrack \alpha_{L}\left( x - x_{L} \right) - \beta_{L} \right\rbrack\gamma_{R}(t)}{\alpha_{L}\alpha_{R}\left( x_{R} - x_{L} \right) + \alpha_{L}\beta_{R} - \alpha_{R}\beta_{L}}
\label{eq:A10}
\end{equation}

\begin{figure}[t]
    \centering
    \includegraphics[width=\linewidth]{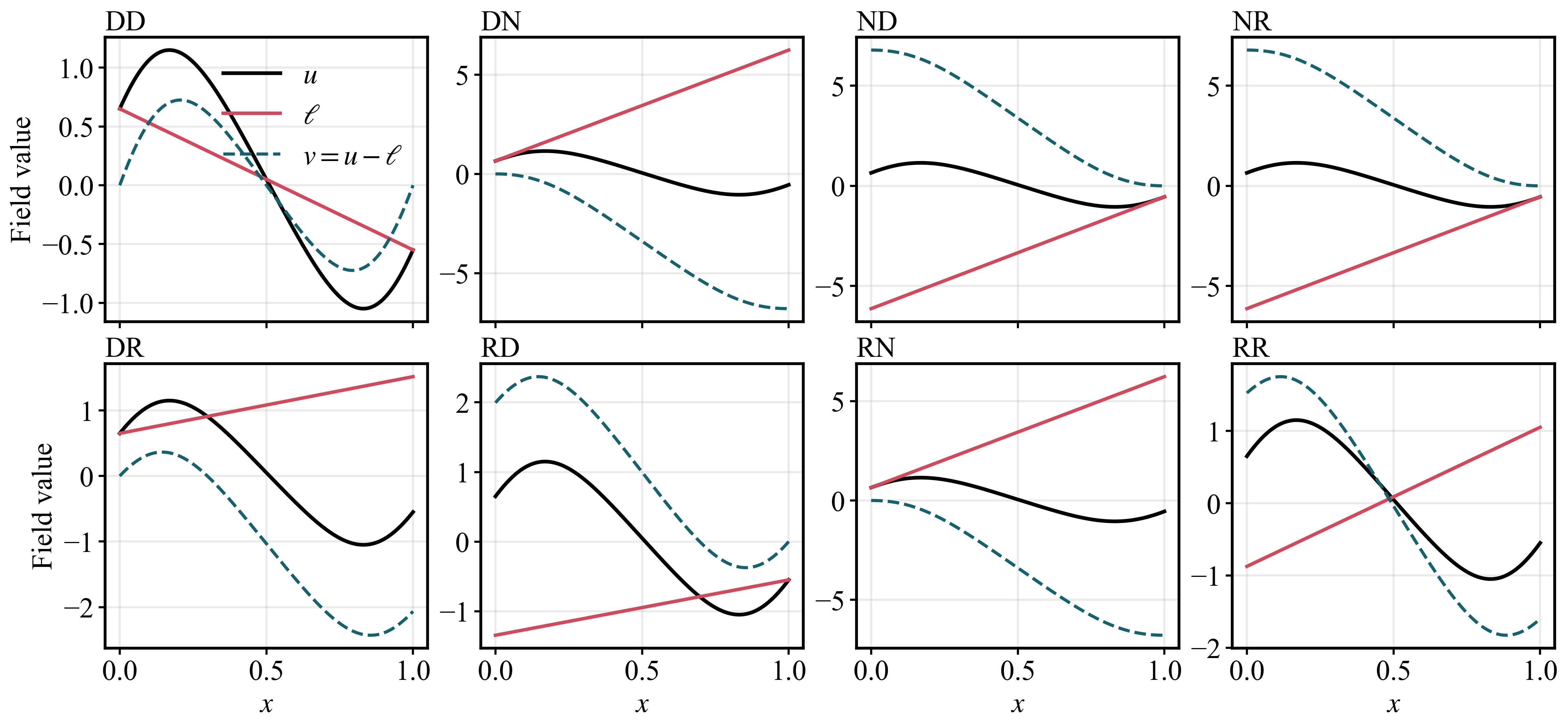}
    \caption{Numerical validation of the 1D lifting function under different boundary-condition combinations.}
    \label{fig:app_lifting_1d}
\end{figure}

To further verify the closed-form lifting formula, we perform numerical
tests on the eight nonsingular combinations of Dirichlet, Neumann, and
Robin conditions, excluding the pure Neumann-Neumann case, as shown in
Fig.~\ref{fig:app_lifting_1d}. The black curve is the original solution \(u\), the red line
is the lifting function \(\ell\) obtained from the closed-form
formula, and the blue dashed curve is the homogeneous residual \(v\).
Under all boundary types, the lifting function accurately extracts the
nonhomogeneous boundary contribution so that the remaining residual lies
in the corresponding homogeneous boundary space. The residuals at both
endpoints are zero up to floating-point roundoff, with a maximum
residual of only \(4.44 \times 10^{- 16}\), confirming that the derived
closed-form expression exactly satisfies the original boundary
conditions for all nonsingular boundary combinations.

\subsection{Derivation and Validation of the 2D Lifting Function}\label{app:a3}

Consider a 2D rectangular computational domain
\(\Omega = \lbrack x_{L},x_{R}\rbrack \times \lbrack y_{B},y_{T}\rbrack\),
and define

\begin{equation}
L_{x} = x_{R} - x_{L},L_{y} = y_{T} - y_{B}.
\label{eq:A11}
\end{equation}

The 2D construction can be viewed as a combination of the 1D lifting
functions from Appendix~\ref{app:a2} along the two coordinate directions. First
consider the x-direction, treating y and t as parameters. The left and
right boundaries then form a 1D boundary-value problem. Using the same
linear construction as in Appendix~\ref{app:a2}, the boundary linear system is

\begin{equation}
\begin{bmatrix}
\alpha_{L} & \beta_{L} \\
\alpha_{R} & \alpha_{R}L_{x} + \beta_{R}
\end{bmatrix}\begin{bmatrix}
c_{0}^{(x)}{(y,t)} \\
c_{1}^{(x)}{(y,t)}
\end{bmatrix} = \begin{bmatrix}
\gamma_{L}(y,t) \\
\gamma_{R}(y,t)
\end{bmatrix}
\label{eq:A12}
\end{equation}

The determinant of the boundary matrix in the x-direction is

\begin{equation}
\Delta_{x} = \alpha_{L}\alpha_{R}L_{x} + \alpha_{L}\beta_{R} - \alpha_{R}\beta_{L}.
\label{eq:A13}
\end{equation}

Similarly, for the y-direction, treating x and t as parameters, the
bottom and top boundaries give the linear system

\begin{equation}
\begin{bmatrix}
\alpha_{B} & \beta_{B} \\
\alpha_{T} & \alpha_{T}L_{y} + \beta_{T}
\end{bmatrix}\begin{bmatrix}
c_{0}^{(y)}{(x,t)} \\
c_{1}^{(y)}{(x,t)}
\end{bmatrix} = \begin{bmatrix}
\gamma_{B}(x,t) \\
\gamma_{T}(x,t)
\end{bmatrix}
\label{eq:A14}
\end{equation}

The determinant of the boundary matrix in the y-direction is

\begin{equation}
\Delta_{y} = \alpha_{B}\alpha_{T}L_{y} + \alpha_{B}\beta_{T} - \alpha_{T}\beta_{B}
\label{eq:A15}
\end{equation}

When \(\Delta_{x} \neq 0\), the lifting function for the left and right
boundaries along x is

\begin{equation}
\ell^{(x)}{(x,y,t)} = \frac{\lbrack\alpha_{R}(x_{R} - x) + \beta_{R}\rbrack\gamma_{L}{(y,t)} + \lbrack\alpha_{L}(x - x_{L}) - \beta_{L}\rbrack\gamma_{R}{(y,t)}}{\Delta_{x}}.
\label{eq:A16}
\end{equation}

When \(\Delta_{y} \neq 0\), the lifting function for the bottom and top
boundaries along y is

\begin{equation}
\ell^{(y)}{(x,y,t)} = \frac{\lbrack\alpha_{T}(y_{T} - y) + \beta_{T}\rbrack\gamma_{B}{(x,t)} + \lbrack\alpha_{B}(y - y_{B}) - \beta_{B}\rbrack\gamma_{T}{(x,t)}}{\Delta_{y}}.
\label{eq:A17}
\end{equation}

Here, \(\ell^{(x)}\) already satisfies the left and right
boundary conditions by itself, and \(\ell^{(y)}\) satisfies the
bottom and top boundary conditions. If the 2D lifting function is taken
as \(\ell^{(x)}{(x,y,t)} + \ell^{(y)}{(x,y,t)}\), direct
superposition double-counts the corner contributions, so the extra terms
must be removed.

For the x-direction, construct the left-boundary selection function

\begin{equation}
L{(x)} = \frac{\alpha_{R}(x_{R} - x) + \beta_{R}}{\Delta_{x}}.
\label{eq:A18}
\end{equation}

which satisfies

\begin{equation}
\alpha_{L}L\left( x_{L} \right) + \beta_{L}L^{'}\left( x_{L} \right) = 1,
\label{eq:A19}
\end{equation}

\begin{equation}
\alpha_{R}L{(x_{R})} + \beta_{R}L^{'}{(x_{R})} = 0.
\label{eq:A20}
\end{equation}

Similarly, construct the selection functions for the right, bottom, and
top boundaries

\begin{equation}
R{(x)} = \frac{\alpha_{L}(x - x_{L}) - \beta_{L}}{\Delta_{x}},
\label{eq:A21}
\end{equation}

\begin{equation}
B{(y)} = \frac{\alpha_{T}(y_{T} - y) + \beta_{T}}{\Delta_{y}},
\label{eq:A22}
\end{equation}

\begin{equation}
T{(y)} = \frac{\alpha_{B}(y - y_{B}) - \beta_{B}}{\Delta_{y}},
\label{eq:A23}
\end{equation}

Taking the lower-left corner \((x_{L},y_{B})\) as an example, it must
satisfy both \(L{(x)}\) and \(B{(y)}\), which gives the lower-left
corner selection function

\begin{equation}
H_{LB}{(x,y)} = L{(x)}B{(y)}.
\label{eq:A24}
\end{equation}

At the same corner, the left-boundary data \(\gamma_{L}(y,t)\) also
satisfies the bottom-boundary operator, so the corresponding corner
value is

\begin{equation}
c_{LB}{(t)} = \alpha_{B}\gamma_{L}{(y_{B},t)} + \beta_{B}\frac{\partial\gamma_{L}}{\partial y}\left( y_{B},t \right).
\label{eq:A25}
\end{equation}

The selection functions and corner values for the other three corners
are obtained analogously:

\begin{equation}
H_{LT}(x,y) = L(x)T(y),
\label{eq:A26}
\end{equation}

\begin{equation}
H_{RB}{(x,y)} = R{(x)}B{(y)},
\label{eq:A27}
\end{equation}

\begin{equation}
H_{RT}{(x,y)} = R{(x)}T{(y)}.
\label{eq:A28}
\end{equation}

\begin{equation}
c_{LT}{(t)} = \alpha_{T}\gamma_{L}{(y_{T},t)} + \beta_{T}\gamma_{L,y}{(y_{T},t)},
\label{eq:A29}
\end{equation}

\begin{equation}
c_{RB}{(t)} = \alpha_{B}\gamma_{R}{(y_{B},t)} + \beta_{B}\gamma_{R,y}{(y_{B},t)},
\label{eq:A30}
\end{equation}

\begin{equation}
c_{RT}{(t)} = \alpha_{T}\gamma_{R}{(y_{T},t)} + \beta_{T}\gamma_{R,y}{(y_{T},t)}.
\label{eq:A31}
\end{equation}

The total duplicated contribution from the four corners is then

\begin{equation}
C{(x,y,t)} = H_{LB}c_{LB} + H_{LT}c_{LT} + H_{RB}c_{RB} + H_{RT}c_{RT}.
\label{eq:A32}
\end{equation}

The final 2D lifting function is

\begin{equation}
\ell{(x,y,t)} = \ell^{(x)}{(x,y,t)} + \ell^{(y)}{(x,y,t)} - C{(x,y,t)}.
\label{eq:A33}
\end{equation}

\begin{figure}[t]
    \centering
    \includegraphics[width=\linewidth]{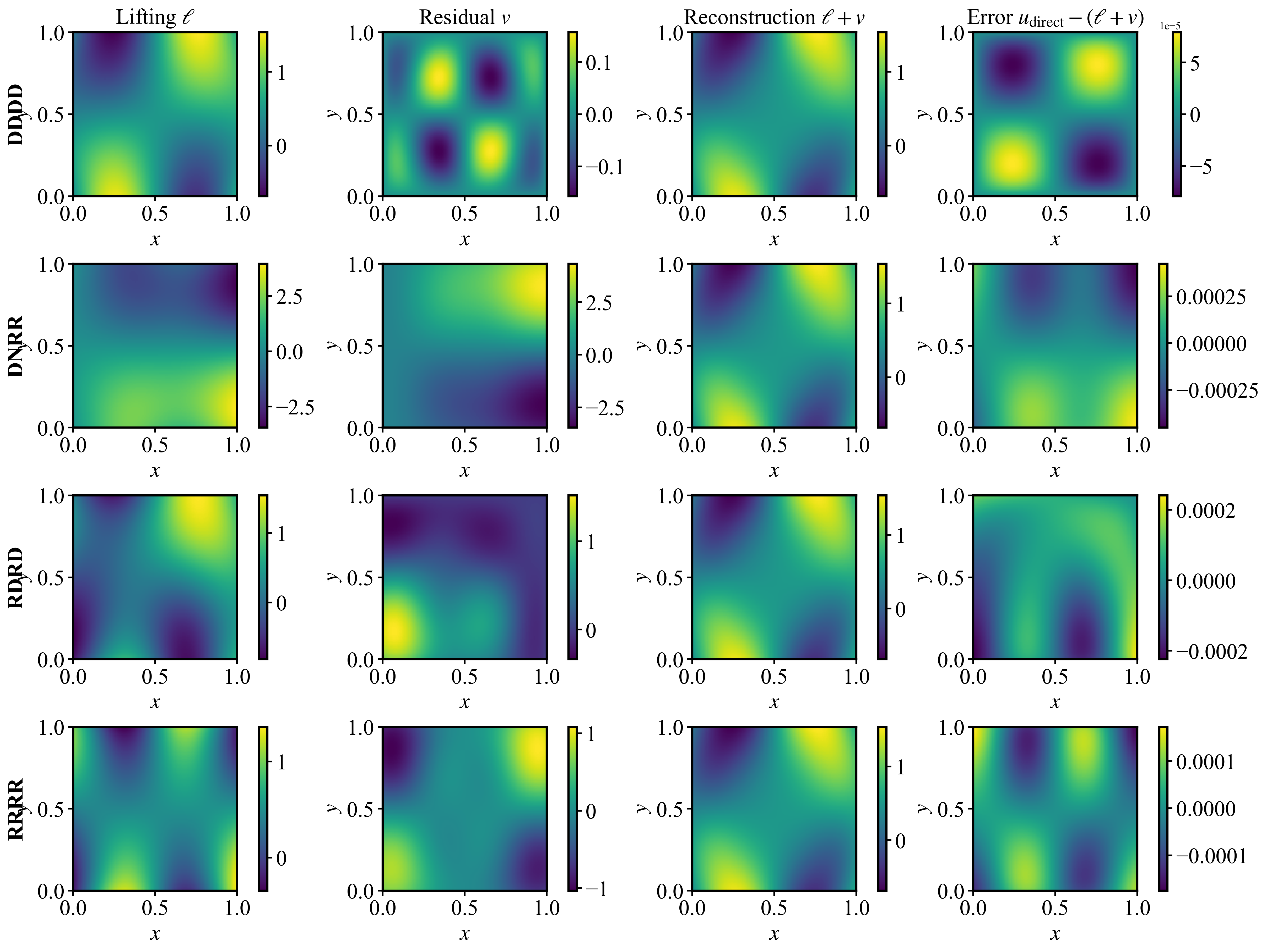}
    \caption{Numerical validation of the 2D lifting function under different boundary-condition combinations.}
    \label{fig:app_lifting_2d}
\end{figure}

To validate the 2D lifting construction, Fig.~\ref{fig:app_lifting_2d} shows the lifting
function \(l\), homogeneous residual \(v\), reconstructed
field \(\ell + v\), and the error
\(u_{\mathrm{direct}}-(l+v)\) between the direct nonhomogeneous
solution and the reconstruction for four representative boundary
combinations. The spatial distributions of the lifting and residual
change substantially across boundary conditions, but their sum
accurately recovers the original solution field in every case. The
lifting-reconstruction relative errors of the four cases are
\(5.90 \times 10^{- 5}\), \(2.54 \times 10^{- 4}\),
\(1.27 \times 10^{- 4}\), and \(1.00 \times 10^{- 4}\), showing that the
constructed 2D lifting robustly separates the nonhomogeneous boundary
contribution and, together with the independently solved homogeneous
residual, accurately reconstructs the full solution field.

\begin{figure}[t]
    \centering
    \includegraphics[width=0.55\linewidth]{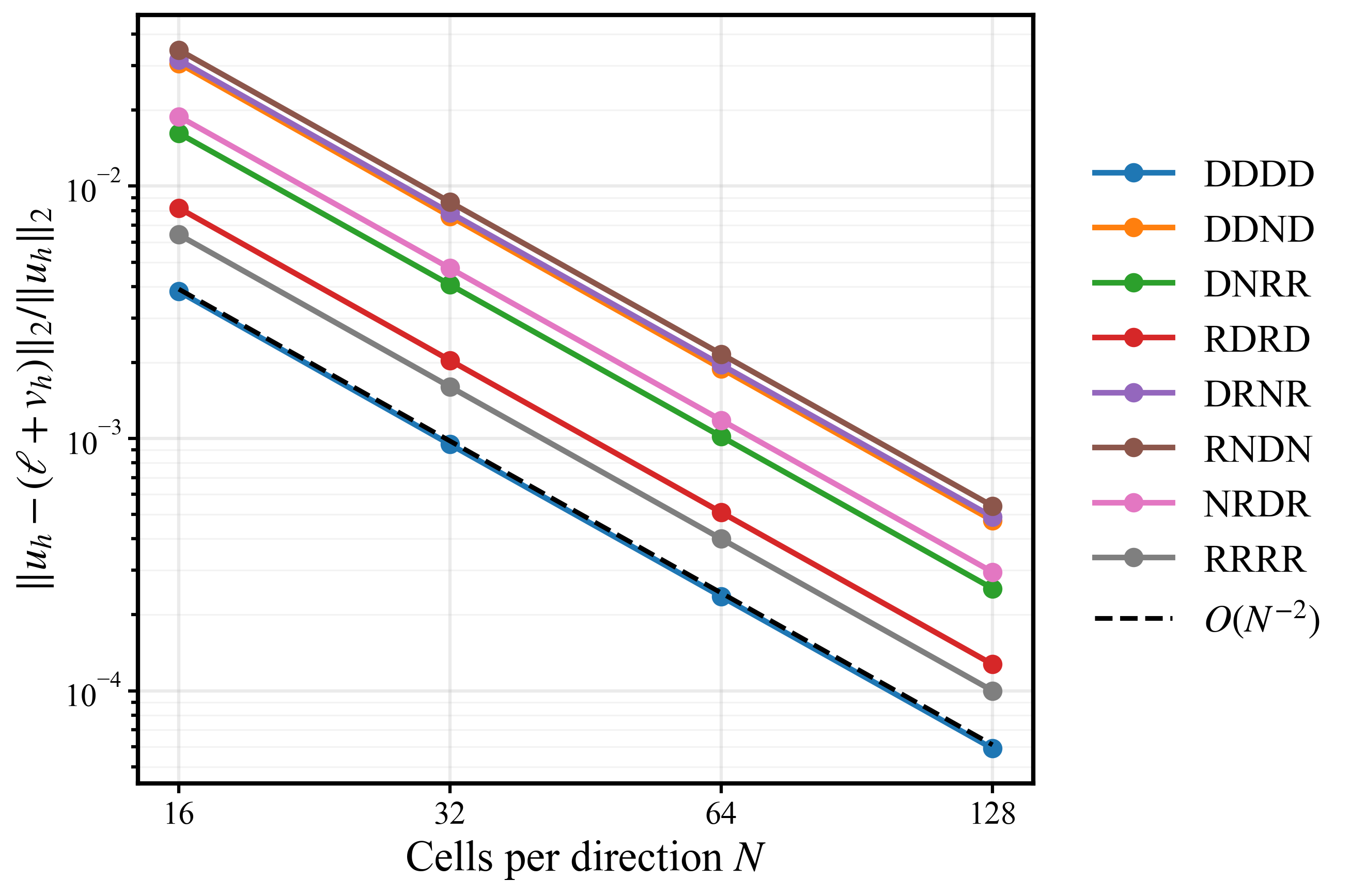}
    \caption{Grid convergence of the 2D lifting-reconstruction error under different boundary conditions.}
    \label{fig:app_lifting_conv}
\end{figure}

Unlike the 1D linear lifting, which satisfies \(\ell_{xx} = 0\),
the 2D lifting generally has \(\Delta \ell \neq 0\). The
homogeneous residual equation therefore requires a corrected effective
source term \(f_{\mathrm{eff}} = f + D\Delta \ell\). We construct this
source using the continuous analytical \(\Delta \ell\) and then
solve the residual with a discrete finite-volume scheme. Consequently,
truncation error arises between the continuous lifting and the discrete
PDE solve, so the reconstruction error on a finite grid does not reach
machine precision but instead converges under grid refinement, as shown
in Fig.~\ref{fig:app_lifting_conv}.

The preceding 1D and 2D lifting derivations already allow the
nonhomogeneous boundary data \(\gamma\) to vary with time. Thus, for
time-varying boundaries, only the corresponding \(\gamma(t)\) needs to
be updated at each time. For a discrete time point \(t_{n}\) and the
next time point \(t_{n + 1}\), we obtain
\(\ell_{n} = \ell{\lbrack\gamma{(t_{n})}\rbrack},\ell_{n + 1} = \ell{\lbrack\gamma{(t_{n + 1})}\rbrack}\).
However, the effective source term still requires the time derivative,
which we approximate with a finite-difference formula:

\begin{equation}
{\frac{\partial \ell}{\partial t}|}_{t_{n + \frac{1}{2}}} \approx \frac{\ell_{n + 1} - \ell_{n}}{\Delta t},\ \Delta t = t_{n + 1} - t_{n},
\label{eq:A34}
\end{equation}

\section{Analytical Structure and Temporal Dynamics}\label{app:transfer}

\subsection{Shared Eigenstructure for the Three Equation Classes}\label{app:b1}

The Poisson, diffusion, and wave problems considered in this work are
written as

\begin{equation}
- D\Delta u^{\mathrm{P}}\left( x \right) = f^{\mathrm{P}}\left( x \right)
\label{eq:B1}
\end{equation}

\begin{equation}
\frac{\partial u^{\mathrm{D}}\left( x,t \right)}{\partial t} - D\Delta u^{\mathrm{D}}\left( x,t \right) = f^{\mathrm{D}}\left( x,t \right)
\label{eq:B2}
\end{equation}

\begin{equation}
\frac{\partial^{2}u^{\mathrm{W}}\left( x,t \right)}{\partial t^{2}} + c_{d}\frac{\partial u^{\mathrm{W}}\left( x,t \right)}{\partial t} - D\Delta u^{\mathrm{W}}\left( x,t \right) = f^{\mathrm{W}}\left( x,t \right)
\label{eq:B3}
\end{equation}

Here, \(D > 0\) is a spatially constant coefficient and \(c_d\) is the
damping coefficient in the wave problem. The superscripts
\(\mathrm{P}\), \(\mathrm{D}\), and \(\mathrm{W}\) denote the Poisson,
diffusion, and wave problems, respectively.

For nonhomogeneous boundary conditions, Appendix~\ref{app:lifting} converts the full
solution into a residual problem with homogeneous boundary conditions.
We therefore work directly with the homogenized residual solution
\(v^{\mathrm{P}},\quad v^{\mathrm{D}},\quad v^{\mathrm{W}},\) and the corresponding effective
residual forcing \(q^{\mathrm{P}},\quad q^{\mathrm{D}},\quad q^{\mathrm{W}}\). The three residual
equations are

\begin{equation}
- D\Delta v^{\mathrm{P}} = q^{\mathrm{P}}
\label{eq:B4}
\end{equation}

\begin{equation}
\frac{\partial v^{\mathrm{D}}}{\partial t} - D\Delta v^{\mathrm{D}} = q^{\mathrm{D}}\left( x,t \right)
\label{eq:B5}
\end{equation}

\begin{equation}
\frac{\partial^{2}v^{\mathrm{W}}}{\partial t^{2}} + c_{d}\frac{\partial v^{\mathrm{W}}}{\partial t} - D\Delta v^{\mathrm{W}} = q^{\mathrm{W}}\left( x,t \right)
\label{eq:B6}
\end{equation}

After boundary homogenization, if the three problems share the same
spatial domain \(\Omega\), Laplacian spatial operator, and homogeneous
boundary space, they share the eigenproblem

\begin{equation}
- \Delta\phi_{k}\left( x \right) = \lambda_{k}\phi_{k}\left( x \right),\quad\quad\mathcal{B}_{0}\phi_{k} = 0
\label{eq:B7}
\end{equation}

where \(\phi_{k}\) is the \(k\)-th spatial eigenmode and \(\lambda_{k}\)
is its eigenvalue. This eigenproblem depends only on the spatial
operator, domain, and homogeneous boundary conditions, and is
independent of the temporal order of the Poisson, diffusion, or wave
equation.

For the self-adjoint cases considered here, the eigenmodes can be chosen
orthonormally:

\begin{equation}
\langle\phi_{i},\phi_{j}\rangle = \delta_{ij}.
\label{eq:B8}
\end{equation}

Thus, the residuals of all three equation classes can be expanded in the
same spatial eigenbasis:

\begin{equation}
v^{\mathrm{P}}\left( x \right) = \sum_{k = 1}^{\infty}a_{k}^{\mathrm{P}}\phi_{k}\left( x \right)
\label{eq:B9}
\end{equation}

\begin{equation}
v^{\mathrm{D}}\left( x,t \right) = \sum_{k = 1}^{\infty}a_{k}^{\mathrm{D}}(t)\phi_{k}\left( x \right)
\label{eq:B10}
\end{equation}

\begin{equation}
v^{\mathrm{W}}\left( x,t \right) = \sum_{k = 1}^{\infty}a_{k}^{\mathrm{W}}(t)\phi_{k}\left( x \right)
\label{eq:B11}
\end{equation}

The effective residual forcing can likewise be expanded in the same
eigenspace. For example, for the Poisson problem,

\begin{equation}
q^{\mathrm{P}}\left( x \right) = \sum_{k = 1}^{\infty}q_{k}^{\mathrm{P}}\phi_{k}\left( x \right)
\label{eq:B12}
\end{equation}

where

\begin{equation}
q_{k}^{\mathrm{P}} = \left\langle q^{\mathrm{P}},\phi_{k} \right\rangle
\label{eq:B13}
\end{equation}

We use the Poisson problem to derive the modal-coefficient equation in
detail. Substituting Eq.~\ref{eq:B9} into the Poisson residual equation~\ref{eq:B4}
gives

\begin{equation}
- D\Delta\left( \sum_{k = 1}^{\infty}a_{k}^{\mathrm{P}}\phi_{k} \right) = q^{\mathrm{P}}
\label{eq:B14}
\end{equation}

Because \(a_{k}^{\mathrm{P}}\) is independent of the spatial variable
\(x\), it can be taken outside the Laplacian, giving

\begin{equation}
\sum_{k = 1}^{\infty}a_{k}^{\mathrm{P}}\left( - D\Delta\phi_{k} \right) = q^{\mathrm{P}}
\label{eq:B15}
\end{equation}

Using the eigenrelation in Eq.~\ref{eq:B7},

\begin{equation}
- D\Delta\phi_{k} = D\lambda_{k}\phi_{k}
\label{eq:B16}
\end{equation}

Eq.~\ref{eq:B15} can therefore be written as

\begin{equation}
\sum_{k = 1}^{\infty}D\lambda_{k}a_{k}^{\mathrm{P}}\phi_{k} = q^{\mathrm{P}}
\label{eq:B17}
\end{equation}

Using the modal expansion of \(q^{\mathrm{P}}\) in Eq.~\ref{eq:B12},

\begin{equation}
\sum_{k = 1}^{\infty}D\lambda_{k}a_{k}^{\mathrm{P}}\phi_{k} = \sum_{k = 1}^{\infty}q_{k}^{\mathrm{P}}\phi_{k}
\label{eq:B18}
\end{equation}

To isolate a single modal relation, take the inner product of both sides
of Eq.~\ref{eq:B18} with an arbitrary eigenmode \(\phi_{j}\):

\begin{equation}
\left\langle \sum_{k = 1}^{\infty}D\lambda_{k}a_{k}^{\mathrm{P}}\phi_{k},\phi_{j} \right\rangle = \left\langle \sum_{k = 1}^{\infty}q_{k}^{\mathrm{P}}\phi_{k},\phi_{j} \right\rangle
\label{eq:B19}
\end{equation}

By linearity,

\begin{equation}
\sum_{k = 1}^{\infty}D\lambda_{k}a_{k}^{\mathrm{P}}\left\langle \phi_{k},\phi_{j} \right\rangle = \sum_{k = 1}^{\infty}q_{k}^{\mathrm{P}}\left\langle \phi_{k},\phi_{j} \right\rangle
\label{eq:B20}
\end{equation}

Using the orthonormality relation
\(\langle\phi_{k},\phi_{j}\rangle = \delta_{kj}\), all terms vanish
except the \(j\)-th mode, yielding

\begin{equation}
D\lambda_{j}a_{j}^{\mathrm{P}} = q_{j}^{\mathrm{P}}
\label{eq:B21}
\end{equation}

Because \(j\) can denote any mode, relabeling it as \(k\) gives the
modal relation for the Poisson equation:

\begin{equation}
D\lambda_{k}a_{k}^{\mathrm{P}} = q_{k}^{\mathrm{P}}
\label{eq:B22}
\end{equation}

For the diffusion equation, substituting Eq.~\ref{eq:B10} and the
corresponding effective-source expansion into Eq.~\ref{eq:B5}, and using the
eigenproblem and eigenmode orthogonality, gives the diffusion modal
relation

\begin{equation}
\frac{da_{k}^{\mathrm{D}}}{dt} + D\lambda_{k}a_{k}^{\mathrm{D}} = q_{k}^{\mathrm{D}}(t)
\label{eq:B23}
\end{equation}

Similarly, substituting Eq.~\ref{eq:B11} into Eq.~\ref{eq:B6} gives the modal
relation for the wave equation

\begin{equation}
\frac{d^{2}a_{k}^{\mathrm{W}}}{dt^{2}} + c_{d}\frac{da_{k}^{\mathrm{W}}}{dt} + D\lambda_{k}a_{k}^{\mathrm{W}} = q_{k}^{\mathrm{W}}(t)
\label{eq:B24}
\end{equation}

\subsection{Analytical Solutions for Poisson, Diffusion, and Wave Equations}\label{app:b2}

\subsubsection{One-Dimensional Eigenmodes}

Consider the finite 1D interval

\begin{equation}
\Omega = \left\lbrack x_{L},x_{R} \right\rbrack,\quad\quad L = x_{R} - x_{L}.
\label{eq:B25}
\end{equation}

The eigenproblem from the previous section becomes, in 1D,

\begin{equation}
- \frac{d^{2}\phi_{k}(x)}{dx^{2}} = \lambda_{k}\phi_{k}(x)
\label{eq:B26}
\end{equation}

subject to the corresponding homogeneous boundary conditions

\begin{equation}
\mathcal{B}_{0}\phi_{k} = 0
\label{eq:B27}
\end{equation}

For \(\lambda_{k} > 0\), define

\begin{equation}
\omega_{k} = \sqrt{\lambda_{k}}
\label{eq:B28}
\end{equation}

Then Eq.~\ref{eq:B26} becomes

\begin{equation}
\frac{d^{2}\phi_{k}}{dx^{2}} + \omega_{k}^{2}\phi_{k} = 0
\label{eq:B29}
\end{equation}

Its characteristic equation is

\begin{equation}
r^{2} + \omega_{k}^{2} = 0
\label{eq:B30}
\end{equation}

with characteristic roots

\begin{equation}
r_{1,2} = \pm i\omega_{k}
\label{eq:B31}
\end{equation}

Therefore, the general real-valued form of the \(k\)-th spatial
eigenmode inside the interval is

\begin{equation}
\phi_{k}(x) = A_{k}\cos\left\lbrack \omega_{k}\left( x - x_{L} \right) \right\rbrack + B_{k}\sin\left\lbrack \omega_{k}\left( x - x_{L} \right) \right\rbrack.
\label{eq:B32}
\end{equation}

where \(A_{k}\), \(B_{k}\), and \(\omega_{k}\) are further determined by
the boundary conditions.

Eq.~\ref{eq:B32} gives the general interior solution of the 1D
constant-coefficient eigenproblem. Substituting it into the homogeneous
boundary conditions yields a linear system for \(A_k\) and \(B_k\),
which determines the discrete frequencies \(\omega_k\) admissible under
the boundary conditions.

For example, consider homogeneous Dirichlet conditions at both
endpoints:

\begin{equation}
\phi_{k}\left( x_{L} \right) = 0,\quad\quad\phi_{k}\left( x_{R} \right) = 0
\label{eq:B33}
\end{equation}

Substituting the left-end condition into Eq.~\ref{eq:B32} gives \(A_{k} = 0\),
and therefore

\begin{equation}
\phi_{k}(x) = B_{k}\sin\left\lbrack \omega_{k}\left( x - x_{L} \right) \right\rbrack.
\label{eq:B34}
\end{equation}

Using the right-end condition further gives
\(\sin\left( \omega_{k}L \right) = 0\), so the admissible frequencies
are

\begin{equation}
\omega_{k} = \frac{k\pi}{L},\quad\quad k = 1,2,\ldots
\label{eq:B35}
\end{equation}

After normalization, the eigenmodes under DD boundaries are

\begin{equation}
\phi_{k}(x) = \sqrt{\frac{2}{L}}\sin\left\lbrack \frac{k\pi\left( x - x_{L} \right)}{L} \right\rbrack
\label{eq:B36}
\end{equation}

Table~\ref{tab:eigenmodes} summarizes the eigenmode forms and frequency conditions for
common homogeneous Dirichlet, Neumann, and Robin boundary combinations.
Let \(\xi = x - x_{L}\), and let \(\mathcal{N}_{k}\) denote the modal
normalization constant.

\begin{table*}[t]
\centering
\caption{Eigenmodes for different homogeneous boundary conditions on a 1D interval.}
\label{tab:eigenmodes}

\renewcommand{\arraystretch}{1.15}
\setlength{\tabcolsep}{8pt}

\begin{tabular}{@{}lll@{}}
\toprule
\textbf{Boundary}
&
\textbf{Eigenmode $\phi_k(x)$}
&
\textbf{Admissible frequency condition}
\\
\midrule

DD &
$\mathcal{N}_{k}\sin(\omega_{k}\xi)$ &
$\omega_{k}=k\pi/L,\quad k=1,2,\ldots$
\\

DN &
$\mathcal{N}_{k}\sin(\omega_{k}\xi)$ &
$\omega_{k}=\left(k-\frac{1}{2}\right)\pi/L$
\\

ND &
$\mathcal{N}_{k}\cos(\omega_{k}\xi)$ &
$\omega_{k}=\left(k-\frac{1}{2}\right)\pi/L$
\\

NN &
$\mathcal{N}_{k}\cos(\omega_{k}\xi)$ &
$\omega_{k}=k\pi/L,\quad k=0,1,\ldots$
\\

DR &
$\mathcal{N}_{k}\sin(\omega_{k}\xi)$ &
$\alpha_{R}\sin(\omega_{k}L)
+\beta_{R}\omega_{k}\cos(\omega_{k}L)=0$
\\

RD &
$\mathcal{N}_{k}
\left[
\beta_{L}\omega_{k}\cos(\omega_{k}\xi)
-\alpha_{L}\sin(\omega_{k}\xi)
\right]$
&
$\alpha_{L}\sin(\omega_{k}L)
-\beta_{L}\omega_{k}\cos(\omega_{k}L)=0$
\\

NR &
$\mathcal{N}_{k}\cos(\omega_{k}\xi)$ &
$\alpha_{R}\cos(\omega_{k}L)
-\beta_{R}\omega_{k}\sin(\omega_{k}L)=0$
\\

RN &
$\mathcal{N}_{k}
\left[
\beta_{L}\omega_{k}\cos(\omega_{k}\xi)
-\alpha_{L}\sin(\omega_{k}\xi)
\right]$
&
$\alpha_{L}\cos(\omega_{k}L)
+\beta_{L}\omega_{k}\sin(\omega_{k}L)=0$
\\

RR &
$\mathcal{N}_{k}
\left[
\beta_{L}\omega_{k}\cos(\omega_{k}\xi)
-\alpha_{L}\sin(\omega_{k}\xi)
\right]$
&
\makecell[l]{
$\left(\alpha_{R}\beta_{L}-\beta_{R}\alpha_{L}\right)
\omega_{k}\cos(\omega_{k}L)$ \\
$-\left(
\alpha_{R}\alpha_{L}
+\beta_{R}\beta_{L}\omega_{k}^{2}
\right)\sin(\omega_{k}L)=0$
}
\\

\bottomrule
\end{tabular}

\end{table*}

\subsubsection{Analytical Solution of the Poisson Equation}

From Eq.~\ref{eq:B22}, the \(k\)-th Poisson mode satisfies
\(D\lambda_{k}a_{k}^{\mathrm{P}} = q_{k}^{\mathrm{P}}\), so it can be solved directly as

\begin{equation}
a_{k}^{\mathrm{P}} = \frac{q_{k}^{\mathrm{P}}}{D\lambda_{k}}
\label{eq:B37}
\end{equation}

where \(q_{k}^{\mathrm{P}}\) is the projection of the effective Poisson residual
forcing onto the \(k\)-th eigenmode.

The analytical solution of the Poisson residual is therefore

\begin{equation}
v^{\mathrm{P}}(x) = \sum_{k = 1}^{\infty}\frac{q_{k}^{\mathrm{P}}}{D\lambda_{k}}\phi_{k}(x)
\label{eq:B38}
\end{equation}

Combining this with \(u^{\mathrm{P}} = \ell^{\mathrm{P}} + v^{\mathrm{P}}\) gives the full
analytical solution of the Poisson equation:

\begin{equation}
u^{\mathrm{P}}(x) = \ell^{\mathrm{P}}(x) + \sum_{k = 1}^{\infty}\frac{q_{k}^{\mathrm{P}}}{D\lambda_{k}}\phi_{k}(x)
\label{eq:B39}
\end{equation}

\subsubsection{Analytical Solution of the Diffusion Equation}
\label{app:b2_diffusion}

From Eq.~\ref{eq:B23}, the \(k\)-th diffusion mode satisfies
\(\frac{da_{k}^{\mathrm{D}}}{dt} + D\lambda_{k}a_{k}^{\mathrm{D}} = q_{k}^{\mathrm{D}}(t)\).
Multiplying both sides by the integrating factor
\(\mu_{k}(t) = e^{D\lambda_{k}t}\) gives

\begin{equation}
e^{D\lambda_{k}t}\frac{da_{k}^{\mathrm{D}}}{dt} + D\lambda_{k}e^{D\lambda_{k}t}a_{k}^{\mathrm{D}} = e^{D\lambda_{k}t}q_{k}^{\mathrm{D}}(t)
\label{eq:B40}
\end{equation}

Integrating over the time interval \(\lbrack 0,t\rbrack\),

\begin{equation}
e^{D\lambda_{k}t}a_{k}^{\mathrm{D}}(t) - a_{k}^{\mathrm{D}}(0) = \int_{0}^{t}e^{D\lambda_{k}\tau}q_{k}^{\mathrm{D}}(\tau)\, d\tau
\label{eq:B41}
\end{equation}

the \(k\)-th diffusion modal coefficient is

\begin{equation}
a_{k}^{\mathrm{D}}(t) = e^{- D\lambda_{k}t}a_{k}^{\mathrm{D}}(0) + \int_{0}^{t}e^{- D\lambda_{k}(t - \tau)}q_{k}^{\mathrm{D}}(\tau)\, d\tau
\label{eq:B42}
\end{equation}

When \(q_{k}^{\mathrm{D}}\) is time-independent,

\begin{equation}
a_{k}^{\mathrm{D}}(t) = e^{- D\lambda_{k}t}a_{k}^{\mathrm{D}}(0) + q_{k}^{\mathrm{D}}\int_{0}^{t}e^{- D\lambda_{k}(t - \tau)}\, d\tau
\label{eq:B43}
\end{equation}

\begin{equation}
\int_{0}^{t}e^{- D\lambda_{k}(t - \tau)}\, d\tau = \frac{1 - e^{- D\lambda_{k}t}}{D\lambda_{k}}
\label{eq:B44}
\end{equation}

and therefore

\begin{equation}
a_{k}^{\mathrm{D}}(t) = e^{- D\lambda_{k}t}a_{k}^{\mathrm{D}}(0) + \frac{q_{k}^{\mathrm{D}}}{D\lambda_{k}}\left( 1 - e^{- D\lambda_{k}t} \right)
\label{eq:B45}
\end{equation}

The full analytical solution of the diffusion equation is thus

\begin{equation}
u^{\mathrm{D}}(x,t) = \ell^{\mathrm{D}}(x,t) + \sum_{k = 1}^{\infty}a_{k}^{\mathrm{D}}(t)\phi_{k}(x)
\label{eq:B46}
\end{equation}

\subsubsection{Analytical Solution of the Wave Equation}

From Eq.~\ref{eq:B24}, the \(k\)-th wave mode satisfies
\(\frac{d^{2}a_{k}^{\mathrm{W}}}{dt^{2}} + c_{d}\frac{da_{k}^{\mathrm{W}}}{dt} + D\lambda_{k}a_{k}^{\mathrm{W}} = q_{k}^{\mathrm{W}}(t)\).
First consider the corresponding homogeneous equation

\begin{equation}
\frac{d^{2}a_{k}^{\mathrm{W}}}{dt^{2}} + c_{d}\frac{da_{k}^{\mathrm{W}}}{dt} + D\lambda_{k}a_{k}^{\mathrm{W}} = 0
\label{eq:B47}
\end{equation}

Its characteristic equation is

\begin{equation}
r^{2} + c_{d}r + D\lambda_{k} = 0
\label{eq:B48}
\end{equation}

For the underdamped case \(D\lambda_{k} > \frac{c_{d}^{2}}{4}\)
considered primarily in this work, define

\begin{equation}
\zeta = \frac{c_{d}}{2},\quad\quad\omega_{k}^{\mathrm{W}} = \sqrt{D\lambda_{k} - \zeta^{2}}
\label{eq:B49}
\end{equation}

The two characteristic roots are then

\begin{equation}
r_{1,2} = - \zeta \pm i\omega_{k}^{\mathrm{W}}
\label{eq:B50}
\end{equation}

and the corresponding homogeneous response is

\begin{equation}
a_{k,h}^{\mathrm{W}}(t) = e^{- \zeta t}\left\lbrack C_{k,1}\cos\left( \omega_{k}^{\mathrm{W}}t \right) + C_{k,2}\sin\left( \omega_{k}^{\mathrm{W}}t \right) \right\rbrack
\label{eq:B51}
\end{equation}

Let the initial modal displacement and velocity be
\(a_{k}^{\mathrm{W}}(0),{\dot{a}}_{k}^{\mathrm{W}}(0)\). The initial conditions give
the homogeneous response

\begin{equation}
a_{k,h}^{\mathrm{W}}(t) = e^{- \zeta t}\left\lbrack a_{k}^{\mathrm{W}}(0)\cos\left( \omega_{k}^{\mathrm{W}}t \right) + \frac{{\dot{a}}_{k}^{\mathrm{W}}(0) + \zeta a_{k}^{\mathrm{W}}(0)}{\omega_{k}^{\mathrm{W}}}\sin\left( \omega_{k}^{\mathrm{W}}t \right) \right\rbrack
\label{eq:B52}
\end{equation}

For a general time-varying forcing \(q_{k}^{\mathrm{W}}(t)\),
Duhamel\textquotesingle s principle gives the forced response

\begin{equation}
a_{k,p}^{\mathrm{W}}(t) = \frac{1}{\omega_{k}^{\mathrm{W}}}\int_{0}^{t}e^{- \zeta(t - \tau)}\sin\left\lbrack \omega_{k}^{\mathrm{W}}(t - \tau) \right\rbrack q_{k}^{\mathrm{W}}(\tau)\, d\tau
\label{eq:B53}
\end{equation}

Therefore, the \(k\)-th modal coefficient is

\begin{equation}
a_{k}^{\mathrm{W}}(t) = e^{- \zeta t}\left\lbrack a_{k}^{\mathrm{W}}(0)\cos\left( \omega_{k}^{\mathrm{W}}t \right) + \frac{{\dot{a}}_{k}^{\mathrm{W}}(0) + \zeta a_{k}^{\mathrm{W}}(0)}{\omega_{k}^{\mathrm{W}}}\sin\left( \omega_{k}^{\mathrm{W}}t \right) \right\rbrack + \frac{1}{\omega_{k}^{\mathrm{W}}}\int_{0}^{t}e^{- \zeta(t - \tau)}\sin\left\lbrack \omega_{k}^{\mathrm{W}}(t - \tau) \right\rbrack q_{k}^{\mathrm{W}}(\tau)\, d\tau
\label{eq:B54}
\end{equation}

The full analytical solution of the wave equation is then

\begin{equation}
u^{\mathrm{W}}(x,t) = \ell^{\mathrm{W}}(x,t) + \sum_{k = 1}^{\infty}a_{k}^{\mathrm{W}}(t)\phi_{k}(x)
\label{eq:B55}
\end{equation}

\subsection{Analytical Time Evolution for Diffusion}\label{app:b3}

The previous section gives the modal-coefficient relations for the
Poisson and diffusion equations. For the \(k\)-th spatial mode, the
Poisson equation satisfies
\(a_{k}^{\mathrm{P}} = \frac{q_{k}^{\mathrm{P}}}{D\lambda_{k}}\), while the diffusion
equation satisfies
\(\frac{da_{k}^{\mathrm{D}}}{dt} + D\lambda_{k}a_{k}^{\mathrm{D}} = q_{k}^{\mathrm{D}}(t)\). The
two equations share the same spatial eigenmode \(\phi_{k}\) and
eigenvalue \(\lambda_{k}\). Their only difference is that the Poisson
modal coefficient is determined directly by the current source term,
whereas the diffusion modal coefficient must evolve according to the
temporal dynamics.

To accommodate time-varying sources, we do not use a single analytical
expression from the initial time \(0\) to an arbitrary time \(t\).
Instead, we derive a one-step recurrence between adjacent time nodes
\(t_{n}\) and \(t_{n + 1} = t_{n} + \Delta t\). Following the derivation
in Appendix~\ref{app:b2_diffusion} gives

\begin{equation}
a_{k,n + 1}^{\mathrm{D}} = e^{- D\lambda_{k}\Delta t}a_{k,n}^{\mathrm{D}} + \int_{t_{n}}^{t_{n + 1}}e^{- D\lambda_{k}\left( t_{n + 1} - \tau \right)}q_{k}^{\mathrm{D}}(\tau)\, d\tau
\label{eq:B56}
\end{equation}

where \(a_{k,n}^{\mathrm{D}} = a_{k}^{\mathrm{D}}\left( t_{n} \right)\).

For a general time-varying source, over a single interval
\(\left\lbrack t_{n},t_{n + 1} \right\rbrack\) we approximate it by its
midpoint value \(q_{k,n + \frac{1}{2}}^{\mathrm{D}}\). If the source is given
only at discrete nodes, the midpoint value is taken as

\begin{equation}
q_{k,n + \frac{1}{2}}^{\mathrm{D}} \approx \frac{q_{k,n}^{\mathrm{D}} + q_{k,n + 1}^{\mathrm{D}}}{2}
\label{eq:B57}
\end{equation}

Substituting this approximation into Eq.~\ref{eq:B56} and proceeding as in
Appendix~\ref{app:b2_diffusion} gives

\begin{equation}
a_{k,n + 1}^{\mathrm{D}} = e^{- D\lambda_{k}\Delta t}a_{k,n}^{\mathrm{D}} + \frac{1 - e^{- D\lambda_{k}\Delta t}}{D\lambda_{k}}q_{k,n + \frac{1}{2}}^{\mathrm{D}}
\label{eq:B58}
\end{equation}

Consider the instantaneous Poisson problem associated with the current
time interval, and set its effective residual source equal to that of
the diffusion equation over the same step, i.e.,
\(q_{k,n + \frac{1}{2}}^{\mathrm{P}} = q_{k,n + \frac{1}{2}}^{\mathrm{D}}\). Using the
Poisson modal relation \(a_{k}^{\mathrm{P}} = \frac{q_{k}^{\mathrm{P}}}{D\lambda_{k}}\),
we obtain

\begin{equation}
a_{k,n + \frac{1}{2}}^{\mathrm{P}} = \frac{q_{k,n + \frac{1}{2}}^{\mathrm{P}}}{D\lambda_{k}} = \frac{q_{k,n + \frac{1}{2}}^{\mathrm{D}}}{D\lambda_{k}}
\label{eq:B59}
\end{equation}

Substituting Eq.~\ref{eq:B59} into Eq.~\ref{eq:B58} gives the one-step
Poisson-based analytical update for diffusion:

\begin{equation}
a_{k,n + 1}^{\mathrm{D}} = e^{- D\lambda_{k}\Delta t}a_{k,n}^{\mathrm{D}} + \left( 1 - e^{- D\lambda_{k}\Delta t} \right)a_{k,n + \frac{1}{2}}^{\mathrm{P}}
\label{eq:B60}
\end{equation}

For a time-varying source with a fixed homogeneous boundary operator, the analytical update requires only updating \(q^{\mathrm D}_{k,n+\frac12}\) at each time step to obtain the corresponding \(a^{\mathrm P}_{k,n+\frac12}\), while the spatial eigenmodes \(\phi_k\) and eigenvalues \(\lambda_k\) remain unchanged.

When the homogeneous boundary operator varies with time, the spatial eigenbasis generally changes between consecutive time steps. Let \(\Phi_n\) and \(\Phi_{n+1}\) denote the spatial basis matrices at \(t_n\) and \(t_{n+1}\), respectively. The transient state represented in the previous basis is
\begin{equation}
u_n = \Phi_n a_n.
\label{eq:modal-transfer-state}
\end{equation}
To represent the same physical state in the updated basis, we seek coefficients \(a_{n+1}^{\mathrm{proj}}\) satisfying
\begin{equation}
\Phi_{n+1}a_{n+1}^{\mathrm{proj}}
\approx \Phi_n a_n.
\label{eq:modal-transfer-approx}
\end{equation}
Using the corresponding weighted least-squares projection, the updated coefficients are obtained from
\begin{equation}
G_{n+1}a_{n+1}^{\mathrm{proj}}
=
\Phi_{n+1}^{\mathsf T}W\Phi_n a_n,
\qquad
G_{n+1}=\Phi_{n+1}^{\mathsf T}W\Phi_{n+1},
\label{eq:modal-transfer-gram}
\end{equation}
where \(W\) is the spatial quadrature-weight matrix and \(G_{n+1}\) is the Gram matrix of the updated basis. Thus,
\begin{equation}
a_{n+1}^{\mathrm{proj}}
=
G_{n+1}^{-1}
\Phi_{n+1}^{\mathsf T}W\Phi_n a_n.
\label{eq:modal-transfer-projection}
\end{equation}
Modal coefficient carry (MC) directly uses \(a_n\) as the initial modal coefficients under the updated basis, without performing the projection in Eq.~\ref{eq:modal-transfer-projection}. Although explicit basis projection (BP) provides a more accurate representation of the transferred state, it introduces additional computational cost.

\subsection{Analytical Time Evolution for Wave Dynamics}\label{app:b4}

For the wave problem, the previous section gives the \(k\)-th modal
equation
\(\frac{d^{2}a_{k}^{\mathrm{W}}}{dt^{2}} + c_{d}\frac{da_{k}^{\mathrm{W}}}{dt} + D\lambda_{k}a_{k}^{\mathrm{W}} = q_{k}^{\mathrm{W}}(t)\).
As with diffusion, to accommodate time-varying external forcing we
approximate the source over each time interval
\(\left\lbrack t_{n},t_{n + 1} \right\rbrack\) by its midpoint value.

\begin{equation}
q_{k,n + \frac{1}{2}}^{\mathrm{W}} \approx \frac{q_{k,n}^{\mathrm{W}} + q_{k,n + 1}^{\mathrm{W}}}{2}
\label{eq:B61}
\end{equation}

The wave modal equation over the current time interval is therefore
approximated as

\begin{equation}
\frac{d^{2}a_{k}^{\mathrm{W}}}{dt^{2}} + c_{d}\frac{da_{k}^{\mathrm{W}}}{dt} + D\lambda_{k}a_{k}^{\mathrm{W}} = q_{k,n + \frac{1}{2}}^{\mathrm{W}}
\label{eq:B62}
\end{equation}

Consider the instantaneous Poisson problem associated with the current
wave source and set
\(q_{k,n + \frac{1}{2}}^{\mathrm{P}} = q_{k,n + \frac{1}{2}}^{\mathrm{W}}\). The Poisson
modal relation gives

\begin{equation}
q_{k,n + \frac{1}{2}}^{\mathrm{W}} = D\lambda_{k}a_{k,n + \frac{1}{2}}^{\mathrm{P}}
\label{eq:B63}
\end{equation}

Eq.~\ref{eq:B62} can then be written as

\begin{equation}
\frac{d^{2}a_{k}^{\mathrm{W}}}{dt^{2}} + c_{d}\frac{da_{k}^{\mathrm{W}}}{dt} + D\lambda_{k}a_{k}^{\mathrm{W}} = D\lambda_{k}a_{k,n + \frac{1}{2}}^{\mathrm{P}}
\label{eq:B64}
\end{equation}

Unlike diffusion, the wave equation is second order in time, so its
state contains not only the modal coefficient but also the modal
velocity. Define the modal velocity
\(v_{k}^{\mathrm{W}} = \frac{da_{k}^{\mathrm{W}}}{dt}\), and let
\(a_{k,n}^{\mathrm{W}} = a_{k}^{\mathrm{W}}\left( t_{n} \right)\) and
\(v_{k,n}^{\mathrm{W}} = v_{k}^{\mathrm{W}}\left( t_{n} \right)\). For the underdamped
case, use the notation
\(\zeta = \frac{c_{d}}{2},\ \omega_{k}^{\mathrm{W}} = \sqrt{D\lambda_{k} - \zeta^{2}}\)
from the previous section. Because \(a_{k,n + \frac{1}{2}}^{\mathrm{P}}\) is
treated as constant over the current time interval, define the deviation
from the current instantaneous Poisson equilibrium state as

\begin{equation}
{\widetilde{a}}_{k}^{\mathrm{W}}(t) = a_{k}^{\mathrm{W}}(t) - a_{k,n + \frac{1}{2}}^{\mathrm{P}}
\label{eq:B65}
\end{equation}

Eq.~\ref{eq:B62} then becomes

\begin{equation}
\frac{d^{2}{\widetilde{a}}_{k}^{\mathrm{W}}}{dt^{2}} + c_{d}\frac{d{\widetilde{a}}_{k}^{\mathrm{W}}}{dt} + D\lambda_{k}{\widetilde{a}}_{k}^{\mathrm{W}} = 0
\label{eq:B66}
\end{equation}

Thus, wave propagation over one time step is equivalent to an analytical
damped-oscillation update around the current instantaneous Poisson modal
state. Let
\(C_{k} = cos\left( \omega_{k}^{\mathrm{W}}\Delta t \right),\quad S_{k} = sin\left( \omega_{k}^{\mathrm{W}}\Delta t \right)\).
Using the homogeneous wave solution from the previous section, the
one-step modal-coefficient update is

\begin{equation}
a_{k,n + 1}^{\mathrm{W}} = a_{k,n + \frac{1}{2}}^{\mathrm{P}} + e^{- \zeta\Delta t}\left\lbrack \left( C_{k} + \frac{\zeta}{\omega_{k}^{\mathrm{W}}}S_{k} \right)\left( a_{k,n}^{\mathrm{W}} - a_{k,n + \frac{1}{2}}^{\mathrm{P}} \right) + \frac{S_{k}}{\omega_{k}^{\mathrm{W}}}v_{k,n}^{\mathrm{W}} \right\rbrack
\label{eq:B67}
\end{equation}

The corresponding modal-velocity update is

\begin{equation}
v_{k,n + 1}^{\mathrm{W}} = e^{- \zeta\Delta t}\lbrack - \frac{D\lambda_{k}}{\omega_{k}^{\mathrm{W}}}S_{k}\left( a_{k,n}^{\mathrm{W}} - a_{k,n + \frac{1}{2}}^{\mathrm{P}} \right) + \left( C_{k} - \frac{\zeta}{\omega_{k}^{\mathrm{W}}}S_{k} \right)v_{k,n}^{\mathrm{W}}\rbrack
\label{eq:B68}
\end{equation}

Eqs.~\ref{eq:B67} and~\ref{eq:B68} are the analytical time-update formulas for the wave
equation. As in diffusion, when the external excitation varies with
time, only the modal coefficient \(a_{k,n + 1}^{\mathrm{W}}\) is updated step by
step, while the spatial eigenmode \(\phi_{k}\) and eigenvalue
\(\lambda_{k}\) remain fixed.

\subsection{Extension to Two Spatial Dimensions}\label{app:b5}

\subsubsection{Tensor-Product Eigenmodes in 2D}

Consider a 2D rectangular domain
\(\Omega = \left\lbrack x_{L},x_{R} \right\rbrack \times \left\lbrack y_{B},y_{T} \right\rbrack\).
The corresponding eigenproblem is

\begin{equation}
- \Delta\Phi_{ij}(x,y) = \lambda_{ij}\Phi_{ij}(x,y),\quad\quad\mathcal{B}_{0}\Phi_{ij} = 0
\label{eq:B69}
\end{equation}

For a rectangular domain, write the 2D mode as the product of 1D modes
along the two coordinate directions:

\begin{equation}
\Phi_{ij}(x,y) = \phi_{i}^{x}(x)\phi_{j}^{y}(y)
\label{eq:B70}
\end{equation}

where the 1D eigenmodes in the two directions satisfy

\begin{equation}
- \frac{d^{2}\phi_{i}^{x}}{dx^{2}} = \lambda_{i}^{x}\phi_{i}^{x}
\label{eq:B71}
\end{equation}

\begin{equation}
- \frac{d^{2}\phi_{j}^{y}}{dy^{2}} = \lambda_{j}^{y}\phi_{j}^{y}
\label{eq:B72}
\end{equation}

Therefore, the 1D eigenmode forms derived in Appendix~\ref{app:b2} can be applied
separately in the \(x\) and \(y\) directions. Substituting Eq.~\ref{eq:B70}
into the 2D Laplacian equation gives

\begin{equation}
- \Delta\Phi_{ij} = - \frac{d^{2}\phi_{i}^{x}}{dx^{2}}\phi_{j}^{y} - \phi_{i}^{x}\frac{d^{2}\phi_{j}^{y}}{dy^{2}} = \left( \lambda_{i}^{x} + \lambda_{j}^{y} \right)\Phi_{ij}
\label{eq:B73}
\end{equation}

Hence, the eigenvalue of the 2D tensor-product mode is

\begin{equation}
\lambda_{ij} = \lambda_{i}^{x} + \lambda_{j}^{y}
\label{eq:B74}
\end{equation}

\subsubsection{Analytical Structure and Temporal Dynamics in 2D}

In the 2D eigenspace, the residual solution can be expanded as

\begin{equation}
v(x,y,t) = \sum_{i}^{}{\sum_{j}^{}a_{ij}}(t)\Phi_{ij}(x,y)
\label{eq:B75}
\end{equation}

The projection of the effective residual source onto the \((i,j)\)-th
mode is correspondingly

\begin{equation}
q_{ij}(t) = \left\langle q( \cdot , \cdot ,t),\Phi_{ij} \right\rangle = \int_{y_{B}}^{y_{T}}{\int_{x_{L}}^{x_{R}}q}(x,y,t)\phi_{i}^{x}(x)\phi_{j}^{y}(y)\, dx\, dy
\label{eq:B76}
\end{equation}

Using the 2D eigenrelation
\(- \Delta\Phi_{ij} = \lambda_{ij}\Phi_{ij}\), the modal relations for
the three equation classes in Appendix~\ref{app:b1} extend directly to 2D:

\begin{equation}
D\lambda_{ij}a_{ij}^{\mathrm{P}} = q_{ij}^{\mathrm{P}}
\label{eq:B77}
\end{equation}

\begin{equation}
\frac{da_{ij}^{\mathrm{D}}}{dt} + D\lambda_{ij}a_{ij}^{\mathrm{D}} = q_{ij}^{\mathrm{D}}(t)
\label{eq:B78}
\end{equation}

\begin{equation}
\frac{d^{2}a_{ij}^{\mathrm{W}}}{dt^{2}} + c_{d}\frac{da_{ij}^{\mathrm{W}}}{dt} + D\lambda_{ij}a_{ij}^{\mathrm{W}} = q_{ij}^{\mathrm{W}}(t)
\label{eq:B79}
\end{equation}

The analytical solutions are obtained by substituting the corresponding
modal coefficients into Eq.~\ref{eq:B75}. The diffusion and wave time updates then directly use the analytical
recurrences derived in Appendices~\ref{app:b3} and~\ref{app:b4} and are not repeated here.

\section{Implementation Details of ANNO}\label{app:implementation}

This appendix provides implementation details for the ANNO networks.

\subsection{Learnable Mode Network}\label{app:c1}

\subsubsection{Boundary Condition Encoding}

After the Analytical Lifting Module, the nonhomogeneous boundary values
\(\gamma\) have been separated from the original problem, so the
Learnable Mode Network uses only the \((\alpha,\beta)\) information in
the homogeneous boundary operator. For a 1D problem, the two homogeneous
endpoint boundaries are described by
\(\left( \alpha_{L},\beta_{L} \right),\left( \alpha_{R},\beta_{R} \right)\).
We first normalize the \((\alpha,\beta)\) parameters on each boundary,
then flatten the two boundary parameter sets and pass them to a Boundary
Encoder to obtain a unified boundary feature. The Boundary Encoder is a
three-layer fully connected network with SiLU activations.

\begin{equation}
\mathbf{h}_{B} = E_{B}\left( \alpha_{L},\beta_{L},\alpha_{R},\beta_{R} \right).
\label{eq:C1}
\end{equation}

\subsubsection{Trigonometric Mode Reconstruction}

The boundary feature \(\mathbf{h}_{B}\) is then passed to the frequency
head and amplitude head:

\begin{equation}
\widetilde{\mathbf{\omega}} = H_{\omega}\left( \mathbf{h}_{B} \right)
\label{eq:C2}
\end{equation}

\begin{equation}
\left\{ A_{k},B_{k} \right\}_{k = 1}^{K} = H_{A}\left( \mathbf{h}_{B} \right)
\label{eq:C3}
\end{equation}

Here, \(K\) is the number of learned modes,
\(\widetilde{\mathbf{\omega}}\) contains their frequency parameters
subject to the frequency-band strategy in  Appendix~\ref{app:c1_frequency}, and
\(A_{k},B_{k}\) contains their amplitudes. Both output heads are fully
connected networks.

As derived analytically in Appendix~\ref{app:b2}, the eigenfunctions of the 1D
constant-coefficient eigenproblems considered here belong to a common
trigonometric family. The Learnable Mode Network therefore reconstructs
frequencies and amplitudes with trigonometric modes to obtain learnable
eigenmodes with structural priors. Define the normalized coordinate
\(\xi = \frac{x - x_{L}}{x_{R} - x_{L}}\). The \(k\)-th learned mode is

\begin{equation}
\phi_{k}(x) = A_{k}\cos\left( \omega_{k}\xi \right) + B_{k}\sin\left( \omega_{k}\xi \right)
\label{eq:C4}
\end{equation}

\subsubsection{Frequency-Band Strategy}
\label{app:c1_frequency}

If all modal frequencies are learned freely over the full frequency
interval, different learned modes can converge to similar frequencies,
causing eigenfunction collapse. ANNO therefore introduces a
frequency-band strategy that assigns ordered frequency bands to
successive modes in advance. For the $k$-th mode, the frequency range is defined as
\begin{equation}
\omega_k \in [k\pi,(k+1)\pi],
\qquad k=0,\ldots,K-1.
\label{eq:frequency_band}
\end{equation}

The network first predicts an unconstrained frequency parameter
\({\widetilde{\omega}}_{k}\), maps it to the corresponding band with a
sigmoid, and then substitutes it into Eq.~\ref{eq:C4} for mode reconstruction.

\begin{equation}
\omega_{k} = \omega_{k}^{low} + \left( \omega_{k}^{high} - \omega_{k}^{low} \right)\sigma\left( {\widetilde{\omega}}_{k} \right)
\label{eq:C6}
\end{equation}

After each mode is obtained, it is further normalized to remove the
ambiguity in overall amplitude scale, yielding the final learned modes
\(\phi_{k}(x)\).

\subsection{Learnable Coefficient Network}\label{app:c2}

The Learnable Coefficient Network predicts the steady-state modal
coefficients associated with the current learned modes. For an effective
residual forcing \(q\), its projection onto the \(k\)-th learned mode is

\begin{equation}
q_{k}=\left\langle q,\phi_{k}\right\rangle,
\label{eq:C7}
\end{equation}

which represents the corresponding modal component of the forcing.
Stacking all projections gives
\(\mathbf{q}=[q_{1},\ldots,q_{K}]^{\mathsf T}\). For 2D problems, the
corresponding projection is \(q_{ij}=\langle q,\Phi_{ij}\rangle\).

\subsubsection{Input Encoding and Network Architecture}

The source projections are normalized using the diagonal entries of the boundary-conditioned modal stiffness matrix \(K_\phi\), constructed from the learned spatial modes:

\begin{equation}
\widetilde q_{\phi,k}
=
\frac{q_{\phi,k}}
{\left|\left(K_\phi\right)_{kk}\right|+\epsilon}.
\end{equation}

The Learnable Coefficient Network takes \(\widetilde{\mathbf q}_\phi\) and \(\log D\), broadcast across the modal channels, as input. The diagonal normalization incorporates boundary-dependent spectral information through \(K_\phi\). For orthonormal eigenmodes, \((K_\phi)_{kk}=D\lambda_k\), yielding \(\widetilde q_{\phi,k}\approx q_{\phi,k}/(D\lambda_k)\) for negligible \(\epsilon\). For learned modes, the network represents the remaining modal coupling after diagonal spectral normalization. Denoting the resulting input by \(\mathbf{z}_c\), the modal coefficients are predicted as

\begin{equation}
\mathbf{a}=F_{c}(\mathbf{z}_{c}),\qquad
\mathbf{a}=[a_{1},\ldots,a_{K}]^{\mathsf T}.
\label{eq:C8}
\end{equation}

The Learnable Coefficient Network is a four-layer fully connected network
with SiLU activations in the hidden layers. The same construction is used
for all steady-state coefficient inference in ANNO.

\subsection{Structure-Constrained Learning}\label{app:c3}

Training ANNO only with steady-state solution-field error can provide
strong function-approximation accuracy, but it does not ensure that the
spatial modes produced by the Learnable Mode Network satisfy the
eigenrelation in Section~\ref{sec:shared_eigenstructure}. ANNO therefore introduces an eigenstructure
constraint so that the learned modes form a reusable analytical structure.
The overall training objective is

\begin{equation}
\mathcal{L}=\mathcal{L}_{\mathrm{data}} + \lambda_{\mathrm{eig}}\mathcal{L}_{\mathrm{eig}}
\label{eq:C11}
\end{equation}

\subsubsection{Data Loss}

ANNO\textquotesingle s data loss is the relative $L_2$ error computed on
the residual field. Let the predicted and reference residuals be
\(v_{pred}\) and \(v_{ref}\), respectively. Then \(\mathcal{L}_{\mathrm{data}}\)
is

\begin{equation}
\mathcal{L}_{\mathrm{data}} = \frac{\left. \parallel v_{pred} - v_{ref} \right.\parallel_{2}}{\left. \parallel v_{ref} \right.\parallel_{2} + \varepsilon}
\label{eq:C12}
\end{equation}

\subsubsection{Eigenstructure Constraint}

For the \(k\)-th learned mode, the theoretical eigenrelation is
\(L\phi_{k}=\lambda_{k}\phi_{k}\). Since the eigenvalue is not prescribed,
we estimate it from the current learned mode using the Rayleigh quotient

\begin{equation}
\hat{\lambda}_{k}=\frac{\langle\phi_{k},L_{h}\phi_{k}\rangle}{\langle\phi_{k},\phi_{k}\rangle},
\label{eq:C9}
\end{equation}

where \(L_h\) is the discrete spatial operator. We then define the
normalized eigenstructure error as

\begin{equation}
e_{k} = \frac{\left. \parallel L_{h}\phi_{k} - \hat{\lambda}_{k}\phi_{k} \right.\parallel_{2}^{2}}{\left. \parallel L_{h}\phi_{k} \right.\parallel_{2}^{2} + \left. \parallel\hat{\lambda}_{k}\phi_{k} \right.\parallel_{2}^{2} + \varepsilon}
\label{eq:C13}
\end{equation}

If all modes are assigned equal weight, the uniform eigenstructure loss
is

\begin{equation}
\mathcal{L}_{\mathrm{uniform}} = \frac{1}{K}\sum_{k = 1}^{K}e_{k}
\label{eq:C14}
\end{equation}

\subsubsection{Coefficient-Based Mode Importance Weighting}

Different learned modes generally contribute unequally to the current
solution reconstruction. To focus the eigenstructure constraint on the
modes that actually dominate the current solution field, ANNO constructs
importance weights from the modal coefficients. For a 1D problem, the
importance of the \(k\)-th mode is

\begin{equation}
s_{k} = \left| a_{k} \right|^{2}
\label{eq:C15}
\end{equation}

After normalizing \(s_{k}\) to obtain the modal weights \(w_{k}\), the
weighted eigenstructure loss is defined as

\begin{equation}
\mathcal{L}_{\mathrm{weighted}} = \sum_{k = 1}^{K}w_{k}e_{k}.
\label{eq:C16}
\end{equation}

The final eigenstructure loss combines the uniform and weighted terms.
In this work, \(\eta = 0.8\):

\begin{equation}
\mathcal{L}_{\mathrm{eig}} = (1 - \eta)\mathcal{L}_{\mathrm{uniform}} + \eta\mathcal{L}_{\mathrm{weighted}}.
\label{eq:C17}
\end{equation}

\subsubsection{Staged Training Strategy}

Early in training, the learned modes, modal coefficients, and
reconstructed residual have not yet formed stable structures, and
imposing a strong eigenstructure constraint at this stage makes
optimization more difficult. ANNO therefore uses a staged training
strategy. During the first \(15\%\) of training, we optimize only
\(\mathcal{L}_{\mathrm{data}}\), i.e., \(\lambda_{\mathrm{eig}} = 0\) and \(\eta = 0\). We
then enter an eigenbasis warm-up stage: as training progress increases
from \(15\%\) to \(30\%\), \(\lambda_{\mathrm{eig}}\) is increased linearly from
\(0\) to \(0.1\) while using the uniform eigenstructure constraint. From
\(30\%\) to \(60\%\), \(\lambda_{\mathrm{eig}} = 0.1\) is fixed and the
importance-mixing coefficient \(\eta\) is gradually increased from \(0\)
to \(0.8\). Finally, \(\lambda_{\mathrm{eig}} = 0.1,\eta = 0.8\) is fixed during
the remaining training for joint fine-tuning.

The specific network sizes, optimizer, learning-rate schedule, batch
size, training epochs, and early-stopping configuration are given in the
appendix for each experiment.

\section{Supplementary Details for Experiment 1}
\label{app:exp1}

This appendix provides additional details on data generation, model
configuration, training settings, evaluation metrics, and statistical
results for the 1D Poisson experiment in Section~5.1.

\noindent\textbf{Computational Environment.}
All experiments were conducted on a workstation equipped with
an Intel Core i7-13790F CPU (16 cores and 24 threads),
16 GB RAM, and an NVIDIA GeForce RTX 4070 GPU
with 12 GB of memory. The software environment included
Windows 11 Professional (64-bit), Python 3.9.18,
PyTorch 2.1.0 with CUDA 12.1, cuDNN 8.8.0,
NumPy 1.26.0, and SciPy 1.13.0.

\subsection{Dataset Construction and Experimental Configuration}
\label{app:d1}

Experiment 1 considers the 1D steady-state Poisson problem
\begin{equation}
-D\frac{\partial^{2}u^{\mathrm{P}}(x)}{\partial x^{2}}
=
f^{\mathrm{P}}(x),
\qquad
x\in[0,1],
\label{eq:D1}
\end{equation}
with boundary conditions
\begin{equation}
\alpha u^{\mathrm{P}}(x)
+
\beta\frac{\partial u^{\mathrm{P}}(x)}{\partial x}
=
\gamma,
\qquad
x\in\partial\Omega.
\label{eq:D2}
\end{equation}

The problem parameters, sampling ranges, and dataset sizes are
summarized in Table~\ref{tab:d1_config}.

\begin{longtable}[]{@{}
  >{\raggedright\arraybackslash}p{(\columnwidth - 2\tabcolsep) * \real{0.4482}}
  >{\raggedright\arraybackslash}p{(\columnwidth - 2\tabcolsep) * \real{0.5518}}@{}}
\caption{Experimental configuration of Experiment 1.}
\label{tab:d1_config}\\
\toprule
\textbf{Item} & \textbf{Setting} \\
\midrule
\endfirsthead
\toprule
\textbf{Item} & \textbf{Setting} \\
\midrule
\endhead
\bottomrule
\endfoot
Spatial domain & \(\Omega=[0,1]\) \\
Spatial resolution & \(N_x=128\) \\
Diffusion coefficient & \(D\in[0.2,5.0]\), log-uniform \\
Boundary combinations & DD, DN, ND, DR, RD, NR, RN, RR \\
Dirichlet & \(\alpha=1,\ \beta=0\) \\
Neumann & \(\alpha=0,\ \beta_L=-1,\ \beta_R=1\) \\
Robin &
\(\alpha\in[0.2,5.0],\ \beta_L=-1,\ \beta_R=1\) \\
Nonhomogeneous boundary data & \(\gamma\in[-1,1]\), uniform \\
Robin sampling & 3 logarithmic strata \\
Source magnitude &
\(\lvert A_f\rvert\in[0.5,2.0]\), random sign \\
Training / validation / test & \(12,288/2,048/2,048\) \\
\end{longtable}

To cover different spatial scales, locality, and sign variations, we
construct eight source families \(f^{\mathrm{P}}(x)\). In the following,
\(A_f\) denotes the signed source amplitude, while the remaining symbols
are local random parameters for each source family. The specific forms
are listed in Table~\ref{tab:d1_sources}.

\begin{longtable}[]{@{}
  >{\raggedright\arraybackslash}p{(\columnwidth - 2\tabcolsep) * \real{0.2414}}
  >{\raggedright\arraybackslash}p{(\columnwidth - 2\tabcolsep) * \real{0.7586}}@{}}
\caption{Source families used in Experiment 1.}
\label{tab:d1_sources}\\
\toprule
\textbf{Source family} & \textbf{Definition and random parameters} \\
\midrule
\endfirsthead
\toprule
\textbf{Source family} & \textbf{Definition and random parameters} \\
\midrule
\endhead
\bottomrule
\endfoot
Uniform & \(f^{\mathrm{P}}(x)=A_f\) \\
Linear gradient &
\(f^{\mathrm{P}}(x)=A_f[1+c(2x-1)],\quad c\in[-1,1]\) \\
Single Gaussian &
\(f^{\mathrm{P}}(x)=A_f\exp[-(x-\mu)^2/(2\sigma^2)],\quad
\mu\in[0.15,0.85],\ \sigma\in[0.04,0.18]\) \\
Double Gaussian &
\(f^{\mathrm{P}}(x)=A_f[g^1(x)+cg^2(x)],\quad c\in[-1,1]\);
centers \(\in[0.1,0.9]\), widths \(\in[0.04,0.16]\) \\
Periodic &
\(f^{\mathrm{P}}(x)=A_f\sin(m\pi x+\theta),\quad
m\in\{1,2,3,4\},\ \theta\in[0,2\pi]\) \\
Exponential decay &
\(f^{\mathrm{P}}(x)=A_f\exp(-\xi/\tau),\quad
\tau\in[0.08,0.35]\); decay direction selected randomly \\
Piecewise constant &
interface \(x_c\in[0.2,0.8]\); amplitude ratio \(c\in[-1,1]\) \\
Source-sink dipole &
difference of two Gaussian terms;
centers \(\in[0.15,0.85]\), widths \(\in[0.04,0.14]\) \\
\end{longtable}

The eight source families are assigned cyclically across samples.
The training set uses three logarithmic strata for the Robin parameter,
resulting in different numbers of samples across boundary combinations,
as detailed in Table~\ref{tab:d1_allocation}.

\begin{longtable}[]{@{}
  >{\raggedright\arraybackslash}p{(\columnwidth - 2\tabcolsep) * \real{0.5384}}
  >{\raggedright\arraybackslash}p{(\columnwidth - 2\tabcolsep) * \real{0.4616}}@{}}
\caption{Training sample allocation.}
\label{tab:d1_allocation}\\
\toprule
\textbf{Boundary} & \textbf{Samples} \\
\midrule
\endfirsthead
\toprule
\textbf{Boundary} & \textbf{Samples} \\
\midrule
\endhead
\bottomrule
\endfoot
DD & 512 \\
DN & 512 \\
ND & 512 \\
DR & 1,536 \\
RD & 1,536 \\
NR & 1,536 \\
RN & 1,536 \\
RR & 4,608 \\
Total & 12,288 \\
\end{longtable}

\subsection{Model Configuration and Training Settings}
\label{app:d2}

Experiment 1 compares ANNO, FNO, and DeepONet. All three models use the
same training, validation, and test datasets and receive the same
physical information \(f^{\mathrm{P}}\), \(D\), and full boundary parameters
\((\alpha_L,\beta_L,\gamma_L,\alpha_R,\beta_R,\gamma_R)\).

FNO learns the mapping from the input to the solution field through
frequencies in Fourier space. Its input is
\[
[f^{\mathrm{P}}(x),x,D,\alpha_L,\beta_L,\gamma_L,
\alpha_R,\beta_R,\gamma_R];
\]
multiple Fourier operator layers extract global spatial features and
directly predict the full Poisson solution \(\hat{u}^{\mathrm{P}}(x)\).
We use 14 Fourier modes and 4 Fourier layers.

DeepONet consists of a Branch Net and a Trunk Net. The Branch Net encodes
the source term, diffusion coefficient, and boundary conditions, with input
\[
[f^{\mathrm{P}}(x^1),\ldots,f^{\mathrm{P}}(x^{128}),
D,\alpha_L,\beta_L,\gamma_L,\alpha_R,\beta_R,\gamma_R].
\]
The Trunk Net encodes the spatial location \(x\). We set the latent
dimension to 80, and both the Branch Net and Trunk Net use three fully
connected layers.

The three models have comparable parameter counts, as shown in
Table~\ref{tab:d1_models}. Training hyperparameters are listed in
Table~\ref{tab:d1_training}. FNO and DeepONet optimize only the
full-solution relative \(L_2\) loss, while ANNO uses the same basic
optimizer settings together with the structure-constrained curriculum in
Appendix~\ref{app:c3}.

\begin{longtable}[]{@{}
  >{\raggedright\arraybackslash}p{(\columnwidth - 4\tabcolsep) * \real{0.1578}}
  >{\raggedright\arraybackslash}p{(\columnwidth - 4\tabcolsep) * \real{0.6636}}
  >{\raggedright\arraybackslash}p{(\columnwidth - 4\tabcolsep) * \real{0.1785}}@{}}
\caption{Model configurations.}
\label{tab:d1_models}\\
\toprule
\textbf{Model} & \textbf{Main configuration} & \textbf{Parameters} \\
\midrule
\endfirsthead
\toprule
\textbf{Model} & \textbf{Main configuration} & \textbf{Parameters} \\
\midrule
\endhead
\bottomrule
\endfoot
ANNO & \(K=12\); hidden dim. \(96\) & 57,358 \\
FNO & Fourier modes \(14\); width \(22\); blocks \(4\) & 59,701 \\
DeepONet & latent \(80\); Branch \(96\text{-}96\text{-}96\);
Trunk \(80\text{-}80\text{-}80\) & 59,041 \\
\end{longtable}

\begin{longtable}[]{@{}
  >{\raggedright\arraybackslash}p{(\columnwidth - 2\tabcolsep) * \real{0.5726}}
  >{\raggedright\arraybackslash}p{(\columnwidth - 2\tabcolsep) * \real{0.4274}}@{}}
\caption{Training settings.}
\label{tab:d1_training}\\
\toprule
\textbf{Setting} & \textbf{Value} \\
\midrule
\endfirsthead
\toprule
\textbf{Setting} & \textbf{Value} \\
\midrule
\endhead
\bottomrule
\endfoot
Optimizer & AdamW \\
Maximum epochs & 2000 \\
Batch size & 64 \\
Initial learning rate & \(3\times10^{-4}\) \\
Weight decay & \(10^{-5}\) \\
Scheduler & Cosine annealing \\
Gradient clipping & \(1.0\) \\
Early-stopping patience & 50 \\
Random seed & 2026 \\
\end{longtable}

\subsection{Evaluation Metrics and Quantitative Results}
\label{app:d3}

Steady-state prediction error is measured on the full solution
\(u^{\mathrm{P}}\) using the relative \(L_2\) error
\begin{equation}
e_{\mathrm{rel}}
=
\frac{
\left\|\hat{u}^{\mathrm{P}}-u^{\mathrm{P}}\right\|_2
}{
\left\|u^{\mathrm{P}}\right\|_2
}.
\label{eq:D_metric}
\end{equation}

In Fig.~2(b), the bar height for each boundary combination is the median
over 256 test samples, and the error bars show the 25th-75th percentile
interval. Overall results are reported in Table~\ref{tab:d1_overall}.

\begin{longtable}[]{@{}
  >{\raggedright\arraybackslash}p{0.18\columnwidth}
  >{\raggedright\arraybackslash}p{0.18\columnwidth}
  >{\raggedright\arraybackslash}p{0.21\columnwidth}
  >{\raggedright\arraybackslash}p{0.18\columnwidth}
  >{\raggedright\arraybackslash}p{0.21\columnwidth}@{}}
\caption{Overall steady-state solution prediction statistics.}
\label{tab:d1_overall}\\
\toprule
\textbf{Model} &
\textbf{Mean} &
\textbf{25th percentile} &
\textbf{Median} &
\textbf{75th percentile} \\
\midrule
\endfirsthead
\toprule
\textbf{Model} &
\textbf{Mean} &
\textbf{25th percentile} &
\textbf{Median} &
\textbf{75th percentile} \\
\midrule
\endhead
\bottomrule
\endfoot
ANNO & 0.0899\% & 0.0188\% & 0.0446\% & 0.1012\% \\
FNO & 2.6326\% & 0.9753\% & 1.5594\% & 2.8098\% \\
DeepONet & 4.0295\% & 1.3593\% & 2.4238\% & 4.4192\% \\
\end{longtable}

The median relative \(L_2\) errors for the eight boundary combinations
are summarized in Table~\ref{tab:d1_boundary}.

\begin{longtable}[]{@{}lcccccccc@{}}
\caption{Median relative \(L_2\) error for different boundary combinations.}
\label{tab:d1_boundary}\\
\toprule
\textbf{Model} &
\textbf{DD} & \textbf{DN} & \textbf{ND} & \textbf{DR} &
\textbf{RD} & \textbf{NR} & \textbf{RN} & \textbf{RR} \\
\midrule
\endfirsthead
\toprule
\textbf{Model} &
\textbf{DD} & \textbf{DN} & \textbf{ND} & \textbf{DR} &
\textbf{RD} & \textbf{NR} & \textbf{RN} & \textbf{RR} \\
\midrule
\endhead
\bottomrule
\endfoot
ANNO &
0.0568\% & 0.0332\% & 0.0273\% & 0.0393\% &
0.0345\% & 0.0524\% & 0.0631\% & 0.0684\% \\
FNO &
1.9634\% & 1.4585\% & 1.4641\% & 1.6794\% &
1.3384\% & 1.7476\% & 1.6276\% & 1.4311\% \\
DeepONet &
2.6477\% & 2.2141\% & 2.1081\% & 2.2211\% &
2.3005\% & 2.6313\% & 2.5729\% & 2.6571\% \\
\end{longtable}

In Fig.~2(c), the learned mode is denoted by
\(\hat{\phi}_k\) and the corresponding numerical reference eigenmode by
\(\phi_k\). Both are normalized using \(L_2\), and their modal overlap is
defined as
\begin{equation}
\rho_k
=
\left|
\left\langle \hat{\phi}_k,\phi_k\right\rangle_h
\right|.
\label{eq:D3}
\end{equation}
Values closer to 1 indicate greater similarity. Statistics for the first
four modes over the full test set are reported in
Table~\ref{tab:d1_overlap}.

\begin{longtable}[]{@{}lccc@{}}
\caption{Learned modal overlap over the complete test set.}
\label{tab:d1_overlap}\\
\toprule
\textbf{Mode} &
\textbf{25th percentile} &
\textbf{Median} &
\textbf{75th percentile} \\
\midrule
\endfirsthead
\toprule
\textbf{Mode} &
\textbf{25th percentile} &
\textbf{Median} &
\textbf{75th percentile} \\
\midrule
\endhead
\bottomrule
\endfoot
\(k=1\) & 0.9999998 & 0.9999999 & 1.0000000 \\
\(k=2\) & 0.9999843 & 0.9999937 & 0.9999988 \\
\(k=3\) & 0.9999345 & 0.9999777 & 0.9999955 \\
\(k=4\) & 0.9998677 & 0.9999447 & 0.9999777 \\
\end{longtable}

We also measure the relative error
\[
\frac{
\left|\hat{a}_k^{\mathrm{P}}-a_k^{\mathrm{P}}\right|
}{
\left|a_k^{\mathrm{P}}\right|+\varepsilon
}
\]
between the learned modal coefficients \(\hat{a}_k^{\mathrm{P}}\) and the
numerically computed coefficients \(a_k^{\mathrm{P}}\), with results
summarized in Table~\ref{tab:d1_coeff}. The coefficient error increases
for higher modes, which is expected for two reasons. First, the
denominator in a relative error becomes smaller as the absolute
coefficient magnitude decreases, which inflates the relative error;
higher modes contribute less to the solution and therefore generally
have smaller coefficients. Second, the eigenstructure constraint is
weighted according to the modal coefficients. Because low-frequency
modes account for most of the reconstructed solution in the majority of
problems, ANNO is intentionally encouraged to learn these low-frequency
modes first.

\begin{longtable}[]{@{}lc@{}}
\caption{Modal coefficient prediction accuracy.}
\label{tab:d1_coeff}\\
\toprule
\textbf{Mode} & \textbf{Median relative error} \\
\midrule
\endfirsthead
\toprule
\textbf{Mode} & \textbf{Median relative error} \\
\midrule
\endhead
\bottomrule
\endfoot
\(k=1\) & 0.0416\% \\
\(k=2\) & 0.5859\% \\
\(k=3\) & 1.9494\% \\
\(k=4\) & 5.0625\% \\
\end{longtable}

The normalized modal energy in Fig.~2(c) is computed as
\begin{equation}
E_k^{\mathrm{P}}
=
\frac{|a_k^{\mathrm{P}}|^2}
{\sum_j |a_j^{\mathrm{P}}|^2},
\qquad
\hat{E}_k^{\mathrm{P}}
=
\frac{|\hat{a}_k^{\mathrm{P}}|^2}
{\sum_j |\hat{a}_j^{\mathrm{P}}|^2}.
\label{eq:D4}
\end{equation}

\section{Supplementary Details for Experiment 2}
\label{app:exp2}

This appendix provides additional details on data generation, baseline
configurations, training settings, evaluation metrics, and quantitative
results for the 1D Poisson-to-diffusion experiment in
Section~\ref{sec:exp2}.

\subsection{Dataset Construction and Experimental Configuration}
\label{app:e1}

Experiment~2 considers the 1D transient diffusion problem

\begin{equation}
\frac{\partial u^{\mathrm{D}}}{\partial t}
-
D\frac{\partial^2 u^{\mathrm{D}}}{\partial x^2}
=
f^{\mathrm{D}}(x,t),
\qquad
x\in[0,1],
\label{eq:E1}
\end{equation}

with boundary conditions

\begin{equation}
\alpha u^{\mathrm{D}}
+
\beta u_x^{\mathrm{D}}
=
\gamma(t).
\label{eq:E2}
\end{equation}

The spatial domain, diffusion-coefficient range, eight boundary
combinations, and base source families are the same as in Experiment~1.
Experiment~2 further introduces nonzero initial conditions, time-varying
sources, and time-varying boundaries, as summarized in
Table~\ref{tab:E1}.

To normalize the time scale across different diffusion coefficients and
boundary conditions, each trajectory defines a characteristic time from
the lowest eigenvalue under its homogeneous boundary conditions:

\begin{equation}
\tau
=
(D\lambda_1)^{-1}.
\label{eq:E3}
\end{equation}

We set \(T=3\tau\) and \(\Delta t/\tau=3/256\). Thus, each trajectory
spans three characteristic times with 256 time intervals and 257 stored
frames.

\begin{table}[t]
\caption{Dynamic cases used in Experiment~2.}
\label{tab:E1}
\centering
\small
\begin{tabular}{
>{\raggedright\arraybackslash}p{0.2\linewidth}
>{\raggedright\arraybackslash}p{0.75\linewidth}
}
\hline
\textbf{Dynamic case} & \textbf{Setting} \\
\hline
Static-0 &
The source and boundary remain fixed, and the initial residual is zero. \\

Static-NZ &
The source and boundary remain fixed, but the initial residual is nonzero. \\

Modulated &
The spatial source profile remains fixed while its amplitude varies with time. \\

Moving &
The source profile moves spatially over time. \\

Time-BC &
The source remains fixed, while only \(\gamma(t)\) varies with time. \\

Combined &
A nonzero initial condition, time-varying source, and time-varying
boundary are present simultaneously. \\
\hline
\end{tabular}
\end{table}

\begin{table}[t]
\caption{Experimental configuration of Experiment~2.}
\label{tab:E2}
\centering
\small
\begin{tabular}{
>{\raggedright\arraybackslash}p{0.42\linewidth}
>{\raggedright\arraybackslash}p{0.52\linewidth}
}
\hline
\textbf{Item} & \textbf{Setting} \\
\hline
Spatial domain & \(x\in[0,1]\) \\
Spatial resolution & \(N_x=128\) \\
Diffusion coefficient & \(D\in[0.2,5.0]\), log-uniform \\
Boundary combinations & DD, DN, ND, DR, RD, NR, RN, RR \\
Nonhomogeneous boundary data & \(\gamma\in[-1,1]\), uniform \\
Robin coefficient & \(\alpha\in[0.2,5.0]\) \\
Characteristic time & \(\tau=(D\lambda_1)^{-1}\) \\
Final time & \(T=3\tau\) \\
Temporal intervals / stored frames & 256 / 257 \\
Temporal cycles & \([0.5,2.0]\) \\
Temporal modulation amplitude & \([0.25,0.75]\) \\
Training / validation / test & 1,536 / 384 / 3,072 trajectories \\
\hline
\end{tabular}
\end{table}

Combining the six dynamic cases with the eight boundary combinations
gives 48 settings. For each setting, we generate 32 training, 8
validation, and 64 test trajectories, giving 1,536, 384, and 3,072
trajectories, respectively.

\subsection{Baseline Configuration and Training Settings}
\label{app:e2}

Experiment~2 uses two transient baselines representing two common
learning strategies for time-dependent PDEs: a fully supervised
space-time Fourier Neural Operator (ST-FNO) and a POD-based recursive
propagation network, POD-DeepPropNet.

ST-FNO follows the Fourier Neural Operator framework
\citep{liFourierNeuralOperator2021b}, which parameterizes global
operator kernels in Fourier space. In our implementation, both space
and time are treated as Fourier dimensions, so the model directly learns
a spatiotemporal mapping from the complete external conditions to the
full transient solution. At each spatiotemporal location, the input is

\begin{equation}
\mathbf{z}_{ij}
=
\left[
f^{\mathrm{D}}(x_i,t_j),
u^{\mathrm{D}}(x_i,0),
D,
\alpha_L,
\beta_L,
\gamma_L(t_j),
\alpha_R,
\beta_R,
\gamma_R(t_j),
x_i,
\frac{t_j}{\tau}
\right].
\label{eq:E4}
\end{equation}

The 11-dimensional input is mapped to a width-4 feature space, followed
by four 2D Fourier layers operating jointly over space and time. The
network retains 14 spatial modes and 16 temporal modes and predicts the
complete trajectory in one pass. It is therefore a fully supervised
spatiotemporal neural-operator baseline and does not use autoregressive
rollout.

POD-DeepPropNet is based on DeepPropNet
\citep{liuDeepPropNetRecursiveDeep2022}, which learns a short-time
evolution propagator and recursively applies it to model long-time PDE
dynamics. The original DeepPropNet uses a POD-based reduced
representation together with a learned propagator. In our implementation,
the transient field is represented using 12 POD modes, and a neural
propagation network recursively advances the corresponding modal
coefficients. The propagation network contains six hidden layers of
width 101 and is trained with an eight-step rollout. This baseline
therefore represents a data-driven reduced-order temporal-propagation
approach.

The model configurations and parameter counts are summarized in
Table~\ref{tab:E3}. All three models have comparable parameter counts.

\begin{table}[t]
\caption{Model configurations and parameter counts in Experiment~2.}
\label{tab:E3}
\centering
\small
\begin{tabular}{
>{\raggedright\arraybackslash}p{0.20\linewidth}
>{\raggedright\arraybackslash}p{0.6\linewidth}
>{\centering\arraybackslash}p{0.14\linewidth}
}
\hline
\textbf{Model} &
\textbf{Main configuration} &
\textbf{Parameters}
\\
\hline

ANNO &
12 learned modes; frozen Exp.~1 model &
57,358
\\

ST-FNO &
modes $(14,16)$ in $(x,t)$; width 4; 4 Fourier layers; padding $(8,8)$ &
58,273
\\

POD-DeepPropNet &
12 POD modes; 6 hidden layers; width 101 &
58,968
\\

\hline
\end{tabular}
\end{table}

ST-FNO is trained with AdamW for at most 2,000 epochs using batch size
4, an initial learning rate of \(10^{-4}\), weight decay \(10^{-5}\),
and early stopping. POD-DeepPropNet is also trained for at most 2,000
epochs with an initial learning rate of \(10^{-4}\), using batch size
256 and an eight-step rollout during training. Both transient baselines
use the 1,536 training trajectories and 384 validation trajectories.

In contrast, ANNO directly reuses the model trained in Experiment~1.
All network parameters remain frozen, and no transient trajectories are
used for training. At each time interval, the frozen steady-state ANNO
provides the current steady modal response, while the transient modal
coefficients are advanced according to Eq.~\ref{eq:diffusion_recurrence}.
For time-varying boundaries, the lifting function is recomputed from
the current boundary data.

\subsection{Evaluation Metrics and Quantitative Results}
\label{app:e3}

Figure~\ref{fig:exp2}(a) shows representative test trajectories for
different dynamic cases. For each case, a sample with trajectory
relative \(L_2\) error close to the case median is selected. The input
variations shown for each case are summarized in Table~\ref{tab:E4}.
Pointwise absolute error is defined as

\begin{equation}
\mathrm{Error}(x,t)
=
\left|
\hat{u}^{\mathrm{D}}(x,t)
-
u^{\mathrm{D}}(x,t)
\right|.
\label{eq:E5}
\end{equation}

\begin{table}[t]
\caption{Input information shown for the representative cases in
Fig.~\ref{fig:exp2}(a).}
\label{tab:E4}
\centering
\small
\begin{tabular}{
>{\raggedright\arraybackslash}p{0.27\linewidth}
>{\raggedright\arraybackslash}p{0.67\linewidth}
}
\hline
\textbf{Dynamic case} &
\textbf{Input information shown}
\\
\hline

Static-0 &
Not shown
\\

Static-NZ &
Initial field and the nonzero initial residual after homogenization
\\

Modulated &
Time-varying source amplitude
\\

Moving &
Source \(f^{\mathrm{D}}(x,t)\) moving over time
\\

Time-BC &
Left and right boundary values
\(\gamma_L(t)\) and \(\gamma_R(t)\)
\\

Combined &
Initial field and residual, time-varying source, and time-varying boundary
\\

\hline
\end{tabular}
\end{table}

For the \(n\)-th trajectory, the full-trajectory relative \(L_2\) error
is defined as

\begin{equation}
e_{\mathrm{traj}}^{(n)}
=
\frac{
\left\|
\hat{u}_n^{\mathrm{D}}
-
u_n^{\mathrm{D}}
\right\|_2
}{
\left\|
u_n^{\mathrm{D}}
\right\|_2
}.
\label{eq:E6}
\end{equation}

The mean errors under each dynamic case are listed in
Table~\ref{tab:E5}. Each dynamic case contains 512 test trajectories,
covering all eight boundary-condition combinations.

\begin{table}[t]
\caption{Mean full-trajectory relative \(L_2\) error in Experiment~2.}
\label{tab:E5}
\centering
\small
\begin{tabular}{
>{\raggedright\arraybackslash}p{0.24\linewidth}
>{\centering\arraybackslash}p{0.16\linewidth}
>{\centering\arraybackslash}p{0.18\linewidth}
>{\centering\arraybackslash}p{0.26\linewidth}
}
\hline
\textbf{Dynamic case} &
\textbf{ANNO} &
\textbf{ST-FNO} &
\textbf{POD-DeepPropNet}
\\
\hline
Static-0  & 0.1548\% & 17.8831\% & 48.7573\% \\
Static-NZ & 0.1130\% & 15.6680\% & 32.7774\% \\
Modulated & 0.1845\% & 20.4877\% & 45.7022\% \\
Moving    & 0.1737\% & 24.4796\% & 39.5996\% \\
Time-BC   & 0.2673\% & 28.4443\% & 59.2658\% \\
Combined  & 0.2526\% & 29.5535\% & 47.4929\% \\
\hline
Overall   & 0.1910\% & 22.7527\% & 45.5992\% \\

\hline

\end{tabular}
\end{table}

ANNO maintains low trajectory errors across all six dynamic cases,
including nonzero initial conditions, moving or modulated sources,
time-varying boundaries, and their combined variation. Its overall mean
relative \(L_2\) error is \(0.1910\%\), compared with \(22.7527\%\) for
ST-FNO and \(45.5992\%\) for POD-DeepPropNet.

Figure~\ref{fig:exp2}(c) further reports the prediction error over time.
For the \(n\)-th trajectory, the instantaneous relative \(L_2\) error at
the \(j\)-th saved time is

\begin{equation}
e_n(t_j)
=
\frac{
\left\|
\hat{u}_n^{\mathrm{D}}(\cdot,t_j)
-
u_n^{\mathrm{D}}(\cdot,t_j)
\right\|_2
}{
\left\|
u_n^{\mathrm{D}}(\cdot,t_j)
\right\|_2
}.
\label{eq:E7}
\end{equation}

At each saved time, the error distribution is computed over all test
trajectories. The median is used as the center curve, and the shaded
region denotes the 25th--75th percentile interval.

\subsection{Additional Analysis of Transient Baselines}
\label{app:e4}

\begin{figure}[t]
    \centering
    \includegraphics[width=\linewidth]{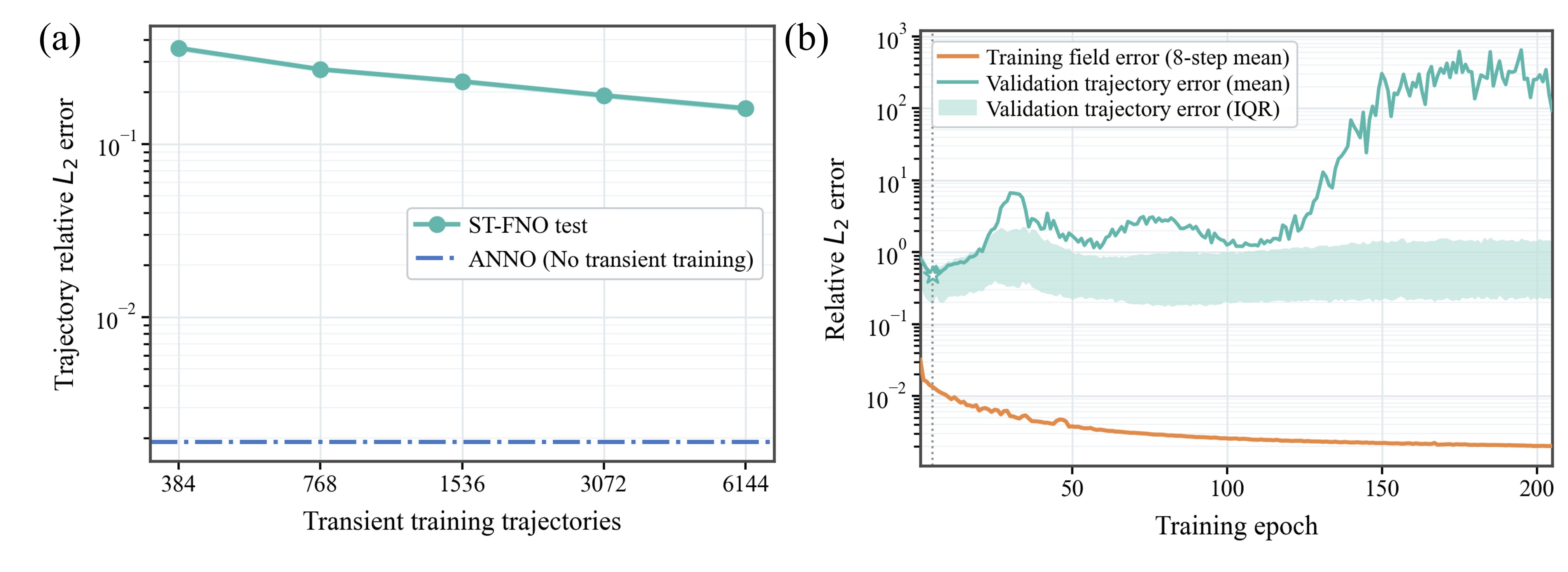}
    \caption{\textbf{Additional analysis of transient baselines in Experiment~2.} (a) ST-FNO test error with 384--6144 transient training trajectories, with ANNO shown as a reference without transient training. (b) POD-DeepPropNet local training error and full-trajectory validation error over training epochs.}
    \label{fig:exp2_additional}
\end{figure}

We note that the transient baselines achieve lower accuracy on the present tasks than reported in their original studies. To better understand this behavior, we first examine whether it can be explained by limited training data or unsuccessful optimization. We vary the number of ST-FNO training trajectories from 384 to 6144 while keeping the network architecture, training protocol, validation set, and test set fixed. As shown in Fig.~\ref{fig:exp2_additional}(a), the ST-FNO test error decreases consistently as more transient trajectories are provided, but remains substantially higher than that of ANNO even with 6144 training trajectories. We also inspect the training dynamics of POD-DeepPropNet. Figure~\ref{fig:exp2_additional}(b) shows that its local eight-step training error continues to decrease, whereas the full-trajectory validation error does not improve accordingly and eventually increases substantially.

To further examine whether the baseline performance is limited by model capacity or training rollout length, we conduct additional comparisons with larger ST-FNO models and longer POD-DeepPropNet training rollouts. For ST-FNO, we increase the network width from the original setting of 4 to 8 and 16, corresponding to 58,273, 231,105, and 921,217 parameters, respectively. For POD-DeepPropNet, we keep the model size fixed at 58,968 parameters and increase the training rollout length from 8 to 64 and 256 steps. Table~\ref{tab:exp2_baseline_fairness} summarizes the mean full-trajectory relative \(L_2\) errors on the test set. Increasing the ST-FNO width from 4 to 16 reduces the mean trajectory error from \(22.7527\%\) to \(7.4489\%\). Extending the POD-DeepPropNet training rollout from 8 to 64 steps reduces the error from \(45.5992\%\) to \(23.5622\%\), with no further improvement at 256 steps. Both baselines nevertheless remain less accurate than ANNO (\(0.1910\%\)).

\begin{table}[t]
\centering
\caption{Effect of model capacity and training rollout length on baseline accuracy in Experiment~2. All errors are mean full-trajectory relative \(L_2\) errors on the test set.}
\label{tab:exp2_baseline_fairness}
\small
\setlength{\tabcolsep}{3pt}
\renewcommand{\arraystretch}{1.10}
\begin{tabular}{@{}llrr@{}}
\toprule
\textbf{Method} &
\textbf{Configuration} &
\textbf{Parameters} &
\textbf{Error (\%)} \\
\midrule
ANNO & Frozen steady-state & 57,358 & \textbf{0.1910} \\
\midrule
ST-FNO & Width 4 & 58,273 & 22.7527 \\
ST-FNO & Width 8 & 231,105 & 12.6513 \\
ST-FNO & Width 16 & 921,217 & \textbf{7.4489} \\
\midrule
POD-DeepPropNet & Rollout 8 & 58,968 & 45.5992 \\
POD-DeepPropNet & Rollout 64 & 58,968 & \textbf{23.5622} \\
POD-DeepPropNet & Rollout 256 & 58,968 & 24.4566 \\
\bottomrule
\end{tabular}
\end{table}

\begin{figure}[t]
    \centering
    \includegraphics[width=0.58\linewidth]{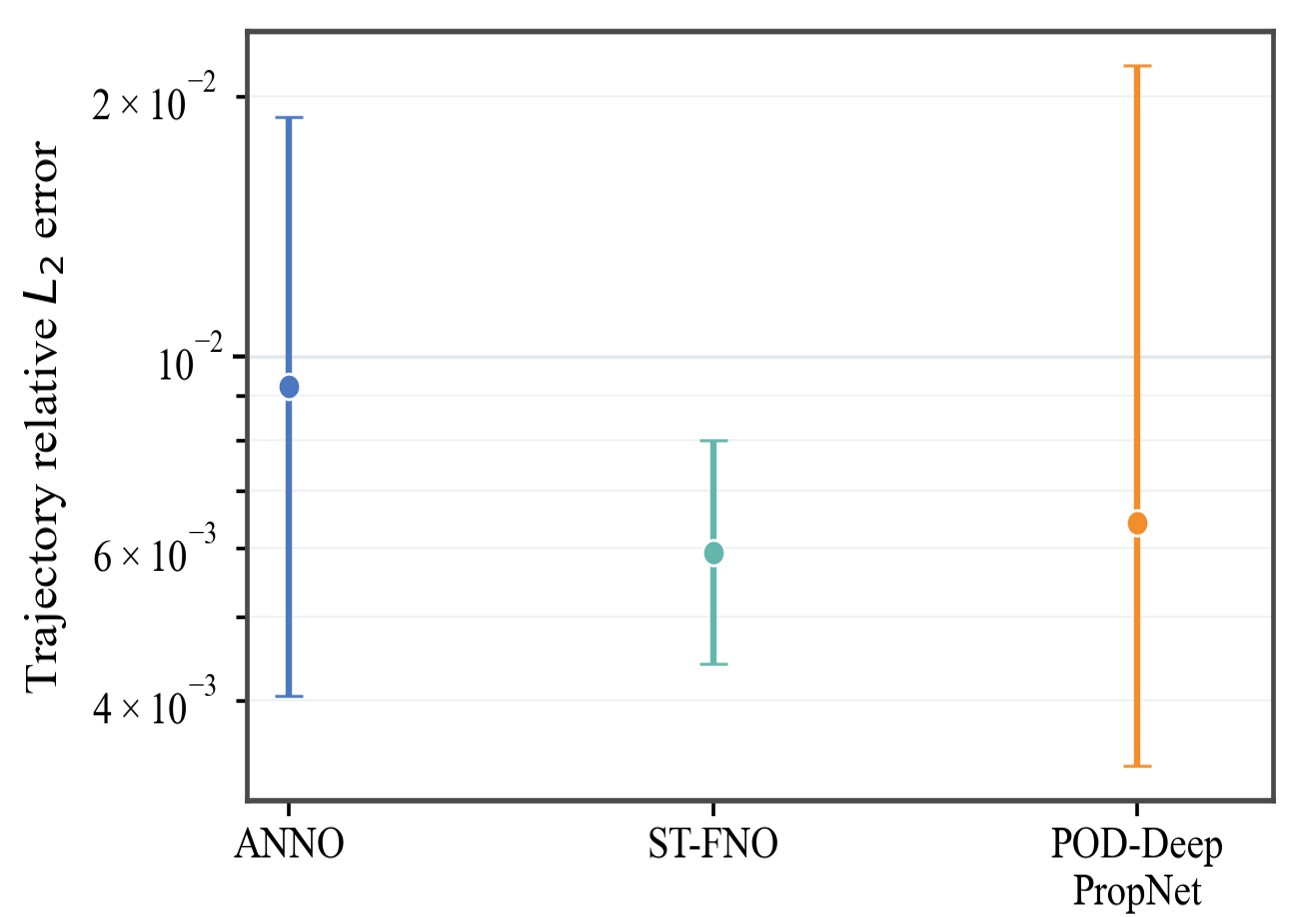}
    \caption{\textbf{Baseline performance on a simplified diffusion family.} Full-trajectory relative \(L_2\) errors of ANNO, ST-FNO, and POD-DeepPropNet on the DD/uniform/static-zero family. Markers denote the median and error bars show the interquartile range.}
    \label{fig:exp2_simple}
\end{figure}

These observations led us to suspect that the difficulty of the transient family itself may be the main reason for the poor baseline performance. We therefore construct a simplified diffusion family containing only DD boundaries, a uniform source, and a static zero initial condition, while keeping the same spatial and temporal resolutions. ST-FNO and POD-DeepPropNet are trained on 1,536 transient trajectories, and all methods are evaluated on the same 3,072 test trajectories. As shown in Fig.~\ref{fig:exp2_simple}, both transient baselines recover low trajectory errors on this simplified family, with performance comparable to ANNO. This provides additional evidence that the large baseline errors in the full Experiment~2 are associated with the diversity and difficulty of the original transient family, rather than simply insufficient data or failed optimization.

Since a systematic study of why different transient neural operators degrade under increasingly complex PDE families is beyond the scope of this work, we leave a more detailed investigation to future work.

\section{Supplementary Details for Experiment 3}
\label{app:exp3}

This appendix provides additional details on the physical problem, dataset construction, model configuration, and evaluation for the 2D elastically supported membrane problem in Section~\ref{sec:exp3}.

\subsection{Problem Setup}
\label{app:f1}

Experiment~3 considers a 2D tensioned membrane with elastic supports. The steady-state problem is

\begin{equation}
-T\Delta w(x,y)=p(x,y),
\label{eq:F1}
\end{equation}

where \(T\) is the membrane tension and \(p(x,y)\) is the transverse load. All four edges use elastic Robin supports,

\begin{equation}
T\frac{\partial w}{\partial n}
+
k_s(w-w_s)
=
0,
\label{eq:F2}
\end{equation}

where \(k_s\) is the support stiffness and \(w_s\) is the prescribed support displacement.

The corresponding time-dependent problem is the 2D damped wave equation

\begin{equation}
\rho\frac{\partial^2 w}{\partial t^2}
+
c\frac{\partial w}{\partial t}
-
T\Delta w
=
p(x,y,t),
\label{eq:F3}
\end{equation}

where \(\rho\) and \(c\) denote the density and damping coefficient, respectively. The 2D spatial extension of ANNO follows Appendix~\ref{app:b5}, while the analytical modal update for wave dynamics follows Appendix~\ref{app:b4}. All network parameters learned from the steady-state problems are frozen during time evolution.

\subsection{Steady Dataset Construction}
\label{app:f2}

The steady-state dataset contains total-force-normalized uniform-pressure, single-contact, and dual-contact loads in a \(1:4:5\) ratio. Local contacts are represented by smooth tanh disks and normalized by discrete area integration such that

\begin{equation}
\sum_{i,j}p_{ij}\Delta A=F,
\label{eq:F4}
\end{equation}

where \(F\) is the prescribed total force. For dual-contact loads, the total force is randomly divided between two contact regions while maintaining sufficient separation between their centers. The main dataset settings are summarized in Table~\ref{tab:F1}.

\begin{table}[t]
\caption{Steady-state dataset configuration for Experiment~3.}
\label{tab:F1}
\centering
\small
\begin{tabular}{
>{\raggedright\arraybackslash}p{0.43\linewidth}
>{\raggedright\arraybackslash}p{0.51\linewidth}
}
\hline
\textbf{Item} & \textbf{Setting} \\
\hline
Domain & \(L_x=0.18,\;L_y=0.12\) \\
Grid & \(72\times48\) \\
Membrane tension & \(T\in[800,1600]\), log-uniform \\
Support parameter & \(\eta_i\in[0.5,20]\), four edges independently \\
Support displacement & \(w_s\in[0,2\times10^{-4}]\) \\
Total force & \(F\in[3,12]\) \\
Contact radius & \(r\in[0.012,0.022]\) \\
Contact edge width & \(0.005\) \\
Load-family ratio & uniform : single : dual \(=1:4:5\) \\
Train / validation / test & 5,000 / 500 / 500 \\
\hline
\end{tabular}
\end{table}

\subsection{Dynamic Dataset}
\label{app:f3}

The dynamic data use the same domain, spatial grid, membrane-tension range, and elastic-support parameter ranges as the steady-state problems, while the spatial loads are restricted to single- and dual-contact cases. The two load families are balanced within each dynamic case.

Each trajectory defines its characteristic time from its fundamental angular frequency,

\begin{equation}
\tau=\frac{2\pi}{\omega_1},
\label{eq:F5}
\end{equation}

and uses

\begin{equation}
T_{\mathrm{final}}=3\tau,
\qquad
\Delta t=\frac{3\tau}{128}.
\label{eq:F6}
\end{equation}

Thus, each trajectory spans three fundamental periods with 128 time intervals and 129 stored fields.

We consider three types of time-dependent excitation. \textbf{Localized Pulse} uses a Gaussian temporal envelope centered at \(0.25T_{\mathrm{final}}\). \textbf{Harmonic Excitation} uses an excitation frequency satisfying \(\omega_f/\omega_1\in[0.7,1.3]\). \textbf{Frequency Sweep} continuously increases the excitation frequency from \(0.7\omega_1\) to \(1.3\omega_1\). The detailed settings are summarized in Table~\ref{tab:F2}.

\begin{table}[t]
\caption{Dynamic dataset configuration for Experiment~3.}
\label{tab:F2}
\centering
\small
\begin{tabular}{
>{\raggedright\arraybackslash}p{0.43\linewidth}
>{\raggedright\arraybackslash}p{0.51\linewidth}
}
\hline
\textbf{Item} & \textbf{Setting} \\
\hline
Spatial grid & \(72\times48\) \\
Membrane tension & \(T\in[800,1600]\), log-uniform \\
Support parameter & \(\eta_i\in[0.5,20]\), four edges independently \\
Support displacement & \(w_s\in[0,2\times10^{-4}]\) \\
Density & \(\rho=2.0\) \\
Damping coefficient & \(c=1.5\) \\
Spatial load families & single contact / dual contact, balanced \\
Characteristic time & \(\tau=2\pi/\omega_1\) \\
Final time & \(T_{\mathrm{final}}=3\tau\) \\
Temporal resolution & 128 intervals / 129 stored fields \\
Reference time refinement & 8 Newmark steps per stored interval \\
Localized Pulse & Gaussian temporal pulse \\
Harmonic Excitation & \(\omega_f/\omega_1\in[0.7,1.3]\) \\
Frequency Sweep & \(0.7\omega_1\rightarrow1.3\omega_1\) \\
Train / validation / test & 96 / 24 / 192 trajectories \\
Per-case train / validation / test & 32 / 8 / 64 trajectories \\
\hline
\end{tabular}
\end{table}

The initial displacement equals the constant lifting field \(w_s\), so the initial residual is zero, and the initial velocity is zero. The spatial load remains fixed within each trajectory, while its temporal amplitude follows the selected excitation type.

\subsection{Model Configuration}
\label{app:f4}

ANNO uses 12 learned modes along each spatial direction, giving \(12^2=144\) two-dimensional modes. The transient baselines are the same ST-FNO and POD-DeepPropNet introduced in Experiment~2, with the necessary extension to the 2D membrane problem. Their main configurations and parameter counts are summarized in Table~\ref{tab:F3}.

\begin{table}[t]
\caption{Model configurations and parameter counts in Experiment~3.}
\label{tab:F3}
\centering
\small
\begin{tabular}{
>{\raggedright\arraybackslash}p{0.22\linewidth}
>{\raggedright\arraybackslash}p{0.54\linewidth}
>{\centering\arraybackslash}p{0.16\linewidth}
}
\hline
\textbf{Model} & \textbf{Main configuration} & \textbf{Parameters} \\
\hline
ANNO & 12 modes per direction; 144 spatial modes & 1,640,310 \\
ST-FNO & modes \((8,10,10)\) in \((y,x,t)\); width 8; 4 Fourier layers & 1,640,193 \\
POD-DeepPropNet & 144 POD modes; 8-step training rollout & 1,652,331 \\
\hline
\end{tabular}
\end{table}

ANNO is trained on 5,000 steady-state solution fields and uses no transient trajectories for network training. In contrast, ST-FNO and POD-DeepPropNet are trained on 96 complete transient trajectories, each containing 129 stored solution fields, corresponding to 12,384 transient solution fields in total. Other baseline settings follow Appendix~\ref{app:exp2} and are not repeated here.

\subsection{Evaluation Metrics and Quantitative Results}
\label{app:f5}

The pointwise absolute error, full-trajectory relative \(L_2\) error, and instantaneous relative \(L_2\) error follow the definitions in Appendix~\ref{app:exp2}. Table~\ref{tab:F4} summarizes the mean full-trajectory displacement errors on the 192 test trajectories.

\begin{table}[t]
\caption{Mean full-trajectory relative \(L_2\) error for the three dynamic excitation cases in Experiment~3.}
\label{tab:F4}
\centering
\small
\begin{tabular}{
>{\raggedright\arraybackslash}p{0.34\linewidth}
>{\centering\arraybackslash}p{0.18\linewidth}
>{\centering\arraybackslash}p{0.18\linewidth}
>{\centering\arraybackslash}p{0.20\linewidth}
}
\hline
\textbf{Dynamic case} & \textbf{ANNO} & \textbf{ST-FNO} & \textbf{POD-DeepPropNet} \\
\hline
Localized Pulse     & 0.3861\% & 29.1334\% & 281.2000\% \\
Harmonic Excitation & 0.3940\% & 33.6396\% & 134.5412\% \\
Frequency Sweep     & 0.3668\% & 27.2907\% & 133.7815\% \\
Overall             & 0.3823\% & 30.0212\% & 183.1742\% \\
\hline
\end{tabular}
\end{table}

Figure~\ref{fig:exp3} also compares the learned spatial modes with numerical eigenmodes and examines the resulting wave dynamics. For the mechanical-energy comparison, the total energy is defined as

\begin{equation}
E(t)
=
E_{\mathrm{kin}}(t)
+
E_{\mathrm{strain}}(t),
\label{eq:F7}
\end{equation}

where the kinetic energy is

\begin{equation}
E_{\mathrm{kin}}(t)
=
\frac{1}{2}\rho L_{\mathrm{ref}}^{2}
\sum_{i,j}
\dot{w}_{ij}^{2}(t)
\Delta x\Delta y,
\label{eq:F8}
\end{equation}

and the membrane strain energy is

\begin{equation}
E_{\mathrm{strain}}(t)
=
\frac{T}{2}
\sum_{i,j}
\left[
\left(
\frac{\partial w}{\partial x}
\right)_{ij}^{2}
+
\left(
\frac{\partial w}{\partial y}
\right)_{ij}^{2}
\right]
\Delta x\Delta y.
\label{eq:F9}
\end{equation}

For visualization, both the numerical solution and ANNO prediction use the maximum ground-truth mechanical energy of the corresponding trajectory as the common normalization reference,

\begin{equation}
\bar{E}(t)
=
\frac{E(t)}
{\max_t E_{\mathrm{GT}}(t)}.
\label{eq:F10}
\end{equation}

This common normalization allows the mechanical-energy evolution of the numerical solution and ANNO prediction to be compared directly.

\section{Supplementary Details for Experiment 4}
\label{app:exp4}

This appendix provides additional details on the physical model, dataset construction, and evaluation for the 2D battery cooling-plate problem in Section~\ref{sec:exp4}. The 2D implementation and diffusion dynamics follow Appendix~\ref{app:b5} and Appendix~\ref{app:b2_diffusion}, respectively, and are not rederived here.

\subsection{Problem Setup}
\label{app:g1}

Experiment~4 considers an equivalent 2D bottom cooling plate for a battery module. A \(6\times4\) array of cylindrical cells is placed above the plate, and each cell transfers heat to the plate through a local circular region. Depending on the cooling layout, the plate edges use either water-cooled Robin boundaries or adiabatic Neumann boundaries.

The steady-state temperature satisfies

\begin{equation}
-k\Delta T(x,y)=Q(x,y),
\label{eq:G1}
\end{equation}

where \(k\) is the effective thermal conductivity and \(Q(x,y)\) is the equivalent volumetric heat source. A water-cooled edge satisfies

\begin{equation}
k\frac{\partial T}{\partial n}
+
h(T-T_c)
=
0,
\label{eq:G2}
\end{equation}

where \(h\) is the convective heat-transfer coefficient and \(T_c\) is the coolant temperature. Adiabatic edges satisfy

\begin{equation}
\frac{\partial T}{\partial n}=0.
\label{eq:G3}
\end{equation}

The corresponding transient problem is

\begin{equation}
C_v\frac{\partial T}{\partial t}
-
k\Delta T
=
Q(x,y,t),
\label{eq:G4}
\end{equation}

where \(C_v=2.0\times10^{6}\) is the volumetric heat capacity, and the corresponding thermal diffusivity is \(D=k/C_v\). During transient operation, both the heat source and the cooling conditions may vary with time.

\subsection{Steady Dataset Construction}
\label{app:g2}

The cooling plate has dimensions \(0.18\times0.12\) m, thickness \(0.07\) m, and a \(72\times48\) spatial grid. Twenty-four cells are arranged in a \(6\times4\) layout. The total heat-generation power of each cell is mapped to its circular footprint such that

\begin{equation}
\sum_{i,j}Q_{ij}^{(m)}\Delta x\Delta y\,d
=
P_m,
\label{eq:G5}
\end{equation}

where \(P_m\) is the prescribed heat-generation power of the \(m\)th cell and \(d\) is the plate thickness.

Four source scenarios are considered: \textbf{Normal}, in which all cell powers are sampled from \(1\)-\(5\) W; \textbf{Single High}, in which one randomly selected cell is increased to \(8\)-\(15\) W; \textbf{Cluster High}, in which a local group of adjacent cells is assigned \(7\)-\(13\) W; and \textbf{Partially Inactive}, in which 3-8 randomly selected cells are set to zero power.

Three cooling topologies are used: two adjacent water-cooled edges, three water-cooled edges, and four water-cooled edges. For the first two topologies, rotational orientations are balanced so that cooling is not tied to a fixed coordinate direction. The main continuous parameters are summarized in Table~\ref{tab:G1}.

\begin{table}[t]
\caption{Steady-state dataset configuration for Experiment~4.}
\label{tab:G1}
\centering
\small
\begin{tabular}{
>{\raggedright\arraybackslash}p{0.43\linewidth}
>{\raggedright\arraybackslash}p{0.51\linewidth}
}
\hline
\textbf{Item} & \textbf{Setting} \\
\hline
Plate size & \(0.18\times0.12\) m \\
Plate thickness & \(0.07\) m \\
Grid & \(72\times48\) \\
Cell arrangement & \(6\times4\) \\
Cell pitch / radius & \(0.027\) m / \(0.0105\) m \\
Thermal conductivity & \(k\in[5,20]\), log-uniform \\
Coolant temperature & \(T_c\in[288.15,303.15]\) K \\
Base heat-transfer coefficient & \(h_{\mathrm{base}}\in[300,1500]\) \\
Edge multiplier & \(m_h\in[0.60,1.67]\) \\
Source scenarios & Normal / Single High / Cluster High / Partially Inactive \\
Cooling topologies & Two-edge / Three-edge / Four-edge cooling \\
Train / validation / test & 4,096 / 512 / 512 solution fields \\
\hline
\end{tabular}
\end{table}

\subsection{Dynamic Dataset Construction}
\label{app:g3}

The transient dataset uses the same plate geometry, source scenarios, cooling topologies, and material-parameter ranges. Five dynamic cases are introduced:

\begin{table}[t]
\caption{Dynamic operating conditions in Experiment~4.}
\label{tab:G2}
\centering
\small
\begin{tabular}{
>{\raggedright\arraybackslash}p{0.15\linewidth}
>{\raggedright\arraybackslash}p{0.85\linewidth}
}
\hline
\textbf{Dynamic case} & \textbf{Setting} \\
\hline
\textbf{Cold} & The initial plate temperature is uniformly set to \(T_{\mathrm{ref}}=298.15\) K and then evolves under the prescribed heat source and cooling conditions. \\
\textbf{Pulse} & The base heat source is temporarily increased during the trajectory. \\
\textbf{Periodic} & A periodic modulation is applied to the base heat source. \\
\textbf{Cooling} & The coolant temperature and heat-transfer coefficient vary continuously with time. \\
\textbf{Combined} & A temporary power pulse and a cooling-condition transition occur within the same trajectory. \\
\hline
\end{tabular}
\end{table}

For the \textbf{Pulse} case, the heat source is

\begin{equation}
Q(x,y,t)
=
Q_0(x,y)
\left[
1+r_p
I_{0.30<t/T_{\mathrm{final}}<0.55}
\right],
\label{eq:G6}
\end{equation}

where \(r_p\in[1.5,2.5]\). The active heat source is therefore \(2.5\)-\(3.5\) times its base level. For the \textbf{Periodic} case,

\begin{equation}
Q(x,y,t)
=
Q_0(x,y)
\left[
1+A_p\sin\left(
4\pi t/T_{\mathrm{final}}
\right)
\right],
\label{eq:G7}
\end{equation}

where \(A_p\in[0.20,0.50]\), giving two periods over each trajectory.

For the \textbf{Cooling} case, a normalized ramp \(r(t)\) remains zero over the first 30\% of the trajectory, increases linearly from 0 to 1 over 30\%--70\%, and remains one thereafter. The coolant temperature and heat-transfer coefficient evolve as

\begin{equation}
T_c(t)
=
T_{c,0}
+
\Delta T_c r(t),
\label{eq:G8}
\end{equation}
\begin{equation}
h(t)
=
h_0
\left[
1+(m_h-1)r(t)
\right],
\label{eq:G9}
\end{equation}

where \(\Delta T_c\in[-7,7]\) K and \(m_h\in[0.60,1.40]\). The \textbf{Combined} case applies the power pulse and cooling transition simultaneously.

Each trajectory uses a characteristic time determined from the slowest positive decay rate of its current thermal diffusion operator. Let \(\mu_1\) denote the smallest positive decay rate of the corresponding semi-discrete operator. We define

\begin{equation}
\tau
=
\frac{1}{\mu_1},
\label{eq:G10}
\end{equation}

and set

\begin{equation}
T_{\mathrm{final}}
=
3\tau,
\qquad
\Delta t
=
\frac{3\tau}{128}.
\label{eq:G11}
\end{equation}

For cases with time-varying cooling conditions, the characteristic times of the initial and final cooling states are both evaluated, and the slower time scale is used. Each trajectory therefore contains 128 time intervals and 129 stored solution fields.

The dataset is stratified over dynamic case, cooling topology, cooling orientation, and source scenario. Their Cartesian product gives

\begin{equation}
5\times3\times4\times4
=
240
\end{equation}

strata. Each stratum is repeated \(4/1/2\) times for training, validation, and testing, respectively, giving 960/240/480 complete trajectories.

For the non-cold-start cases, the initial temperature is the steady-state solution under the initial heat source and cooling conditions. In the Cold case, the plate starts uniformly at \(T_{\mathrm{ref}}\).

\subsection{Reuse of the Steady-State Model}
\label{app:g4}

The same frozen ANNO2D learned from the steady-state dataset is reused for all transient cases. At each time interval, the current effective source and boundary conditions are passed through the frozen model to obtain the current spatial modes, eigenvalues, and instantaneous steady-state modal coefficients. The transient modal state is then advanced using the analytical diffusion recurrence described in Appendix~\ref{app:b2_diffusion}.

For time-varying cooling conditions, \(h(t)\) changes the homogeneous Robin boundary operator. The frozen model is therefore reevaluated at the current boundary parameters to obtain the corresponding boundary-conditioned modes and eigenvalues at each interval, within the steady-state parameter range used for training.

\subsection{Baselines and Evaluation}
\label{app:g5}

The steady-state and transient comparison models are summarized separately in Tables~\ref{tab:G3} and~\ref{tab:G4}. The steady-state baselines use the same data splits and input variables as ANNO, while the transient baselines are trained directly on complete temperature trajectories.

\begin{table}[t]
\caption{Steady-state model configuration for Experiment~4.}
\label{tab:G3}
\centering
\small
\begin{tabular}{
>{\raggedright\arraybackslash}p{0.18\linewidth}
>{\raggedright\arraybackslash}p{0.62\linewidth}
>{\centering\arraybackslash}p{0.16\linewidth}
}
\hline
\textbf{Model} & \textbf{Main configuration} & \textbf{Parameters} \\
\hline
ANNO & 12 modes per direction; 144 spatial modes; hidden dimension 96 & 1,640,310 \\
FNO & 2D FNO with parameter-matched configuration & 1,672,707 \\
DeepONet & 2D DeepONet with parameter-matched configuration & 1,638,369 \\
\hline
\end{tabular}
\end{table}

All three steady-state models are trained on the same 4,096 training fields and evaluated on the same 512 test fields. Their parameter budgets are closely matched.

\begin{table}[t]
\caption{Transient model configuration for Experiment~4.}
\label{tab:G4}
\centering
\small
\begin{tabular}{
>{\raggedright\arraybackslash}p{0.18\linewidth}
>{\raggedright\arraybackslash}p{0.62\linewidth}
>{\centering\arraybackslash}p{0.16\linewidth}
}
\hline
\textbf{Model} & \textbf{Main configuration} & \textbf{Parameters} \\
\hline
ANNO & Frozen steady-state ANNO; analytical diffusion recurrence & 1,640,310 \\
ST-FNO & modes \((8,10,10)\) in \((y,x,t)\); width 8; 4 Fourier layers & 1,640,185 \\
POD-DeepPropNet & 144 POD modes; 8-step training rollout & 1,657,226 \\
\hline
\end{tabular}
\end{table}

For transient prediction, ST-FNO and POD-DeepPropNet are trained on 960 complete trajectories with 129 stored solution fields per trajectory, corresponding to 123,840 transient solution fields. ANNO instead reuses the model trained on 4,096 steady-state solution fields and uses no transient trajectories for network training. ST-FNO and POD-DeepPropNet use closely matched parameter budgets of 1,640,185 and 1,657,226 parameters, respectively.

The full-trajectory relative \(L_2\) error is computed as in the preceding experiments. Table~\ref{tab:G5} reports the mean errors over the 480 formal test trajectories.

\begin{table}[t]
\caption{Mean full-trajectory relative \(L_2\) error in Experiment~4.}
\label{tab:G5}
\centering
\small
\begin{tabular}{
>{\raggedright\arraybackslash}p{0.27\linewidth}
>{\centering\arraybackslash}p{0.20\linewidth}
>{\centering\arraybackslash}p{0.20\linewidth}
>{\centering\arraybackslash}p{0.23\linewidth}
}
\hline
\textbf{Dynamic case} & \textbf{ANNO} & \textbf{ST-FNO} & \textbf{POD-DeepPropNet} \\
\hline
Cold & \(0.8096\%\) & \(15.1972\%\) & \(41.5843\%\) \\
Pulse & \(0.8075\%\) & \(5.8344\%\) & \(13.2972\%\) \\
Periodic & \(0.6492\%\) & \(5.6788\%\) & \(11.0621\%\) \\
Cooling & \(0.7386\%\) & \(7.7775\%\) & \(20.2261\%\) \\
Combined & \(0.9197\%\) & \(7.9758\%\) & \(22.1755\%\) \\
\hline
Overall & \(0.7849\%\) & \(8.4927\%\) & \(21.6690\%\) \\
\hline
\end{tabular}
\end{table}

For time-resolved evaluation, the instantaneous relative \(L_2\) error is computed over the spatial field at each saved time. The center curve reports the median over the 480 test trajectories, and the shaded region denotes the 25th--75th percentile interval.

\section{Supplementary Details for Experiment 5}
\label{app:exp5}

This appendix provides additional details on the physical model, dataset construction, ANNO configuration, and evaluation for the 3D battery thermal problem in Section~\ref{sec:exp5}. The spatial representation follows the tensor-product extension of ANNO, while the transient modal evolution follows the diffusion dynamics in Appendix~\ref{app:b2_diffusion}.

\subsection{Problem Setup}
\label{app:exp5_setup}

Experiment~5 considers a three-dimensional battery module consisting of six cells arranged in a $3\times2\times1$ layout. Each cell has dimensions $0.027\times0.148\times0.092$ m, giving a total computational domain of
\begin{equation}
\Omega=[0,0.081]\times[0,0.296]\times[0,0.092]\ \mathrm{m}^3.
\label{eq:exp5_domain}
\end{equation}

The module is modeled using anisotropic heat conduction, with thermal conductivity tensor
\begin{equation}
\mathbf{K}
=
\operatorname{diag}(k_x,k_y,k_z),
\label{eq:exp5_conductivity_tensor}
\end{equation}
where
\begin{equation}
(k_x,k_y,k_z)
=
(2.56,7.93,7.80)
\ \mathrm{W/(m\cdot K)}.
\label{eq:exp5_conductivity_values}
\end{equation}
The volumetric heat capacity is $C_v=2.47\times10^6\ \mathrm{J/(m^3\cdot K)}$. The steady-state and transient governing equations are given in Eqs.~\ref{eq:thermal3d_steady} and~\ref{eq:thermal3d_dynamic}.

The bottom surface is adiabatic, while the remaining five surfaces satisfy convective Robin boundary conditions,
\begin{equation}
\mathbf{n}\cdot\mathbf{K}\nabla T
+
h_f(t)(T-T_c)=0,
\label{eq:exp5_robin_bc}
\end{equation}
where $h_f(t)$ is the heat-transfer coefficient of the corresponding surface and $T_c=20\,^\circ\mathrm{C}$ is the fixed ambient temperature. The bottom surface satisfies
\begin{equation}
\mathbf{n}\cdot\mathbf{K}\nabla T=0.
\label{eq:exp5_adiabatic_bc}
\end{equation}

A constant analytical lifting function is used to remove the ambient-temperature contribution. Defining the temperature rise as $\theta=T-T_c$, the convective boundary conditions become homogeneous Robin conditions,
\begin{equation}
\mathbf{n}\cdot\mathbf{K}\nabla\theta
+
h_f(t)\theta=0.
\label{eq:exp5_homogeneous_bc}
\end{equation}

The computational domain is discretized on a $24\times54\times32$ cell-centered grid, containing 41,472 spatial points. Each of the six battery cells corresponds to an independent volumetric heat-source region.

\subsection{Steady Dataset Construction}
\label{app:exp5_steady}

The steady-state dataset is generated using a three-dimensional Poisson solver. Each sample contains independently sampled cell-wise heat generation and convective boundary parameters.

The base volumetric heat source is sampled as
\begin{equation}
Q_0\sim\mathcal{U}(5\times10^3,1.5\times10^4)
\ \mathrm{W/m^3},
\label{eq:exp5_steady_source}
\end{equation}
and the source of each cell is defined by
\begin{equation}
Q_m=Q_0\xi_m,
\qquad
\xi_m\sim\mathcal{U}(0.9,1.1),
\quad m=1,\ldots,6.
\label{eq:exp5_cell_source}
\end{equation}

The heat-transfer coefficients of the five convective surfaces are independently sampled from
\begin{equation}
h_f\sim\mathcal{U}(5,25)
\ \mathrm{W/(m^2\cdot K)},
\label{eq:exp5_steady_cooling}
\end{equation}
while the bottom surface remains adiabatic.

The steady-state dataset contains 1,024 training fields, 128 validation fields, and 128 test fields, generated using independent random seeds. The main physical and dataset parameters are summarized in Table~\ref{tab:exp5_steady_config}.

\begin{table}[t]
\caption{Steady-state dataset configuration for Experiment~5.}
\label{tab:exp5_steady_config}
\centering
\small
\begin{tabular}{
>{\raggedright\arraybackslash}p{0.43\linewidth}
>{\raggedright\arraybackslash}p{0.51\linewidth}
}
\hline
\textbf{Item} & \textbf{Setting} \\
\hline
Module size & $0.081\times0.296\times0.092$ m \\
Cell arrangement & $3\times2\times1$ \\
Grid & $24\times54\times32$ \\
Thermal conductivity & $(2.56,7.93,7.80)$ W/(m K) \\
Volumetric heat capacity & $2.47\times10^6$ J/(m$^3$ K) \\
Ambient temperature & $20\,^\circ$C \\
Base heat source & $Q_0\in[5\times10^3,1.5\times10^4]$ W/m$^3$ \\
Cell-source multiplier & $\xi_m\in[0.9,1.1]$ \\
Heat-transfer coefficient & $h_f\in[5,25]$ W/(m$^2$ K) \\
Boundary conditions & Five Robin faces; bottom adiabatic \\
Train / validation / test & 1,024 / 128 / 128 solution fields \\
\hline
\end{tabular}
\end{table}

\subsection{Dynamic Dataset Construction}
\label{app:exp5_dynamic}

The transient dataset uses the same geometry, material properties, and spatial discretization as the steady-state dataset. Six dynamic cases are introduced, covering variations in cell-wise heat generation and cooling conditions, as summarized in Table~\ref{tab:exp5_dynamic_cases}.

\begin{table}[t]
\caption{Dynamic operating conditions in Experiment~5.}
\label{tab:exp5_dynamic_cases}
\centering
\small
\begin{tabular}{
>{\raggedright\arraybackslash}p{0.25\linewidth}
>{\raggedright\arraybackslash}p{0.69\linewidth}
}
\hline
\textbf{Dynamic case} & \textbf{Setting} \\
\hline
\textbf{Uniform} & Constant and uniform heat generation across all six cells. \\
\textbf{Pulse} & A temporary increase in the heat-generation rate of all cells. \\
\textbf{Periodic} & Sinusoidal modulation of the heat-generation rate. \\
\textbf{Cell Imbalance} & One randomly selected cell generates 20\% more heat than the others. \\
\textbf{Cooling} & Time-varying heat-transfer coefficients on the five convective surfaces. \\
\textbf{Combined} & A temporary power pulse, cell-wise heat-generation imbalance, and changing cooling conditions within the same trajectory. \\
\hline
\end{tabular}
\end{table}

Each trajectory has a total duration of $T_{\mathrm{final}}=1800$ s and contains 129 stored solution fields, corresponding to 128 equal time intervals. The transient reference solutions are generated using a three-dimensional diffusion solver with four numerical substeps per stored time interval.

For each trajectory, the base volumetric heat source is sampled from
\begin{equation}
Q_0\sim\mathcal{U}(5\times10^3,1.2\times10^4)
\ \mathrm{W/m^3}.
\label{eq:exp5_dynamic_source}
\end{equation}

For the \textbf{Uniform} case, all six cells maintain the same constant heat source $Q_0$. For the \textbf{Pulse} case,
\begin{equation}
Q_m(t)=Q_0
\left[
1+0.7I_{[0.30,0.58]}(t/T_{\mathrm{final}})
\right],
\label{eq:exp5_pulse_source}
\end{equation}
where $I$ denotes the interval indicator function. The heat source is therefore increased by 70\% during the prescribed interval.

For the \textbf{Periodic} case, the heat source is
\begin{equation}
Q_m(t)=Q_0
\left[
1+0.35\sin\left(
6\pi t/T_{\mathrm{final}}
\right)
\right],
\label{eq:H12}
\end{equation}
corresponding to three periods over the full trajectory.

For the \textbf{Cell Imbalance} case, one cell is randomly selected and assigned a heat-generation rate of $1.2Q_0$, while the remaining cells retain $Q_0$.

For the \textbf{Cooling} case, the five convective heat-transfer coefficients vary according to
\begin{equation}
h_f(t)=h_{f,0}
\left[
1+(\gamma_f-1)r(t)
\right],
\label{eq:H13}
\end{equation}
where $\gamma_f\sim\mathcal{U}(0.6,1.4)$ independently for each convective surface, and
\begin{equation}
r(t)=
\operatorname{clip}
\left(
\frac{t/T_{\mathrm{final}}-0.30}{0.35},
0,1
\right).
\label{eq:H14}
\end{equation}
The cooling transition therefore begins at 30\% of the trajectory and finishes at 65\%. The bottom surface remains adiabatic throughout.

The \textbf{Combined} case applies the power pulse, a 20\% increase in heat generation for one randomly selected cell, and the cooling transition within the same trajectory.

Each of the six dynamic cases contains 24 independently generated trajectories, giving 144 complete trajectories and 18,576 stored solution fields. These trajectories are used exclusively for evaluation and are not used to train or update ANNO.

\subsection{ANNO Configuration and Training}
\label{app:exp5_training}

The three-dimensional ANNO uses tensor-product spatial modes constructed from three one-dimensional mode networks. The spatial basis is represented as
\begin{equation}
\widehat{\phi}_{ijk}(x,y,z)
=
\widehat{\phi}^{x}_i(x)
\widehat{\phi}^{y}_j(y)
\widehat{\phi}^{z}_k(z).
\label{eq:H15}
\end{equation}

Each coordinate direction retains six learned modes, giving $6^3=216$ three-dimensional tensor-product modes. The steady-state temperature rise is reconstructed as
\begin{equation}
\widehat{\theta}(x,y,z)
=
\sum_{i=1}^{6}
\sum_{j=1}^{6}
\sum_{k=1}^{6}
\widehat{a}_{ijk}
\widehat{\phi}^{x}_i(x)
\widehat{\phi}^{y}_j(y)
\widehat{\phi}^{z}_k(z).
\label{eq:H16}
\end{equation}

\begin{table}[t]
\caption{ANNO configuration for Experiment~5.}
\label{tab:H3}
\centering
\small
\begin{tabular}{
>{\raggedright\arraybackslash}p{0.48\linewidth}
>{\raggedright\arraybackslash}p{0.46\linewidth}
}
\hline
\textbf{Item} & \textbf{Setting} \\
\hline
Modes per direction & 6 \\
Total spatial modes & 216 \\
Boundary encoder hidden dimension & 96 \\
Coefficient network width & 640 \\
Optimizer & AdamW \\
Initial learning rate & $3\times10^{-4}$ \\
Weight decay & $10^{-5}$ \\
Training batch size & 4 \\
Validation batch size & 8 \\
Maximum epochs & 2,000 \\
Early-stopping patience & 80 \\
Learning-rate schedule & Cosine annealing \\
\hline
\end{tabular}
\end{table}

\subsection{Reuse of the Steady-State Model}
\label{app:exp5_reuse}

The frozen ANNO3D is reused for all six transient cases. At each time interval, the midpoint heat source and boundary parameters are passed through the model to obtain the current spatial modes, eigenvalues, and instantaneous steady-state modal coefficients.

For a tensor-product mode, the corresponding diffusion eigenvalue is
\begin{equation}
\mu_{ijk}
=
k_x\lambda_i^x
+
k_y\lambda_j^y
+
k_z\lambda_k^z.
\label{eq:H17}
\end{equation}

The dynamic modal coefficients are advanced according to
\begin{equation}
\begin{aligned}
a^D_{ijk,n+1}
={}&
e^{-\mu_{ijk}\Delta t/C_v}
a^D_{ijk,n}
\\
&+
\left(
1-e^{-\mu_{ijk}\Delta t/C_v}
\right)
a^P_{ijk,n+\frac12},
\end{aligned}
\label{eq:H18}
\end{equation}
where $a^P_{ijk,n+\frac12}$ denotes the predicted instantaneous steady-state modal coefficient at the midpoint of the interval.

\subsection{Evaluation}
\label{app:exp5_evaluation}

All thermal relative $L_2$ errors are computed on the temperature-rise field $\theta=T-T_c$, rather than the absolute temperature field.

The full-trajectory relative $L_2$ error is defined as
\begin{equation}
\epsilon_{\mathrm{traj}}
=
\frac{
\left(
\sum_{n=1}^{N_t-1}
\|\widehat{\theta}_n-\theta_n\|_2^2
\right)^{1/2}
}{
\left(
\sum_{n=1}^{N_t-1}
\|\theta_n\|_2^2
\right)^{1/2}
}.
\label{eq:H19}
\end{equation}

The supplied initial field is excluded from this metric, and the error is evaluated over all subsequent saved time points.

For time-resolved evaluation, the instantaneous spatial relative $L_2$ error is
\begin{equation}
\epsilon(t_n)
=
\frac{
\|\widehat{\theta}_n-\theta_n\|_2
}{
\|\theta_n\|_2
}.
\label{eq:H20}
\end{equation}

The time-resolved curve in Fig.~\ref{fig:exp5}(d) reports the median over the 144 test trajectories, with the shaded region denoting the 25th--75th percentile interval. The relatively large early-time relative errors mainly result from the small temperature-rise magnitude.

\section{Supplementary Details for Experiment 6}
\label{app:exp6}

This appendix provides additional details for the component ablations and the learned-versus-numerical modal study in Experiment~6. All experiments use the 2D thermal setting and datasets of Experiment~4. Unless otherwise stated, only the component under study is modified, while the remaining architecture and training procedure are kept unchanged.

\subsection{Removing Analytical Lifting}
\label{app:h1}

Full ANNO separates the nonhomogeneous boundary contribution through the Analytical Lifting Module,
\begin{equation}
u=\ell+v,
\label{eq:H1}
\end{equation}
and reconstructs only the homogeneous residual \(v\). In \textbf{No Lift.}, this decomposition is removed and the modal reconstruction directly predicts the complete solution,
\begin{equation}
\hat{u}(x,y)
=
\sum_{i=1}^{K}
\sum_{j=1}^{K}
\hat{a}_{ij}
\hat{\phi}^{x}_{i}(x)
\hat{\phi}^{y}_{j}(y).
\label{eq:H2}
\end{equation}

Because the nonhomogeneous boundary contribution no longer enters explicitly through \(\ell\), the Learnable Coefficient Network additionally receives the normalized boundary parameters on all four edges. The ground-truth lifting is not used as a model input and is retained only for common residual-error evaluation.

\subsection{Replacing Trigonometric Modes with an MLP}
\label{app:h2}

ANNO represents each one-dimensional spatial mode using the boundary-conditioned trigonometric form
\begin{equation}
\hat{\phi}_k(x)
=
\hat{A}_k\cos(\hat{\omega}_k x)
+
\hat{B}_k\sin(\hat{\omega}_k x).
\label{eq:H3}
\end{equation}

In \textbf{MLP Basis}, only this representation is replaced by a coordinate MLP,
\begin{equation}
\hat{\phi}_k(x)
=
\mathrm{MLP}_k(x,\mathbf{b}_{\mathrm{bc}}),
\label{eq:H4}
\end{equation}
where \(\mathbf{b}_{\mathrm{bc}}\) denotes the encoded homogeneous boundary information. The lifting, modal projection, coefficient prediction, and reconstruction procedures remain unchanged. The resulting MLP modes use the same discrete normalization, spatial operator, and Rayleigh-quotient eigenvalue evaluation as the full model.

\subsection{Removing the Frequency-Band Strategy}
\label{app:h3}

Full ANNO assigns different ordered frequency intervals to successive learned modes. In \textbf{No Freq.}, the trigonometric representation and boundary conditioning are retained, but all modes share the same frequency range,
\begin{equation}
\widehat{\omega}_k \in [0,K\pi],
\qquad k=0,\ldots,K-1.
\label{eq:no_frequency_band}
\end{equation}

This ablation therefore removes only the mode-specific frequency partition.

\subsection{Removing the Eigenstructure Constraint}
\label{app:h4}

The full ANNO objective is
\begin{equation}
\mathcal{L}
=
\mathcal{L}_{\mathrm{data}}
+
\lambda_{\mathrm{eig}}
\mathcal{L}_{\mathrm{eig}},
\label{eq:H6}
\end{equation}
where the final eigenstructure weight is \(\lambda_{\mathrm{eig}}=0.1\). The eigenstructure loss combines uniformly weighted and coefficient-weighted terms,
\begin{equation}
\mathcal{L}_{\mathrm{eig}}
=
(1-\eta)\mathcal{L}_{\mathrm{eig}}^{\mathrm{uniform}}
+
\eta\mathcal{L}_{\mathrm{eig}}^{\mathrm{weighted}},
\label{eq:H7}
\end{equation}
with \(\eta=0.8\) in the final training stage.

In \textbf{Data Loss}, the eigenstructure constraint is removed by setting \(\lambda_{\mathrm{eig}}=0\),
\begin{equation}
\mathcal{L}
=
\mathcal{L}_{\mathrm{data}}.
\label{eq:H8}
\end{equation}

The full model follows the staged training schedule described in Appendix~\ref{app:c3}, whereas Data Loss uses only the data objective throughout training.

\subsection{Learned and Numerical Modal Components}
\label{app:h5}

To further separate the roles of the spatial modes and modal coefficients, we construct a \(2\times2\) comparison in which the source of each component is varied independently. Spatial modes are either obtained from the Learnable Mode Network or computed numerically from the discretized spatial operator. Modal coefficients are either predicted by the Learnable Coefficient Network or obtained by directly solving the projected steady-state modal system. The four configurations are summarized in Table~\ref{tab:H1}.

\begin{table}[t]
\caption{Mode--coefficient configurations in Experiment~6.}
\label{tab:H1}
\centering
\small
\begin{tabular}{
>{\raggedright\arraybackslash}p{0.32\linewidth}
>{\centering\arraybackslash}p{0.28\linewidth}
>{\centering\arraybackslash}p{0.30\linewidth}
}
\hline
\textbf{Configuration} & \textbf{Spatial modes} & \textbf{Modal coefficients} \\
\hline
Learned / Learned & Learned & Learned \\
Numerical / Learned & Numerical & Learned \\
Learned / Analytical & Learned & Analytical \\
Numerical / Analytical & Numerical & Analytical \\
\hline
\end{tabular}
\end{table}

For the numerical-mode configurations, the first \(K\) eigenpairs are computed from the same cell-centered finite-volume spatial operator used by ANNO. The numerical modes use the same discrete normalization, modal projection, tensor-product construction, and reconstruction conventions as the learned modes. This isolates the effect of replacing the Learnable Mode Network with a per-sample numerical eigensolve.

For the analytical-coefficient configurations, the modal coefficients are obtained from
\begin{equation}
\mathbf{K}_{\phi}\mathbf{a}
=
\mathbf{q}_{\phi},
\label{eq:H9}
\end{equation}
where \(\mathbf{q}_{\phi}\) denotes the projected effective source and \(\mathbf{K}_{\phi}\) is the spatial operator represented in the selected modal space. The corresponding coefficient vector is obtained by directly solving Eq.~\ref{eq:H9}. In the learned-coefficient configurations, the same Learnable Coefficient Network used by ANNO predicts the modal coefficients.

The \textbf{Learned / Learned} configuration is the full ANNO model. In \textbf{Numerical / Learned}, the learned modes are replaced by numerical eigenmodes and a new Learnable Coefficient Network is trained using the same steady-state training data. In \textbf{Learned / Analytical}, the spatial modes are learned while the coefficients are obtained analytically; the mode-related networks are trained from scratch under the same eigenstructure-constrained objective. The \textbf{Numerical / Analytical} configuration uses numerical eigenmodes together with the analytical modal solve and contains no learned mode or coefficient predictor.

All four configurations are first evaluated on the same 512 steady-state test samples. They are then reused for the 480 transient trajectories from Experiment~4 using the same analytical diffusion recurrence. Thus, the transient comparison changes only the source of the spatial modes and instantaneous steady-state coefficients, while the time-evolution rule and reconstruction remain unchanged.

\subsection{Evaluation and Quantitative Results}
\label{app:h6}

For the component ablations, we report the steady-state relative \(L_2\) error and full-trajectory relative \(L_2\) error using the same definitions as in the preceding experiments. The learned-versus-numerical study further compares the four mode--coefficient configurations in Table~\ref{tab:H2} in terms of steady-state accuracy, transient accuracy, and single-step computation time.

For modal diagnostics, each candidate mode set is aligned with the numerical reference using the discrete modal overlap. The corresponding permutation and sign correction are then applied before comparing eigenvalues and modal coefficients. Computation time is reported per time step and includes modal construction, coefficient evaluation, and reconstruction. Learned modes are obtained through a forward pass of the Learnable Mode Network, whereas numerical modes require a per-sample eigensolve.

\begin{table}[t]
\caption{Median steady-state error, full-trajectory error, and single-step computation time for the four mode--coefficient configurations.}
\label{tab:H2}
\centering
\small
\begin{tabular}{
>{\raggedright\arraybackslash}p{0.21\linewidth}
>{\centering\arraybackslash}p{0.20\linewidth}
>{\centering\arraybackslash}p{0.24\linewidth}
>{\centering\arraybackslash}p{0.22\linewidth}
}
\hline
\textbf{Configuration} & \textbf{Median steady error} & \textbf{Median trajectory error} & \textbf{Median time per step} \\
\hline
Learned / Learned & \(0.3915\%\) & \(0.6433\%\) & \(0.513\) ms \\
Numerical / Learned & \(0.6528\%\) & \(0.9348\%\) & \(1.594\) ms \\
Learned / Analytical & \(0.3470\%\) & \(0.7305\%\) & \(0.564\) ms \\
Numerical / Analytical & \(0.6507\%\) & \(0.9219\%\) & \(1.685\) ms \\
\hline
\end{tabular}
\end{table}

In terms of transient accuracy, the learned-mode configurations achieve lower full-trajectory errors than the corresponding numerical-mode configurations. Although some differences exist across the four combinations, the results show that the Learnable Mode Network can achieve competitive prediction accuracy without requiring a per-sample numerical eigensolve. Under the current discretization and finite-mode truncation, the final prediction error is jointly affected by spatial discretization, modal truncation, projection, and reconstruction, so numerical modes do not necessarily yield the lowest end-to-end error.

In terms of computational efficiency, the learned-mode configurations have substantially lower single-step computation time. Numerical-mode approaches require a new eigensolve for each input sample, whereas the Learnable Mode Network obtains the spatial modes through a single forward pass. ANNO therefore replaces repeated numerical mode construction with reusable network inference and significantly reduces the single-step computational cost.

\section{Reference Numerical Solvers and Numerical Verification}
\label{app:i}

\subsection{Reference Numerical Solver Configurations}
\label{app:i1}

All steady-state and transient ground-truth (GT) solutions are generated using independent numerical solvers. The spatial discretization employs a cell-centered finite-volume method (FVM) on uniform grids. Interior face fluxes are approximated using centered differences, while Dirichlet, Neumann, and Robin boundary conditions are imposed through half-cell boundary elimination. The configurations of the reference solvers are summarized in Table~\ref{tab:I1}.

\begin{table}[t]
\caption{Configurations of the reference numerical solvers.}
\label{tab:I1}
\centering
\small
\begin{tabular}{
>{\raggedright\arraybackslash}p{0.12\linewidth}
>{\centering\arraybackslash}p{0.22\linewidth}
>{\centering\arraybackslash}p{0.28\linewidth}
>{\centering\arraybackslash}p{0.28\linewidth}
}
\hline
\textbf{Problem} & \textbf{Spatial discretization} & \textbf{Time integration} & \textbf{Linear solver} \\
\hline
1D Poisson & Cell-centered FVM & -- & Sparse direct \\
1D Diffusion & Cell-centered FVM & Backward Euler & Sparse direct \\
2D Poisson & Cell-centered FVM & -- & Sparse direct \\
2D Wave & Cell-centered FVM & Newmark ($\beta=1/4$, $\gamma=1/2$) & Sparse LU \\
2D Thermal & Cell-centered FVM & Backward Euler & Sparse LU \\
3D Poisson & Separable FVM & -- & Tensor-product eigensolver \\
3D Thermal & Separable FVM & Backward Euler & Tensor-product eigensolver \\
\hline
\end{tabular}
\end{table}

For diffusion equations, temporal integration uses the implicit backward Euler scheme,
\begin{equation}
\left(\mathbf{M}+\Delta t\mathbf{K}_{n+1}\right)
\mathbf{u}_{n+1}
=
\mathbf{M}\mathbf{u}_n
+
\Delta t\mathbf{F}_{n+1},
\label{eq:I1}
\end{equation}
where $\mathbf{M}$ is the discrete mass matrix and $\mathbf{K}_{n+1}$ is the spatial stiffness matrix at the current time step. For fixed boundary operators, the matrix factorization is reused throughout the trajectory. For time-varying Robin boundary operators, the stiffness matrix and its factorization are updated at each time step.

The two-dimensional wave solver employs the Newmark average-acceleration method with $\beta=1/4$ and $\gamma=1/2$. The three-dimensional solvers use separable finite-volume operators, with one-dimensional tridiagonal eigendecompositions and tensor-product transforms. The three-dimensional eigenbasis is cached and reused whenever the discrete boundary operator remains unchanged.

All numerical computations use double-precision floating-point arithmetic, while the three-dimensional transient solver stores its output trajectories in single precision. Linear-system accuracy is monitored using the normalized algebraic residual
\begin{equation}
r_{\mathrm{alg}}
=
\frac{
\|\mathbf{A}\mathbf{u}-\mathbf{b}\|_2
}{
\max\left(\|\mathbf{b}\|_2,10^{-14}\right)
}.
\label{eq:I2}
\end{equation}

\subsection{Solver Accuracy and Convergence Verification}
\label{app:i2}

We verify the reference numerical solvers using the method of manufactured solutions (MMS). Spatial and temporal convergence tests are conducted for one-, two-, and three-dimensional Poisson and diffusion solvers, together with the two-dimensional wave solver.

For problems with known analytical solutions, the spatial grid or time step is progressively refined. Convergence orders are obtained by least-squares fitting of the relative $L_2$ errors over four discretization levels:
\begin{equation}
\log E_i = c+p\log h_i,
\label{eq:I3}
\end{equation}
where $E_i$ is the relative $L_2$ error, $h_i$ denotes the spatial grid spacing or time-step size, and $p$ is the fitted convergence order.

The expected spatial convergence order of the centered finite-volume discretization is two. The backward Euler method has first-order temporal accuracy, while the Newmark average-acceleration method has second-order temporal accuracy.

\begin{table}[t]
\caption{Four-point fitted convergence orders and maximum algebraic residuals of the reference numerical solvers.}
\label{tab:I2}
\centering
\small
\begin{tabular}{
>{\raggedright\arraybackslash}p{0.20\linewidth}
>{\centering\arraybackslash}p{0.21\linewidth}
>{\centering\arraybackslash}p{0.21\linewidth}
>{\centering\arraybackslash}p{0.28\linewidth}
}
\hline
\textbf{Solver} & \textbf{Spatial order} & \textbf{Temporal order} & \textbf{Max. algebraic residual} \\
\hline
1D Poisson & 2.0007 & -- & $8.37\times10^{-16}$ \\
1D Diffusion & 1.9578 & 1.0050 & $3.32\times10^{-14}$ \\
2D Poisson & 2.0035 & -- & $1.20\times10^{-13}$ \\
2D Diffusion & 1.9962 & 1.0187 & $1.59\times10^{-14}$ \\
2D Wave & 1.9978 & 2.0001 & $1.13\times10^{-9}$ \\
3D Poisson & 2.0141 & -- & $1.59\times10^{-13}$ \\
3D Diffusion & 2.0125 & 1.0479 & $4.43\times10^{-14}$ \\
\hline
\end{tabular}
\end{table}

Table~\ref{tab:I2} shows that the reference solvers recover the expected spatial and temporal convergence behavior. The fitted spatial orders range from 1.9578 to 2.0141. The temporal orders of the backward Euler solvers range from 1.0050 to 1.0479, while the Newmark solver achieves a temporal order of 2.0001. All 11 fitted convergence tests have coefficients of determination $R^2>0.9996$.

The maximum normalized algebraic residual across all tests is $1.13\times10^{-9}$, below the prescribed verification threshold of $10^{-7}$.

Additional physical-consistency tests examine the preservation of known physical states under specific boundary and loading conditions. These include constant solutions under Robin boundaries, constant-field preservation under insulated boundaries, energy balance under uniform sources, and preservation of a free constant mode in the two-dimensional wave equation. The results are summarized in Table~\ref{tab:I3}.

\begin{table}[t]
\caption{Maximum absolute errors in the physical-consistency tests.}
\label{tab:I3}
\centering
\small
\begin{tabular}{
>{\raggedright\arraybackslash}p{0.41\linewidth}
>{\centering\arraybackslash}p{0.28\linewidth}
>{\centering\arraybackslash}p{0.23\linewidth}
}
\hline
\textbf{Verification test} & \textbf{Solver} & \textbf{Max. absolute error} \\
\hline
Constant Robin solution
& 1D Poisson & $4.44\times10^{-15}$ \\
& 2D Poisson & $2.23\times10^{-13}$ \\
& 3D Poisson & $0$ \\
\hline
Insulated constant preservation
& 1D Diffusion & $7.99\times10^{-15}$ \\
& 2D Diffusion & $2.75\times10^{-14}$ \\
& 3D Diffusion & $0$ \\
\hline
Uniform-source energy balance
& 1D Diffusion & $1.02\times10^{-14}$ \\
& 2D Diffusion & $2.75\times10^{-14}$ \\
& 3D Diffusion & $0$ \\
\hline
Free constant-mode preservation
& 2D Wave & $1.19\times10^{-13}$ \\
\hline
\end{tabular}
\end{table}

The constant Robin tests verify that the Poisson solvers reproduce spatially uniform solutions satisfying the prescribed mixed boundary conditions. The insulated constant-field tests examine the preservation of uniform initial states under zero forcing and zero-flux boundaries. The uniform-source tests verify the temperature increase predicted by the global energy balance. The wave test examines the preservation of a constant displacement under zero external forcing and zero initial velocity.

The three-dimensional solvers report zero error in the three corresponding physical-consistency tests. These results concern discrete physical invariants rather than general three-dimensional solution errors.

For the constant Robin test, the three-dimensional solver uses $T-T_{\infty}$ as the unknown. Under zero forcing and a uniform equilibrium temperature equal to $T_{\infty}$, the residual solution vanishes and the constant temperature is recovered after adding back $T_{\infty}$.

For insulated zero-source evolution, the constant field corresponds to the zero-eigenvalue mode of the discrete diffusion operator and remains unchanged. Under insulated boundaries and uniform heating, the solution remains spatially uniform and satisfies
\begin{equation}
T(t)=T_0+\frac{Q}{C_v}t.
\label{eq:I4}
\end{equation}
The backward Euler method exactly advances this linear-in-time response.

The separable three-dimensional solver preserves these constant-mode states, yielding zero recorded error at the employed numerical and output precision. The one- and two-dimensional sparse matrix solvers exhibit residual errors on the order of $10^{-14}$~$10^{-13}$, consistent with floating-point roundoff.

These invariant tests do not imply zero numerical error for general three-dimensional problems. General three-dimensional accuracy is evaluated independently by the manufactured-solution tests in Table~\ref{tab:I2}. The fitted spatial orders are 2.0141 and 2.0125 for 3D Poisson and 3D Diffusion, respectively, while the temporal order of 3D Diffusion is 1.0479. Their corresponding coefficients of determination are 0.999987, 0.999988, and 0.999646.

Across all ten physical-consistency tests, the maximum absolute error is $2.23\times10^{-13}$, below the prescribed threshold of $10^{-9}$.

\subsection{Numerical Reliability of Transient Ground-Truth Datasets}
\label{app:i3}

In addition to verifying the numerical solvers themselves, we independently examine the reproducibility and temporal discretization accuracy of the transient GT datasets used in the experiments.

For each dynamic scenario, three representative test trajectories are selected from the beginning, middle, and end of the corresponding sample sequence. The original spatial grid, physical parameters, initial conditions, boundary conditions, and external forcing are preserved throughout the verification.

The verification consists of two stages. First, each selected trajectory is recomputed using the original data-generation configuration and compared with its stored GT counterpart. Second, the same physical problem is solved with a finer internal time step, and the resulting trajectory is used as a numerical reference. All comparisons are performed at the same stored output times.

The full-trajectory relative $L_2$ error is defined as
\begin{equation}
E_{\mathrm{rel}}
=
\frac{
\|u_{\Delta t}-u_{\mathrm{ref}}\|_2
}{
\max\left(\|u_{\mathrm{ref}}\|_2,10^{-14}\right)
},
\label{eq:I5}
\end{equation}
where $u_{\Delta t}$ is the numerical trajectory under the evaluated time-step configuration and $u_{\mathrm{ref}}$ is the finer-step numerical reference. The maximum absolute error is also recorded.

\paragraph{Trajectory Reproducibility.}

Each selected trajectory is recomputed using the same numerical configuration as the original dataset generation. The recomputed results are compared with the stored GT trajectories, as summarized in Table~\ref{tab:I4}.

\begin{table}[t]
\caption{Reproducibility verification of the stored transient GT trajectories.}
\label{tab:I4}
\centering
\small
\begin{tabular}{
>{\raggedright\arraybackslash}p{0.20\linewidth}
>{\centering\arraybackslash}p{0.20\linewidth}
>{\centering\arraybackslash}p{0.31\linewidth}
}
\hline
\textbf{Dataset} & \textbf{Trajectories} & \textbf{Max. relative $L_2$ error} \\
\hline
Exp. 2: 1D Diffusion & 18 & $5.06\times10^{-8}$ \\
Exp. 3: 2D Wave & 9 & $4.18\times10^{-7}$ \\
Exp. 4: 2D Thermal & 15 & $3.79\times10^{-6}$ \\
Exp. 5: 3D Thermal & 18 & $6.99\times10^{-8}$ \\
\hline
\end{tabular}
\end{table}

All 60 recomputed trajectories agree closely with the stored GT data. The maximum relative $L_2$ discrepancy is $3.79\times10^{-6}$. For Experiment~4, the maximum temperature RMSE is $1.18\times10^{-5}$ K. These results confirm that the original numerical configurations reproduce the stored transient datasets.

\paragraph{Temporal Discretization Accuracy.}

The temporal discretization accuracy of the stored GT trajectories is evaluated by recomputing the same physical problems with finer internal time steps. The spatial grids, physical parameters, initial conditions, boundary conditions, and external forcing remain unchanged. The integration configurations are summarized in Table~\ref{tab:I5}.

\begin{table}[t]
\caption{Numerical integration configurations for transient GT verification.}
\label{tab:I5}
\centering
\small
\begin{tabular}{
>{\raggedright\arraybackslash}p{0.08\linewidth}
>{\centering\arraybackslash}p{0.20\linewidth}
>{\centering\arraybackslash}p{0.24\linewidth}
>{\centering\arraybackslash}p{0.14\linewidth}
>{\centering\arraybackslash}p{0.18\linewidth}
}
\hline
\textbf{Dataset} & \textbf{Spatial grid} & \textbf{Time integrator} & \textbf{Original steps} & \textbf{Reference steps} \\
\hline
Exp. 2 & $128$ & Backward Euler & 256 & 4096 \\
Exp. 3 & $72\times48$ & Newmark & 1024 & 2048 \\
Exp. 4 & $72\times48$ & Backward Euler & 1024 & 2048 \\
Exp. 5 & $24\times54\times32$ & Backward Euler & 512 & 8192 \\
\hline
\end{tabular}
\end{table}

All trajectories are compared at the same output times as those stored in the original datasets. The full-trajectory errors between the original GT configuration and the finer-step reference are reported in Table~\ref{tab:I6}.

\begin{table}[t]
\caption{Temporal discretization accuracy of the transient GT datasets relative to finer-step numerical references. Maximum absolute errors are reported in the corresponding field units: normalized solution values for Experiment~2, normalized displacement for Experiment~3, and Kelvin (K) for Experiments~4 and 5.}
\label{tab:I6}
\centering
\small
\begin{tabular}{
>{\raggedright\arraybackslash}p{0.20\linewidth}
>{\centering\arraybackslash}p{0.08\linewidth}
>{\centering\arraybackslash}p{0.18\linewidth}
>{\centering\arraybackslash}p{0.18\linewidth}
>{\centering\arraybackslash}p{0.22\linewidth}
}
\hline
\textbf{Dataset}
& \textbf{Samples}
& \textbf{Mean relative $L_2$}
& \textbf{Max. relative $L_2$}
& \textbf{Max. absolute error} \\
\hline
Exp. 2: 1D Diffusion & 18 & $0.1093\%$ & $0.3289\%$ & $0.00394$ \\
Exp. 3: 2D Wave & 9 & $0.0190\%$ & $0.0341\%$ & $2.27\times10^{-5}$ \\
Exp. 4: 2D Thermal & 15 & $0.0179\%$ & $0.0345\%$ & $0.1202$ \\
Exp. 5: 3D Thermal & 18 & $0.0432\%$ & $0.0633\%$ & $0.00470$ \\
\hline
\end{tabular}
\end{table}

Under the original data-generation configurations, the mean full-trajectory relative $L_2$ errors against the finer-step references are $0.1093\%$, $0.0190\%$, $0.0179\%$, and $0.0432\%$ for Experiments~2, 3, 4, and 5, respectively. The corresponding maximum relative errors are $0.3289\%$, $0.0341\%$, $0.0345\%$, and $0.0633\%$.

These results show that the transient GT trajectories generated using the original integration configurations agree closely with the finer-step numerical references. The temporal discretization errors remain small, supporting the reliability of the GT data used to evaluate ANNO's transient prediction accuracy.

\section{Supplementary Experiments and Implementation Details for Experiment 7}

\label{app:exp7}

\subsection{Dataset and Numerical Settings}

\label{app:exp7_dataset}

To further investigate the effects of basis update frequency and caching strategies on computational accuracy and efficiency, we construct an independent transient test dataset with continuously varying Robin boundary conditions, following the physical parameter ranges of Experiment~4.

The test dataset contains 10 independent transient trajectories. Each trajectory has continuously varying, smooth, and non-repeating convection coefficients on all four boundaries. Different frequencies, phases, and trends are used to generate the boundary histories, while all boundary parameters remain within the training ranges of Experiment~4.

The reference solutions are generated using a two-dimensional diffusion solver on a spatial grid of $288\times192$. Each trajectory contains 129 recorded time points, with eight numerical integration substeps between consecutive recorded points. The number of retained modes is set to $K=12$.

\begin{table}[t]

    \centering

    \caption{Dataset and numerical settings for Experiment 7.}

    \label{tab:exp7_settings}

    \small

    \renewcommand{\arraystretch}{1.10}

    \setlength{\tabcolsep}{5pt}

    \begin{tabular}{ll}

        \toprule

        Item & Setting \\

        \midrule

        Number of test trajectories & 10 \\

        Spatial grid & $288\times192$ \\

        Time points per trajectory & 129 \\

        Reference integration substeps & 8 \\

        Number of modes & 12 \\

        Boundary conditions & Time-varying Robin conditions on four edges \\

        Boundary variation & Continuous, smooth, and non-repeating \\

        Physical parameter ranges & Same as Experiment 4 \\

        \bottomrule

    \end{tabular}

\end{table}

\subsection{Basis Update Ratios and State-Transfer Strategies}

\label{app:exp7_transfer}

Seven target basis update ratios are considered:

\begin{equation}
    \rho \in \{0, 0.01, 0.1, 0.25, 0.5, 0.75, 1.0\}.
\end{equation}

Here, $\rho$ denotes the proportion of time steps requiring basis reconstruction. A larger $\rho$ indicates more frequent basis updates and less reuse of previously constructed bases.

Since each trajectory contains 129 recorded time points, corresponding to 128 time intervals, the actual update ratio is determined by an integer number of time intervals. Therefore, the target ratios of 0.01 and 0.1 correspond to actual ratios of $1/128=0.0078125$ and $13/128=0.1015625$, respectively. The remaining target ratios are exactly realizable.

Two state-transfer strategies are considered:

\begin{itemize}

    \item \textbf{Modal Coefficient Carry (MC):}

    The modal coefficients from the previous time step are directly carried over to the updated basis without explicit basis projection.

    \item \textbf{Basis Projection (BP):}

    The physical state reconstructed using the previous basis is projected onto the updated basis, and the new modal coefficients are obtained through weighted least-squares projection.

\end{itemize}

Both strategies employ the same modal time-evolution relation and differ only in the state-transfer procedure when the basis changes.

\noindent\textbf{Classical Modal Baselines.}
We consider two implementations of the classical numerical modal method (CNM) for constructing boundary-conditioned spatial eigenmodes: continuous root-finding CNM and tridiagonal CNM. Both solve the same one-dimensional Robin eigenproblem in each coordinate direction,
\begin{equation}
    -\phi''(x)=\lambda\phi(x),\qquad x\in[0,L],
\end{equation}
with Robin conditions written in the general form
\begin{equation}
    \alpha_L\phi(0)+\beta_L\phi'(0)=0,\qquad
    \alpha_R\phi(L)+\beta_R\phi'(L)=0.
\end{equation}
The coefficients $\alpha_L,\beta_L,\alpha_R,\beta_R$ are determined by the current boundary parameters.

\noindent\textbf{Continuous Root-Finding CNM.}
For positive eigenvalues, let $\lambda=\omega^2$. The continuous eigenfunction is represented as
\begin{equation}
    \phi(x)=A\cos(\omega x)+B\sin(\omega x).
\end{equation}
Substitution into the Robin conditions yields a homogeneous $2\times2$ system for $A$ and $B$. Nontrivial solutions require its determinant to vanish:
\begin{equation}
\begin{vmatrix}
    \alpha_L & \beta_L\omega \\
    \alpha_R\cos(\omega L)-\beta_R\omega\sin(\omega L) &
    \alpha_R\sin(\omega L)+\beta_R\omega\cos(\omega L)
\end{vmatrix}=0.
\end{equation}
The lowest $K$ admissible frequencies are obtained by scalar root finding. Their corresponding coefficients $A$ and $B$ define the continuous trigonometric eigenfunctions, which are evaluated on the spatial grid and normalized to form the modal basis. A change in Robin boundary parameters changes the characteristic equation and requires the corresponding frequencies to be recomputed unless the basis is cached.

\noindent\textbf{Tridiagonal CNM.}
Alternatively, the same Robin eigenproblem is discretized on the one-dimensional spatial grid, with the boundary conditions incorporated into the discrete operator. This gives a symmetric tridiagonal eigenvalue problem,
\begin{equation}
    L_h\boldsymbol{\phi}_{k,h}=\lambda_{k,h}\boldsymbol{\phi}_{k,h},
\end{equation}
where $L_h$ is the discrete spatial operator, and $\lambda_{k,h}$ and $\boldsymbol{\phi}_{k,h}$ denote its eigenvalues and grid-based eigenvectors. A dedicated symmetric tridiagonal eigensolver computes the lowest $K$ modes directly, without solving a separate scalar characteristic equation for each modal frequency. The discrete eigenvectors are normalized before modal projection and reconstruction.

For both classical implementations, the one-dimensional modes from the two coordinate directions are combined by tensor products,
\begin{equation}
    \Phi_{ij}(x,y)=\phi_i^{(x)}(x)\phi_j^{(y)}(y),
    \qquad 1\leq i,j\leq K,
\end{equation}
producing $K^2$ two-dimensional modes. The modal coefficients are advanced using the same temporal evolution and state-transfer procedures. ANNO constructs its boundary-conditioned modes by predicting modal frequencies and amplitudes with the learned mode network, rather than performing a numerical eigensolve.

At the grid resolution and modal budget used in this experiment, the two CNM implementations yield nearly identical prediction errors, while the tridiagonal implementation requires less computation time. Accordingly, \textbf{CNM in the main text refers to the tridiagonal implementation}; results for continuous root-finding CNM are reported separately below.

\subsection{Caching Strategies and Online Computational Efficiency}

\label{app:exp7_cache}

To ensure a fair comparison of computational efficiency, both ANNO and CNM are evaluated using the same caching configurations, including no caching and lazy caching.

Without caching, the corresponding basis construction is performed whenever a basis is requested. With lazy caching, the basis is computed and stored upon the first occurrence of a boundary configuration. Subsequent requests with the same configuration directly reuse the cached result.

Cache matching is based on the boundary parameters, spatial coordinates, and the corresponding model checkpoint and modal configuration. For an identical configuration, the previously computed basis is retrieved; otherwise, the corresponding basis computation is performed and the result is stored.

\subsection{Complete Experimental Results}

\label{app:exp7_results}

\subsubsection{Prediction Accuracy Comparison}

Table~\ref{tab:exp7_accuracy} summarizes the prediction accuracy of ANNO and CNM under the two state-transfer strategies.

\begin{table}[t]

    \centering

    \caption{Prediction accuracy of ANNO and CNM under different state-transfer strategies.}

    \label{tab:exp7_accuracy}

    \small

    \renewcommand{\arraystretch}{1.10}

    \setlength{\tabcolsep}{7pt}

    \begin{tabular}{lccc}

        \toprule

        Method & Transfer & Mean error (\%) & Median error (\%) \\

        \midrule

        ANNO & MC & \textbf{1.6681} & \textbf{1.3553} \\

        CNM & MC & 1.9912 & 1.8746 \\

        ANNO & BP & \textbf{0.8493} & \textbf{0.8817} \\

        CNM  & BP & 1.3479 & 1.3666 \\

        \bottomrule

    \end{tabular}

\end{table}

The prediction errors remain unchanged across different basis update ratios and caching configurations. Therefore, the accuracy results are reported only once for each method and state-transfer strategy.

For the BP comparison with $K=12$ modes per axis, continuous root-finding CNM and tridiagonal CNM achieve mean full-trajectory errors of $1.3479375\%$ and $1.3479064\%$, respectively. The near-identical errors indicate that the tridiagonal implementation does not materially affect the accuracy of the classical modal baseline at this resolution.

\subsubsection{Online Computational Time Without Caching}

Table~\ref{tab:exp7_nocache} reports the online computational time without caching across all seven target basis update ratios.

\begin{table*}[t]

    \centering

    \caption{Online computational time without caching under different basis update ratios (s/trajectory).}

    \label{tab:exp7_nocache}

    \small

    \renewcommand{\arraystretch}{1.12}

    \setlength{\tabcolsep}{7pt}

    \begin{tabular}{llccccccc}

        \toprule

        Method & Transfer &

        $\rho=0$ & 0.01 & 0.1 & 0.25 & 0.5 & 0.75 & 1.0 \\

        \midrule

        ANNO & MC &
        0.5270 & 0.5124 & 0.5101 & 0.5064 & 0.5130 & 0.5068 & 0.5073 \\
        CNM & MC &
        0.6080 & 0.5966 & 0.5940 & 0.5983 & 0.5959 & 0.6035 & 0.5949 \\
        ANNO & BP &
        0.6610 & 0.6539 & 0.6484 & 0.6494 & 0.6474 & 0.6513 & 0.6525 \\
        CNM & BP &
        0.7073 & 0.6997 & 0.7009 & 0.6976 & 0.6982 & 0.7000 & 0.7024 \\

        \bottomrule

    \end{tabular}

\end{table*}

Without caching, ANNO exhibits lower online computational time than CNM under both MC and BP strategies. Meanwhile, the online computational time of both methods varies relatively little with the basis update ratio, since each basis request requires a new computation and historical bases cannot be reused.

\subsubsection{Online Computational Time With Lazy Caching}

Table~\ref{tab:exp7_cache_time} reports the corresponding results using lazy caching.

\begin{table*}[t]

    \centering

    \caption{Online computational time with lazy caching under different basis update ratios (s/trajectory).}

    \label{tab:exp7_cache_time}

    \small

    \renewcommand{\arraystretch}{1.12}

    \setlength{\tabcolsep}{7pt}

    \begin{tabular}{llccccccc}

        \toprule

        Method & Transfer &

        $\rho=0$ & 0.01 & 0.1 & 0.25 & 0.5 & 0.75 & 1.0 \\

        \midrule

        ANNO & MC &
        0.2695 & 0.2665 & 0.2934 & 0.3390 & 0.4118 & 0.4880 & 0.5589 \\
        CNM & MC &
        0.3056 & 0.3019 & 0.3349 & 0.3728 & 0.4520 & 0.5240 & 0.5998 \\
        ANNO & BP &
        0.4146 & 0.4063 & 0.4402 & 0.4788 & 0.5507 & 0.6291 & 0.7041 \\
        CNM & BP &
        0.4123 & 0.4030 & 0.4370 & 0.4806 & 0.5569 & 0.6247 & 0.7031 \\

        \bottomrule

    \end{tabular}

\end{table*}

Lazy caching substantially reduces the online computational time of both methods, particularly at lower basis update ratios. As $\rho$ increases, the cache hit rate decreases, resulting in increased online computational time. When $\rho=1$, every basis request corresponds to a new configuration, and caching provides no reuse benefit.

With the same caching and state-transfer configurations, ANNO has lower online computational times than CNM under MC, while their times are comparable under BP. ANNO also achieves lower full-trajectory errors than CNM under both state-transfer strategies. ANNO learns to approximate the target solutions using a finite number of modes, whereas classical modal methods approximate the solutions by truncating the eigenmode expansion. This difference explains ANNO's accuracy advantage when both methods use the same number of modes.

\noindent\textbf{Cold- and Warm-Cache Comparison.}
We additionally compare ANNO, tridiagonal CNM, and continuous root-finding CNM at $K=12$ modes per axis under both MC and BP state-transfer strategies. A cold cache is initially empty and is populated on demand as new boundary configurations occur. A warm cache is fully prepopulated before trajectory execution; its prefill time is measured separately. All 10 trajectories are repeated three times for each method and cache state, yielding 360 trajectory-run records across the six configurations. Because the Robin parameters do not repeat during a trajectory, cold-cache execution requires constructing 256 one-dimensional spectra per trajectory (128 time intervals and two directions). Each root-finding spectrum contains 12 scalar roots.

\begin{table*}[t]
\centering
\caption{Cold- and warm-cache comparison at $K=12$ under MC and BP transfer (s/trajectory). Prefill and execution costs are reported separately.}
\label{tab:exp7_cold_warm}
\small
\renewcommand{\arraystretch}{1.10}
\setlength{\tabcolsep}{3pt}
\begin{tabular}{lllcccc}
\toprule
Method & Transfer & Cache & Error (\%) &
Execution (s) & Prefill (s) & Total (s) \\
\midrule
ANNO & MC & Cold & \textbf{1.6681} & \textbf{0.5944} & -- & \textbf{0.5944} \\
CNM-Tri & MC & Cold & 1.9912 & 0.6204 & -- & 0.6204 \\
CNM-Root & MC & Cold & 1.9912 & 1.2915 & -- & 1.2915 \\
\midrule
ANNO & BP & Cold & \textbf{0.8493} & 0.7353 & -- & 0.7353 \\
CNM-Tri & BP & Cold & 1.3479 & \textbf{0.7268} & -- & \textbf{0.7268} \\
CNM-Root & BP & Cold & 1.3479 & 1.4077 & -- & 1.4077 \\
\midrule
ANNO & MC & Warm & \textbf{1.6681} & \textbf{0.2841} & 0.3701 & \textbf{0.6542} \\
CNM-Tri & MC & Warm & 1.9912 & 0.3166 & 0.3910 & 0.7077 \\
CNM-Root & MC & Warm & 1.9912 & 0.3231 & 1.0550 & 1.3780 \\
\midrule
ANNO & BP & Warm & \textbf{0.8493} & 0.4325 & 0.3633 & \textbf{0.7958} \\
CNM-Tri & BP & Warm & 1.3479 & \textbf{0.4290} & 0.3901 & 0.8191 \\
CNM-Root & BP & Warm & 1.3479 & 0.4348 & 1.0495 & 1.4843 \\
\bottomrule
\end{tabular}
\end{table*}

The two classical implementations achieve nearly identical prediction accuracy under both MC and BP, while tridiagonal CNM requires substantially less computation time than continuous root-finding CNM. We therefore adopt tridiagonal CNM as the main classical baseline.

Under cold-cache execution, ANNO is approximately 2.17 and 1.91 times faster than root-finding CNM under MC and BP, respectively, while its computation times remain comparable to those of tridiagonal CNM. With fully prepopulated caches, the three methods have similar online times under BP, whereas ANNO is slightly faster under MC. Including the prefill cost, ANNO achieves the lowest total computation time in both transfer settings.

\subsubsection{Cache Statistics}

Each trajectory contains 128 time intervals, with two directional basis requests per interval. Thus, each trajectory involves 256 basis requests.

Table~\ref{tab:exp7_cache_stats} summarizes the cache statistics under different target basis update ratios.

\begin{table}[t]

    \centering

    \caption{Cache statistics under different basis update ratios.}

    \label{tab:exp7_cache_stats}

    \small

    \renewcommand{\arraystretch}{1.10}

    \setlength{\tabcolsep}{4pt}

    \begin{tabular}{cccccc}

        \toprule

        Target $\rho$ & Actual $\rho$ &

        Requests & Misses & Hits & Hit rate (\%) \\

        \midrule

        0 & 0 & 256 & 0 & 256 & 100 \\

        0.01 & 0.0078125 & 256 & 2 & 254 & 99.22 \\

        0.1 & 0.1015625 & 256 & 26 & 230 & 89.84 \\

        0.25 & 0.25 & 256 & 64 & 192 & 75 \\

        0.5 & 0.5 & 256 & 128 & 128 & 50 \\

        0.75 & 0.75 & 256 & 192 & 64 & 25 \\

        1.0 & 1.0 & 256 & 256 & 0 & 0 \\

        \bottomrule

    \end{tabular}

\end{table}

Without caching, all basis requests require recomputation, resulting in a cache hit rate of zero. Under lazy caching, the number of cache misses increases with the basis update ratio, while the cache hit rate decreases accordingly.

For CNM, a cache miss requires a new numerical eigensolve. For ANNO, a cache miss requires a new learned-basis inference. Both methods can avoid repeated computations by reusing historical cached results, although the computations performed upon a cache miss are different.

\noindent\textbf{Effect of Modal Truncation.}
We vary the number of modes per spatial axis, $K\in\{4,8,12,16,24\}$, for both classical implementations. This additional sweep uses only the first two test trajectories, and its errors and execution times are averaged over those two trajectories; it is separate from the 10-trajectory comparison above.

\begin{table*}[t]
\centering
\caption{Modal-budget sweep for the two classical implementations on two test trajectories. $K$ denotes modes per axis; times are in s/trajectory.}
\label{tab:exp7_k_sweep}
\small
\renewcommand{\arraystretch}{1.10}
\setlength{\tabcolsep}{3pt}
\begin{tabular}{ccrrrr}
\toprule
$K$ & 2D modes & Tri. error (\%) & Root error (\%) & Tri. time (s) & Root time (s) \\
\midrule
4 & 16 & 3.4110 & 3.4110 & 0.618 & 0.844 \\
8 & 64 & 1.6381 & 1.6381 & 0.672 & 1.127 \\
12 & 144 & 0.9684 & 0.9684 & 0.747 & 1.412 \\
16 & 256 & \textbf{0.1797} & \textbf{0.1796} & 0.815 & 1.728 \\
24 & 576 & \textbf{0.1262} & \textbf{0.1262} & 1.037 & 2.411 \\
\bottomrule
\end{tabular}
\end{table*}

The two classical implementations yield nearly identical errors across all modal budgets. Increasing $K$ from 12 to 16 reduces the tridiagonal CNM error from $0.9684\%$ to $0.1797\%$. On these same two trajectories, ANNO at $K=12$ has a mean error of $0.6142\%$. Thus, ANNO is more accurate at the matched $K=12$ budget, whereas CNM can attain lower errors with a larger modal budget. This reduction confirms that the fixed-$K$ classical error is strongly affected by modal truncation.

\subsection{Repeated Trials and Timing Protocol}

\label{app:exp7_timing}

All experiments are conducted on 10 independent test trajectories, with each trajectory repeated three times. Thus, each combination of method, caching strategy, state-transfer strategy, and basis update ratio is evaluated using 30 complete trajectory runs.

Prediction accuracy is evaluated using the relative $L_2$ error over the complete transient trajectory, while online computational time is measured as the end-to-end time required to complete one trajectory. The results in Tables~\ref{tab:exp7_accuracy}--\ref{tab:exp7_cache_time} are reported as arithmetic means over the 30 runs, with the median prediction error additionally provided in Table~\ref{tab:exp7_accuracy}.

GPU synchronization is performed before and after timing to ensure accurate measurement of the executed computations. For caching experiments, historical basis configurations are preloaded before formal timing.

For the additional cold-/warm-cache comparison, prefill and trajectory execution times are reported separately. The modal-budget sweep reports averages over two trajectories and is not pooled with the 10-trajectory results.

\end{document}